%% file: DNOF-extended.tex
\documentclass[letterpaper]{article}
\usepackage{aaai2027}
\usepackage[hyphens]{url}
\usepackage{graphicx}
\usepackage{natbib}
\usepackage{caption}
\usepackage{booktabs}
\usepackage{algorithm}
\usepackage{algorithmic}

\usepackage{amsmath,amsfonts}
\usepackage{amssymb}
\usepackage{array}
\usepackage{textcomp}
\usepackage{verbatim}

\usepackage{amsthm}
\usepackage{thmtools}
\usepackage{makecell}
\usepackage{adjustbox}
\usepackage[capitalise]{cleveref}
\newtheorem{theorem}{Theorem}[section]
\newtheorem{corollary}{Corollary}[theorem]

\begin{document}

\title{DNOF: Diverse Neural Oblique Forest for High Dimensional, Low Sample Size Tabular Learning}
\author{
    Zhikai~Lin\textsuperscript{\rm 1,2},
    Zhaohong~Huang\textsuperscript{\rm 3},
    Yong~Xu\textsuperscript{\rm 4},
    Yong~Chen\textsuperscript{\rm 5},
    Kunhong~Liu\textsuperscript{\rm 1,2}\corresponding
}
\affiliations{
    \textsuperscript{\rm 1}Department of Digital Media Technology, School of Film, Xiamen University, Xiamen, Fujian Province 361005, China\\
    \textsuperscript{\rm 2}Xiamen Key Laboratory of Intelligent Storage and Computing, School of Informatics, Xiamen University, China\\
    \textsuperscript{\rm 3}Department of Artificial Intelligence, School of Informatics, Xiamen University, China\\
    \textsuperscript{\rm 4}Xiamen Key Laboratory of Intelligent Fishery, Xiamen Ocean Vocational College, Xiamen 361100, China\\
    \textsuperscript{\rm 5}School of Computing and Information Systems, Singapore Management University, Singapore\\
    zhikailin2001@163.com, zhaohonghuang@stu.xmu.edu.cn, xuycn@foxmail.com, yc507366@gmail.com, lkhqz@xmu.edu.cn
}

\maketitle

\begin{abstract}
Deep tabular models often struggle in high-dimensional, low-sample-size (HDLSS) settings, where a proliferation of features and limited samples induce unstable learning and poor generalization.
Existing neural trees rely on random subspace assignment for inter-tree diversity, and deep tabular learning methods are ineffective at harnessing high-dimensional information. 
Critically, neither paradigm produces diversity among base learners that depends on the input.
To address these challenges, we propose the Diverse Neural Oblique Forest (DNOF).
It equips each tree with an independent feature gating network, producing tree-specific diverse feature subspaces that enable effective learning in high-dimensional spaces.
A Unified Oblique Decision Network is then employed to build an ensemble of oblique trees with shared parameters, allowing expressive non-axis-aligned decision boundaries to be learned.
The final prediction is obtained through adaptive aggregation of tree outputs. 
We provide a generalization error bound that reveals how gating controls model capacity.
Extensive experiments on multiple HDLSS datasets demonstrate that DNOF achieves superior predictive performance compared to state-of-the-art methods, while also being memory-efficient and providing insight into feature utilization.
\end{abstract}

\begin{links}
    \link{Code}{https://github.com/MLDMXM2017/DNOF}
\end{links}

\section{Introduction}
\label{sec:introduction}

High-dimensional, low-sample-size (HDLSS) tabular data are increasingly prevalent in fields such as bioinformatics~\cite{DBLP:journals/tcbb/LinCWLXHB26}, healthcare~\cite{DBLP:journals/bspc/KhanNRAH26}, and finance~\cite{DBLP:journals/asc/WangLL26}. 
High-dimensional spaces contain numerous redundant and noisy features~\cite{DBLP:journals/nn/ZhangHCL23}, and under small-sample conditions, models are prone to overfitting~\cite{11455979}.
Thus, a principled framework that fully exploits the feature space while resisting overfitting in HDLSS scenarios is highly desirable.

\begin{figure}[t]
  \centering
  \includegraphics[width=\columnwidth]{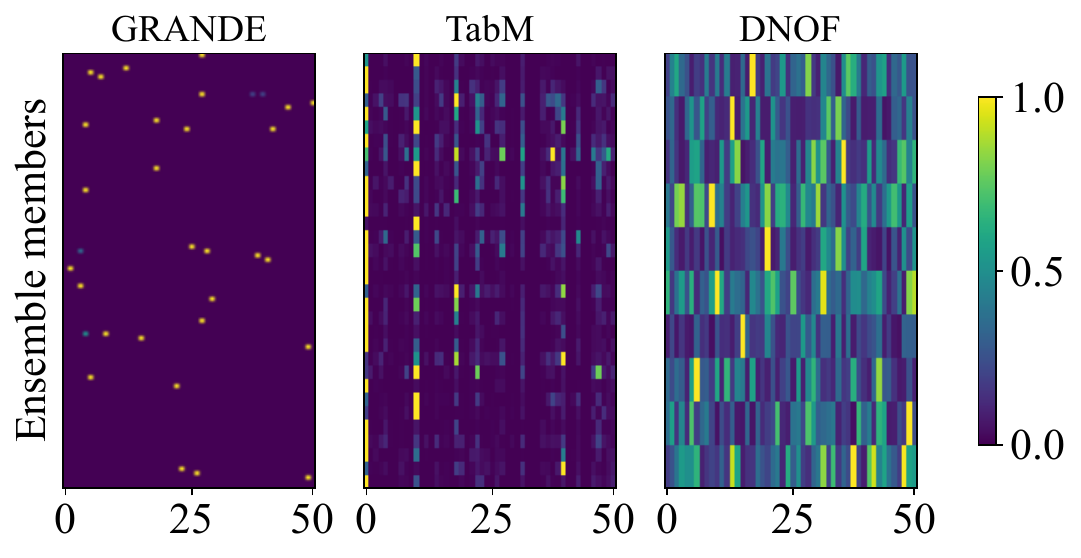}
  \caption{Feature usage patterns of ensemble members on the GLIOMA dataset (top-50 features). 
  Each row represents one ensemble member, and brighter colors indicate higher feature usage, row-normalized per member (normalized usage on the right). 
  (a) GRANDE, F1=0.59. (b) TabM, F1=0.73. (c) DNOF (Ours), F1=0.77. As the diversity mechanism shifts from random to locked to input-dependent, performance improves correspondingly.}
  \label{fig:motivation}
\end{figure}

Neural decision tree models~\cite{10706654,DBLP:conf/nips/ChenCCCC24} embed tree structures into differentiable networks for end-to-end training.
However, the inter-tree diversity in these methods typically originates from random feature subspace assignment prior to training, and remains fixed for all inputs.
For instance, GRANDE~\cite{DBLP:conf/iclr/MartonLBS24} assigns each tree a randomly sampled feature subset before training, making the diversity data-independent and unresponsive to the input distribution.
As shown in Figure~\ref{fig:motivation}(a), this produces scattered, unstructured feature usage patterns across trees, in the lower performance (F1 = 0.59) on the GLIOMA dataset.

Recent deep tabular learning methods improve representation by modeling complex feature interactions~\cite{9998482}.
In HDLSS settings, however, these methods lack an effective mechanism for exploiting the feature space.
For example, TabM~\cite{DBLP:conf/iclr/GorishniyKB25} ensembles MLPs with a shared backbone and lightweight per-member adapters.
As a result, all members learn similar feature usage patterns, leaving much of the feature information underutilized.
As shown in Figure~\ref{fig:motivation}(b), this yields homogeneous vertical-stripe patterns across members, achieving only moderate performance (F1 = 0.73).

Taken together, neither random subspace assignment nor limited high-dimensional feature utilization produces diversity that depends on each input.
What is needed is a model where each base learner obtains its own input-dependent feature usage pattern, enabling more complete exploitation of high-dimensional features under small-sample conditions.
To this end, we propose the Diverse Neural Oblique Forest (DNOF).
DNOF equips each tree with an independent feature gating network, producing tree-specific (rather than globally shared or randomly assigned) feature usage patterns.
A Unified Oblique Decision Network (UODN) then models multiple oblique trees through parameter sharing, enabling the model to learn expressive non-axis-aligned decision boundaries under small-sample conditions.
Because each gating network is independently parameterized while all trees share the same UODN, these gating networks are the source of difference among trees, driving them toward complementary feature subspaces.
As shown in Figure~\ref{fig:motivation}(c), DNOF produces complementary feature usage patterns across trees, allowing each tree to focus on different informative subspaces and thereby fully utilizing high-dimensional information.
This translates into superior performance (F1 = 0.77) compared to the other methods.
Beyond this example, extensive experiments on multiple HDLSS datasets show that DNOF outperforms state-of-the-art methods while being memory-efficient and providing insight into feature utilization.
Ablation experiments confirm that maintaining this independent, per-tree diversity is essential to performance.
The main contributions of this paper are summarized as follows:
\begin{enumerate}
  \item We introduce a tree-level independent feature gating mechanism that produces diverse feature subspaces, tree-specific usage patterns, while maintaining parameter efficiency through a shared backbone.
  \item Develop a UODN that constructs an expressive neural oblique forest under small-sample conditions, achieving robust generalization and mitigating overfitting.
  \item Provide theoretical analysis and comprehensive experiments, demonstrating the superiority of DNOF in predictive performance and computational efficiency, and its ability to explain feature utilization, on HDLSS datasets.
\end{enumerate}

\section{Related Work}
\label{sec:related-work}

\subsection{HDLSS Learning and Deep Tabular Methods}
\label{subsec:hdlss-dl}

HDLSS data, where feature dimension far exceeds sample count, poses significant challenges for model learning.
Subspace-based methods mitigate high dimensionality through projection or augmentation~\cite{DBLP:journals/nn/ZhangHCL23,DBLP:journals/tkde/XuYCC23}.
Feature selection methods identify informative features via graph convolution~\cite{DBLP:journals/bioinformatics/ChenWL23}, combined global-local strategies~\cite{DBLP:conf/icml/JiangMSJ24,DBLP:journals/nn/ZangXLGYL23}, or learned sparse gating~\cite{yang2022lspin}.
However, both approaches typically operate as independent preprocessing steps, making it difficult to achieve end-to-end joint optimization with the classifier.

Deep learning for tabular data enables end-to-end feature interaction modeling~\cite{9998482,erickson2025tabarena}.
TabNet~\cite{DBLP:conf/aaai/ArikP21} uses sequential attention for feature selection, DANet~\cite{DBLP:conf/aaai/ChenLWCW22} generates higher-level features via Abstract Layers, TabM~\cite{DBLP:conf/iclr/GorishniyKB25} efficiently ensembles MLPs with a shared backbone, and learned gating mechanisms embed feature selection directly into network training~\cite{yamada2020stg}.
However, in HDLSS settings, these high-capacity models are prone to overfitting.
Pre-trained and generative approaches, including TabPFN~\cite{DBLP:journals/nature/HollmannMPKKHSH25}, TabICL~\cite{DBLP:conf/icml/QuHVM25}, TabDDPM~\cite{DBLP:conf/icml/KotelnikovBRB23}, and variants adapted to extreme feature counts~\cite{habib2026gotabpfn,kolberg2025tabpfnwide}, offer alternative paradigms, yet may lack adaptability to HDLSS distributions.
DNOF addresses these limitations by integrating independent feature gating into a neural oblique forest, enabling input-dependent feature utilization and robust learning in HDLSS settings.

\subsection{Decision Trees and Forests}
\label{subsec:trees-forests}

Classical decision tree ensembles~\cite{breiman2001random,DBLP:conf/kdd/ChenG16,DBLP:conf/nips/KeMFWCMYL17,DBLP:conf/nips/ProkhorenkovaGV18} remain strong baselines~\cite{DBLP:conf/nips/GrinsztajnOV22}, but are limited by greedy, non-differentiable learning and axis-aligned splits~\cite{10706654}.
Bayesian additive regression trees~\cite{chipman2010bart} fit sum-of-trees models via MCMC posterior sampling, with sparsity-inducing extensions for high-dimensional covariates~\cite{linero2018bart}, yet their performance degrades sharply in the tiny-sample HDLSS regime.
Oblique decision trees (ODTs) use linear combinations of features for splits~\cite{DBLP:journals/jair/MurthyKS94}, with search-based strategies in bivariate trees~\cite{DBLP:conf/kdd/KairgeldinC24}, sparse random projections in SPORF~\cite{tomita2020sporf}, and continuous optimization of splits in WODT~\cite{DBLP:conf/aaai/YangSG19}.
Gradient-based methods enable end-to-end training.
GradTree~\cite{DBLP:conf/aaai/MartonLBS24} learns a single axis-aligned tree via gradient descent, GRANDE~\cite{DBLP:conf/iclr/MartonLBS24} ensembles axis-aligned trees, and DTSemNet~\cite{DBLP:conf/ecai/PandaGES24} learns single oblique trees via differentiable encodings.
But a single tree lacks robustness and axis-aligned splits limit expressive power.
Neural decision forests such as NODE~\cite{DBLP:conf/iclr/PopovMB20}, NCART~\cite{LUO2024110578}, and DOFEN~\cite{DBLP:conf/nips/ChenCCCC24} improve performance via ensembles, yet per-tree parameters inflate model complexity, and their diversity arises from random subspaces or sample reweighting.
TANDEM~\cite{tandem2025naor} pairs neural encoders with oblivious soft decision trees under limited labels, yet its gating remains sample-level rather than tree-specific.
DNOF addresses this problem by equipping each tree with an independent gating network, producing tree-diverse feature usage within an oblique forest.

\section{Methodology}
\label{sec:methodology}

\begin{figure*}[!ht]
  \centering
  \includegraphics[width=\textwidth]{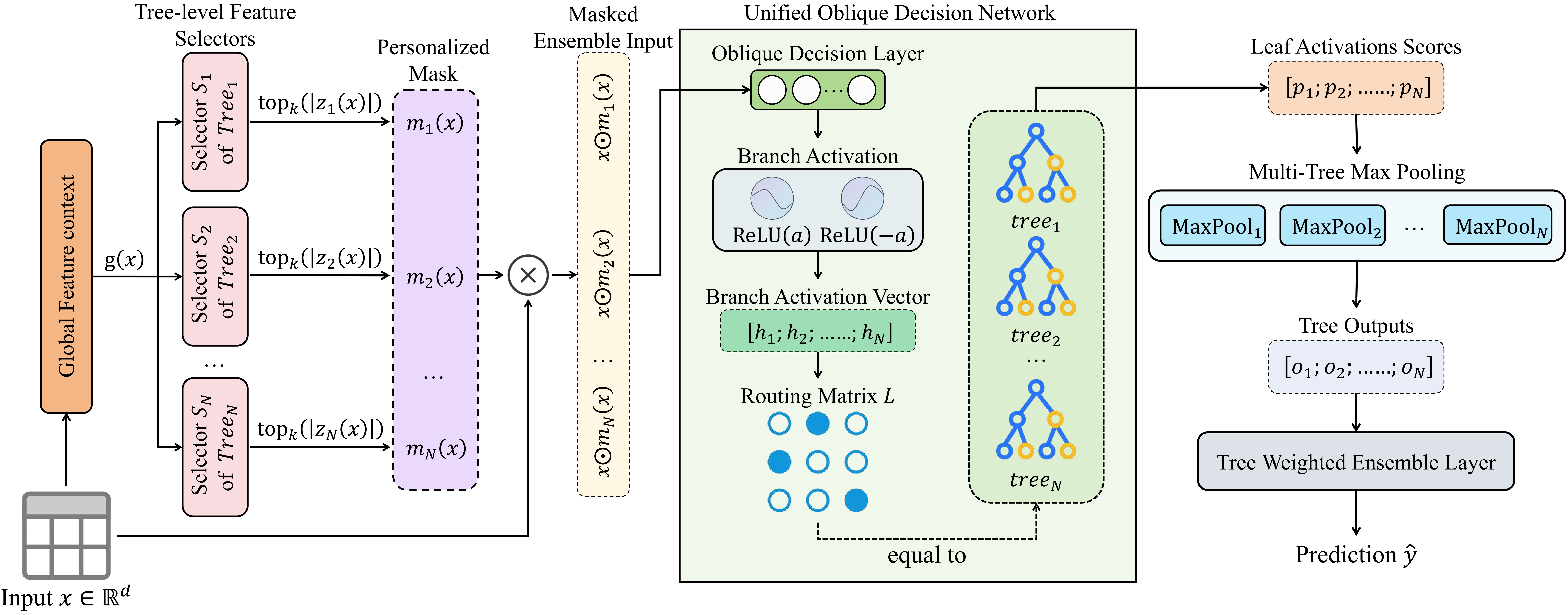}
  \caption{
    Architecture of DNOF, consisting of tree-level independent feature gating (left), a UODN (center), and adaptive ensemble aggregation (right).
  }
  \label{fig:dnof-model}
\end{figure*}

Consider a supervised classification problem with training set $\mathcal{S} = \{(\mathbf{x}_i, y_i)\}_{i=1}^n$ sampled i.i.d. from distribution $\mathcal{D}$, where $\mathbf{x}_i \in \mathbb{R}^d$ are feature vectors and $y_i \in \{1, \dots, C\}$ are class labels. 
The architecture of DNOF is illustrated in ~Figure~\ref{fig:dnof-model}.
Given an input $\mathbf{x}$ and forest size $N$, the output of DNOF is defined as:
\begin{equation}
f(\mathbf{x}) = \sum_{i=1}^{N} \alpha_i \cdot T\big(\mathbf{x} \odot \mathbf{m}_i(\mathbf{x}); \Theta \big) ,
\label{eq:dnof-output}
\end{equation}
where $\odot$ denotes the Hadamard product, $\mathbf{m}_i(\mathbf{x})$ is the feature mask for $i$-th tree.
$T(\cdot; \Theta)$ is the shared oblique decision function of UODN with learnable parameters $\Theta$, and $\alpha_i$ is its corresponding adaptive ensemble weight.

\subsection{Tree-level Independent Feature Gating}
\label{subsec:feature-selection}
DNOF equips each tree with an independent feature gating network, enabling diverse feature usage patterns across trees.
First, a global feature context network is introduced to provide a sample-specific context signal shared by all feature selectors.
This network computes $\mathbf{g}(\mathbf{x})$ by mapping the input $\mathbf{x} \in \mathbb{R}^d$ to a non-negative context vector:
\begin{equation}
\mathbf{g}(\mathbf{x}) = \text{ReLU}(\mathbf{W}_g \mathbf{x} + \mathbf{b}_g) ,
\label{eq:global-guidance}
\end{equation}
where $\mathbf{W}_g \in \mathbb{R}^{d \times d}$ and $\mathbf{b}_g \in \mathbb{R}^d$ are parameters.

Subsequently, we assign an independent feature selector $S_i$ to the $i$-th tree.
It concatenates the sample $\mathbf{x}$ with the global context $\mathbf{g}(\mathbf{x})$ and generates a feature score vector:
\begin{equation}
\mathbf{z}_i(\mathbf{x}) = \tanh(\mathbf{W}_{s_i} [\mathbf{x}; \mathbf{g}(\mathbf{x})] + \mathbf{b}_{s_i}),
\label{eq:tree-weight}
\end{equation}
where $\mathbf{W}_{s_i} \in \mathbb{R}^{d \times 2d}$ and $\mathbf{b}_{s_i} \in \mathbb{R}^{d}$ are exclusive parameters for the $i$-th tree.
In the implementation, both networks are instantiated as low-rank bottlenecks with narrow hidden layers, requiring $\mathcal{O}(d)$ parameters per network.
This design gives each tree its own sample-dependent feature usage pattern.
Next, the score vector is converted into a binary mask via a top-$k$ selection operation:
\begin{equation}
k = \lfloor r \cdot d \rfloor, \quad \mathcal{I}_i = \text{top}_k(|\mathbf{z}_i(\mathbf{x})|), \quad m_{i,j} = \mathbb{I}[j \in \mathcal{I}_i],
\label{eq:sparsification}
\end{equation}
where $r \in (0,1]$ is the selection rate, and $\mathbb{I}[\cdot]$ is the indicator function.
This process yields a tree-specific feature vector $\mathbf{x}_i = \mathbf{x} \odot \mathbf{m}_i(\mathbf{x})$ for the i-th tree, where  $\mathbf{m}_i(\mathbf{x})$ is the mask with $m_{i,j}=1$ indicating the selection of the $j$-th feature.

The top-$k$ selection is discrete, and each tree's mask is produced by an independently initialized selector conditioned on the input and a global feature context signal.
This conditioning makes the masks sample-dependent, allowing every tree to exploit informative features across the high-dimensional space instead of being locked to a fixed random subset.
With shared UODN parameters, the masks are the sole source of difference among trees, and training the oblique splits across these views regularizes the model under limited samples.
During training, small Gaussian noise $\epsilon \sim \mathcal{N}(0,\sigma^2)$ is added to the masks, preventing the shared splits from overfitting to any single selection.
At inference, the noise is removed and each tree's binary mask is computed directly from the input.

\begin{figure}[!t]
  \centering
  \includegraphics[width=\columnwidth]{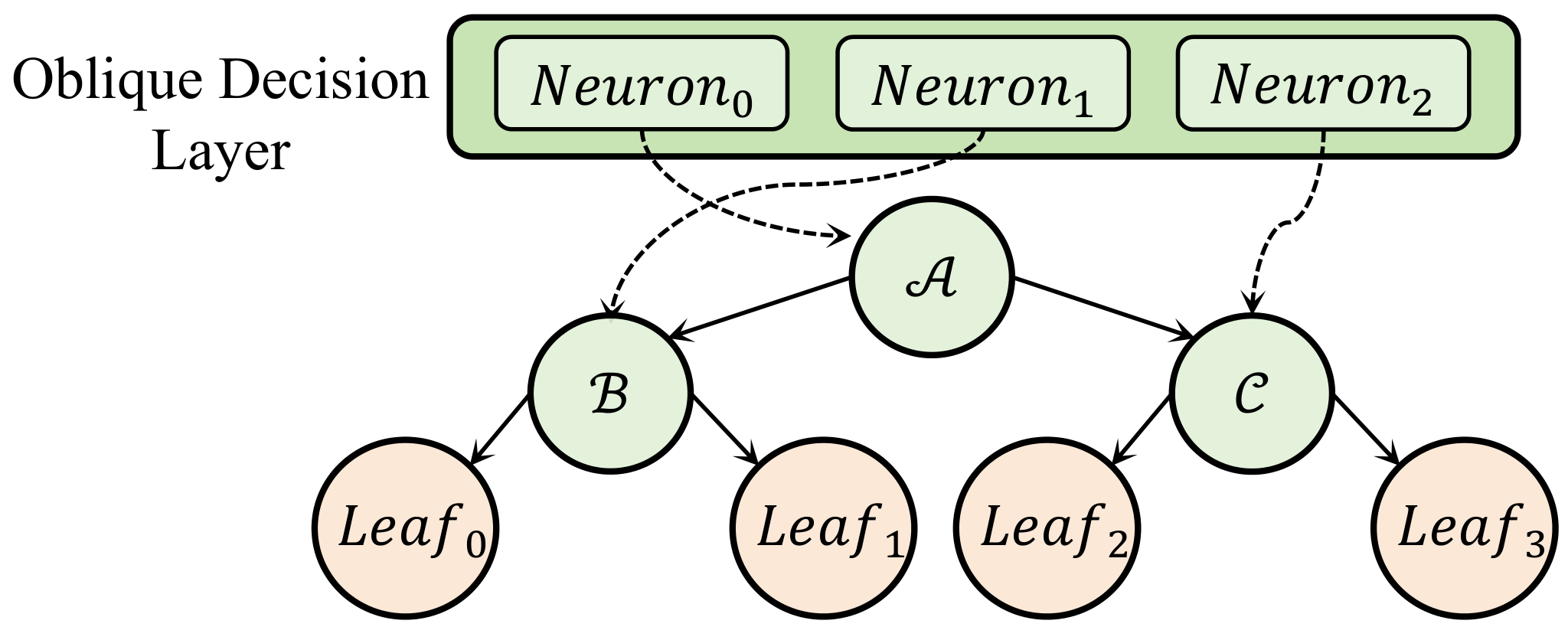}
  \caption{
    Illustration of the shared oblique decision network architecture and its trees equivalence (tree height = 2).
  }
  \label{fig:network-structure}
\end{figure}

\subsection{Unified Oblique Decision Network}
\label{subsec:decision-network}

After feature selection, DNOF processes the decision logic of all $N$ trees through a Unified Oblique Decision Network (UODN).
The UODN is a single-layer neural network with $M$ neurons (where $M = 2^H - 1$ is the number of internal nodes determined by tree height $H$) whose shared parameters $\Theta = \{\mathbf{W}, \mathbf{b}\}$ serve all trees.
We denote the per-tree decision function realized by UODN as $T(\cdot; \Theta)$. 
For the input $\mathbf{x}_i$ of the $i$-th tree, this network computes the activation value vector for all its internal nodes as $\mathbf{a}_i = \mathbf{W} \mathbf{x}_i + \mathbf{b} \in \mathbb{R}^M$, where $\mathbf{b} \in \mathbb{R}^M$ is the bias vector.
Each row of the weight matrix $\mathbf{W} \in \mathbb{R}^{M \times d}$ corresponds to an internal node in the shared oblique decision tree, responsible for learning an oblique splitting hyperplane. 
The network architecture and its equivalence to a forest of 2-height oblique decision trees are illustrated in Figure~\ref{fig:network-structure}. 
Parameter sharing controls model complexity to mitigate overfitting ~\cite{DBLP:conf/iclr/WenTB20}, while oblique hyperplanes provide greater expressive power than axis-aligned splits.

The decision process is implemented through differentiable operations. 
First, branch activation vectors $\mathbf{h}_i$ are constructed to soften the hard binary decisions:
\begin{equation}
\mathbf{h}_i = [\text{ReLU}(\mathbf{a}_i); \text{ReLU}(-\mathbf{a}_i)] \in \mathbb{R}^{2M}.
\label{eq:branch-activation}
\end{equation}
$a_{i,j}$ can be interpreted as the signed distance of the sample from the decision hyperplane of the $j$-th internal node. 
$\text{ReLU}(a_{i,j})$/$\text{ReLU}(-a_{i,j})$  transform its positive/negative deviation into the activation strength for the left/right branch respectively.

Subsequently, path activations are aggregated into leaf node scores $\mathbf{p}_i = \mathbf{L} \mathbf{h}_i \in \mathbb{R}^K$ using a fixed path matrix $\mathbf{L} \in \{0,1\}^{K \times 2M}$ that encodes the binary tree structure. 
The matrix $\mathbf{L}$ transforms the hard path selection into a differentiable soft path activation.
Consider a complete binary tree with height $H=2$. 
In this case, there are $M=3$ internal nodes ($\mathcal{A}$, $\mathcal{B}$, $\mathcal{C}$) and $K=4$ leaves. 
The branch activation vector $\mathbf{h}_i \in \mathbb{R}^{2M}$ (e.g., $\in \mathbb{R}^6$ when $H=2$) is structured such that its elements correspond to the activation strengths of specific branches: 
the first three elements correspond to the “left branch” activations of nodes $\mathcal{A}$, $\mathcal{B}$ and $\mathcal{C}$ (columns L0, L1, L2), and the last three elements correspond to their “right branch” activations (columns R0, R1, R2). 
The definition of the path matrix $\mathbf{L} \in \{0,1\}^{4 \times 6}$ is shown in Table~\ref{tab:path-matrix}.

\begin{table}[!t]
  \centering
  \small
  \begin{tabular}{@{}lccccccc@{}}
    \toprule
    Leaf & L0 & L1 & L2 & R0 & R1 & R2 & Path Description \\
    \midrule
    \textit{Leaf$_0$} & 1 & 1 & 0 & 0 & 0 & 0 & $\mathcal{A}(\text{left}) \to \mathcal{B}(\text{left})$ \\
    \textit{Leaf$_1$} & 1 & 0 & 0 & 0 & 1 & 0 & $\mathcal{A}(\text{left}) \to \mathcal{B}(\text{right})$ \\
    \textit{Leaf$_2$} & 0 & 0 & 0 & 1 & 0 & 1 & $\mathcal{A}(\text{right}) \to \mathcal{C}(\text{left})$ \\
    \textit{Leaf$_3$} & 0 & 0 & 0 & 1 & 0 & 0 & $\mathcal{A}(\text{right}) \to \mathcal{C}(\text{right})$ \\
    \bottomrule
  \end{tabular}
\caption{Path matrix $\mathbf{L}$ for an oblique decision tree of height $H=2$.
  Rows correspond to leaves, and columns correspond to branches (L0, L1, L2: left branches of nodes $\mathcal{A}$, $\mathcal{B}$, $\mathcal{C}$; R0, R1, R2: right branches).}
\label{tab:path-matrix}
  
\end{table}

For example, the score for \textit{Leaf$_2$} is calculated as: $p_{i,2} = \mathbf{L}_{2} \cdot \mathbf{h}_i = 0 \cdot h_{i,\text{L0}} + 0 \cdot h_{i,\text{L1}} + 0 \cdot h_{i,\text{L2}} + 1 \cdot h_{i,\text{R0}} + 0 \cdot h_{i,\text{R1}} + 1 \cdot h_{i,\text{R2}} = h_{i,\text{R0}} + h_{i,\text{R2}}$, which equals the sum of activation strengths along the path $\mathcal{A}$(right) $\to$ $\mathcal{C}$(left). 
During batch processing, internal node activations are computed in parallel via a single matrix multiplication, producing a leaf activation matrix $\mathbf{P} \in \mathbb{R}^{K \times N}$ per sample.
For a mini-batch of size $B$, these matrices are stacked to yield a tensor $\mathbf{P} \in \mathbb{R}^{B \times K \times N}$.

\subsection{Adaptive Ensemble and Loss Function}
\label{subsec:ensemble-loss}

To convert the leaf node activations into final class predictions, DNOF employs a multi-tree max-pooling operation.
During model initialization, each leaf of each tree is assigned a corresponding class $a^{(i)}_t \in \{1,\dots,C\}$, where $t$ indexes the leaf nodes.
For the $i$-th tree and class $c$, its support is computed as:
\begin{equation}
o_{i,c} = \max_{\{t \mid a^{(i)}_t = c\}} p_{i,t}.
\label{eq:tree-support}
\end{equation}
where $p_{i,t}$ is the activation score of leaf node $t$, and $a^{(i)}_t$ is its assigned class label.
The maximum activation among leaves assigned to each class $c$ forms the tree's prediction vector $\mathbf{o}_i \in \mathbb{R}^C$.

Tree predictions are integrated using learnable weights.
DNOF learns a vector of logits $\boldsymbol{\alpha}' \in \mathbb{R}^N$, normalized via Softmax to obtain the ensemble weight $\alpha_i$ for each tree:
\begin{equation}
\alpha_i = \frac{\exp(\alpha'_i)}{\sum_{j=1}^N \exp(\alpha'_j)}, \quad \mathbf{y} = \sum_{i=1}^N \alpha_i \mathbf{o}_i.
\label{eq:ensemble-weights}
\end{equation}
The final prediction is $\hat{y} = \arg\max_c y_c$. The entire model is trained end-to-end by minimizing the standard cross-entropy loss:
\begin{equation}
\mathcal{L} = -\frac{1}{B} \sum_{b=1}^B \sum_{c=1}^C \bar{y}_c^{(b)} \log \left( \frac{\exp(y_c^{(b)})}{\sum_{c'=1}^C \exp(y_{c'}^{(b)})} \right),
\label{eq:cross-entropy-loss}
\end{equation}
where $B$ is the batch size, and $\bar{y}_c^{(b)}$ is the $c$-th component of the one-hot encoded ground-truth label for the $b$-th sample.
Here, $\mathbf{1}_N \in \mathbb{R}^N$ denotes an all-ones vector, which is used to broadcast the bias term $\mathbf{b}$ across all trees.

\subsection{Generalization Error Bound Analysis}
\label{subsec:theoretical-analysis}

Based on Rademacher complexity, the generalization error upper bound of DNOF satisfies with probability $1-\delta$ (where $\delta \in (0,1)$ is the confidence parameter):
\begin{equation}
\begin{split}
R(f) \leq \hat{R}_n(f) &+ \frac{2}{\sqrt{n}} \left[ \mathcal{O}(\sqrt{d 2^H}) + \mathcal{O}(\sqrt{N d^2 \log(1/r)}) \right] \\
&+ \mathcal{O}\left( \sqrt{\frac{\log(1/\delta)}{n}} \right).
\end{split}
\label{eq:generalization-bound}
\end{equation}

This bound provides several insights into the generalization behavior of DNOF:
\begin{itemize}
  \item The generalization gap decreases at a rate of $\mathcal{O}(1/\sqrt{n})$, indicating stable convergence under limited samples.
  \item The decision network complexity term $\mathcal{O}(\sqrt{d 2^H})$ is independent of the number of trees $N$, highlighting that parameter sharing effectively controls model capacity.
  \item The feature selector complexity term $\mathcal{O}(\sqrt{N d^2 \log(1/r)})$ dominates in high-dimensional settings, showing that feature selection plays a critical role in controlling generalization risk.
  \item The selection rate $r$ regulates model capacity through $\log(1/r)$, providing a trade-off between sparsity and expressiveness.
\end{itemize}
The bound indicates that DNOF achieves controlled model complexity while mitigating high-dimensional risks, making it suited for HDLSS scenarios.

The problem setup, notation, detailed implementation, complexity analysis, and generalization error bound derivation are provided in the Supplementary Material.

\section{Experiments}
\label{sec:experiments}

\subsection{Experimental Setup}
\label{subsec:setup}

\paragraph{Datasets and Evaluation Metrics} The experiments were conducted on 32 public datasets collected from OpenML~\cite{vanschoren2014openml} and scikit-feature~\cite{li2017feature}, with feature dimensions ranging from 856 to 54,621 and instance counts from 50 to 1,545.
The Min-Max normalization method is used to process the datasets. 
We employ the F1(Macro) score as the primary evaluation metric to comprehensively assess model performance. 
All models were run with 5 repetitions of 5-fold cross-validation on each dataset, and the results were analyzed using the Friedman test with a significance level of $\alpha = 0.05$ followed by the Nemenyi post-hoc test.

\begin{figure}[!t]
  \centering
  \includegraphics[width=\columnwidth]{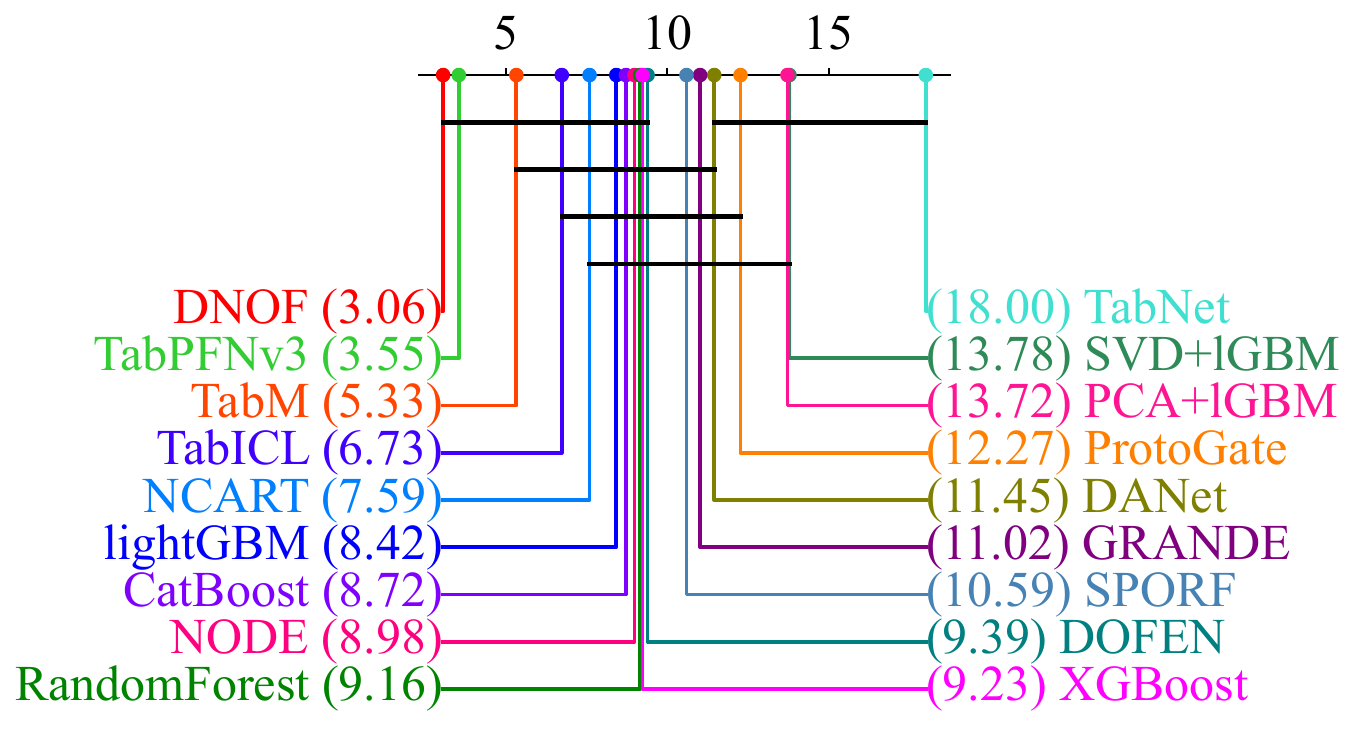}
  \caption{Critical difference diagram of the Friedman test for F1 score comparison across 18 methods.}
  \label{fig:f1-cd-diagram}
\end{figure}

\paragraph{Compared Algorithms} Our experiments are compared with 17 methods: 
(1) 7 classic methods, including 4 ensemble models (RandomForest, XGBoost, LightGBM, CatBoost), 1 oblique tree forest (SPORF) and 2 dimensionality reduction methods (PCA and SVD).  
Since these dimensionality reduction algorithms are non-end-to-end, we evaluate them via a downstream LightGBM.
(2) 10 deep tabular learning methods, including 4 neural decision forests (NODE, NCART, GRANDE, DOFEN), 4 deep tabular learning networks (TabNet, DANet, ProtoGate, TabM). 
All methods use official implementations with the recommended hyperparameters, and a validation set is used during training.
Two pre-trained models (TabICL, TabPFN(v3)) are introduced as references. 
Since pre-trained parameters need to be loaded, they are run using the official optimization implementations.

Due to page limits, the comparison with further recent models (including GOTabPFN, LLSPIN, STG, TabPFN-Wide, and BART), detailed dataset statistics, baselines introduction, full experiments results, results under additional evaluation metrics, ablation variants and results, tree diversity statistics, hyperparameter sensitivity results, and efficiency results are provided in the Supplementary Material.

\subsection{Comparative Experiments}
\label{subsec:comparative}

The Friedman test ($\tau_F = 244.49$, $p < 0.05$) confirms statistically significant differences among all 18 methods.
The critical difference diagram (Figure~\ref{fig:f1-cd-diagram}) shows that DNOF achieves the best average ranking (3.06).
TabPFNv3 (3.55) ranks second, benefiting from its in-context learning prior, though it relies on a fixed architecture that limits adaptability in high-dimensional scenarios.
Among classic tree ensembles, LightGBM (8.42) and CatBoost (8.72) demonstrate strong competitiveness, validating the effectiveness of GBDT-style methods, yet their greedy axis-aligned splitting restricts expressiveness.
Among deep tabular methods, TabM (5.33) achieves competitive results through implicit MLP integration with parameter sharing, and TabICL (6.73) obtains medium-high performance via pre-trained in-context learning.
NCART (7.59) performs well by integrating decision trees into residual networks, while NODE (8.78) and DOFEN (9.18) show moderate performance due to per-tree independent parameters that increase model complexity.
GRANDE (10.86) ranks lower despite its large-scale ensemble. Its per-tree parameters scale with input dimensions and cause instability.
SPORF (10.17) demonstrates that classical oblique random projections provide limited gains over GBDTs.
TabNet (18.00) achieves the lowest ranking, indicating that sequentially trained attention modules are prone to overfitting with limited samples.
DANet (11.39) and ProtoGate (12.44) suffer from high model capacity hard to optimize with scarce learning signals.
Dimensionality reduction approaches (PCA+LightGBM: 13.72, SVD+LightGBM: 13.78) underperform as non-end-to-end projection loses discriminative information.
Overall, DNOF's top ranking validates that independent tree-diverse feature gating combined with shared oblique decisions provides a suitable inductive bias for HDLSS learning.

\begin{figure}[!t]
  \centering
  \includegraphics[width=\columnwidth]{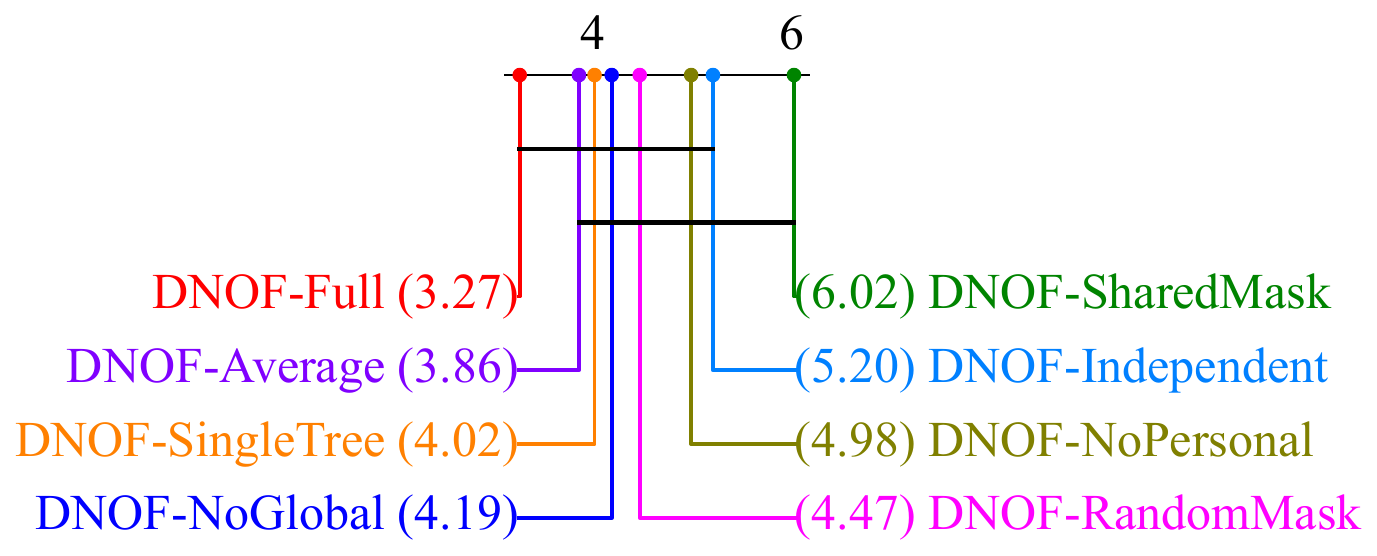}
  \caption{
    Critical difference diagram of the Friedman test for Ablation study.
  }
  \label{fig:ablation-results}
\end{figure}

\begin{figure*}[!t]
  \centering
  \includegraphics[width=\textwidth]{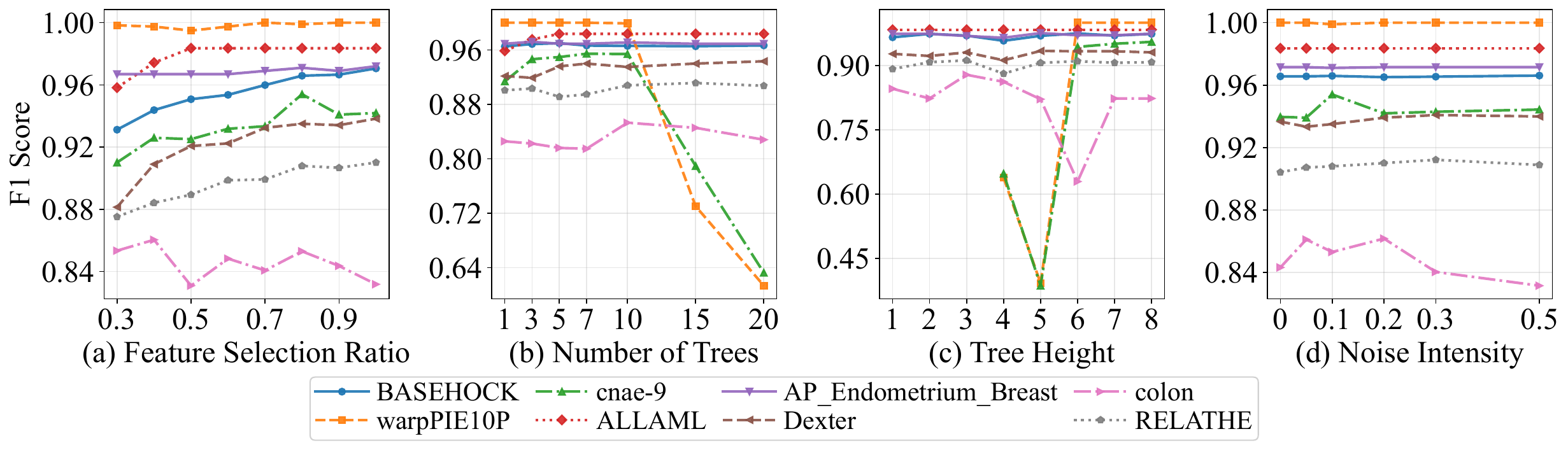}
  \caption{
    Hyperparameter sensitivity analysis across eight representative datasets.
    (a) Feature selection rate;
    (b) Number of trees;
    (c) Tree height;
    (d) Noise Intensity.
  }
  \label{fig:hyperparameter-sensitivity}
\end{figure*}

\begin{figure*}[!t]
  \centering
  \includegraphics[width=\textwidth]{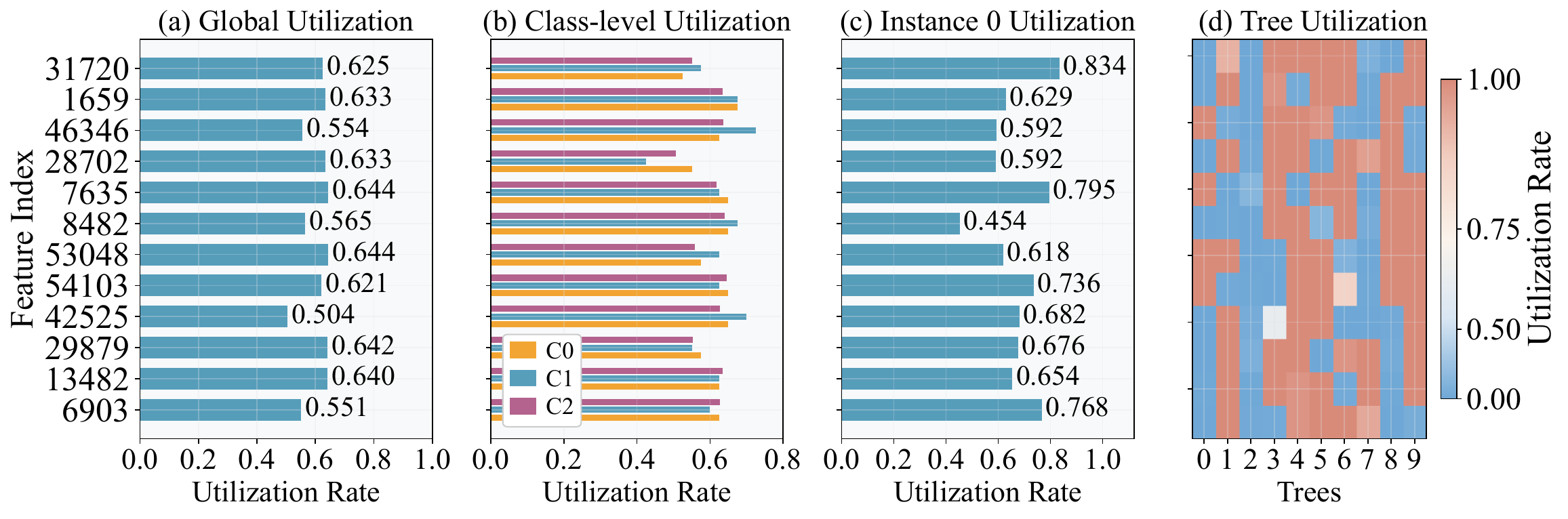}
  \caption{
    DNOF's multi-level feature utilization analysis on the ovarianTumour dataset.
    (a) Global feature utilization (12 features with the largest variance across trees);
    (b) Class-level feature utilization for three classes (C0--C2);
    (c) Instance-level feature utilization for instance 0;
    (d) Heatmap visualization of feature selection patterns across different trees, demonstrating diversity (the color scale is power-law normalized with $\gamma=2.2$).
  }
  \label{fig:feature-analysis}
\end{figure*}

\subsection{Ablation Study}
\label{subsec:ablation}
We design 8 ablation variants to systematically evaluate the contribution of each component in the DNOF architecture.
The Friedman test ($\tau_F = 28.23$, $p < 0.05$) confirms statistically significant differences among variants, with DNOF-Full achieving the best average ranking (3.27).
Replacing the gating with fixed random masks (DNOF-RandomMask, 4.47) also degrades performance, verifying that the benefit stems from instance-aware feature gating rather than random feature perturbation.
Disabling global feature context (DNOF-NoGlobal, 4.19) or replacing adaptive ensemble weighting with simple averaging (DNOF-Average, 3.86) causes moderate decline, indicating that both mechanisms provide complementary benefits.
Variants that remove tree-specific personalization degrade notably, with DNOF-NoPersonal (4.98) and DNOF-SharedMask (6.02).
The latter forces all trees to share a single gating network and ranks last, highlighting the critical importance of independent per-tree feature subspaces.
Replacing parameter sharing with independent tree parameters (DNOF-Independent, 5.20) yields a performance drop, verifying that sharing controls complexity and mitigates overfitting.
DNOF-SingleTree (4.02) confirms that ensemble forest construction improves robustness over a single tree.
Overall, all components contribute positively, with independent tree-diverse feature selection having the most significant impact.

\subsection{Hyperparameter Sensitivity}
\label{subsec:hyperparameter-sensitivity}

This section presents sensitivity analysis for four key hyperparameters of DNOF: feature selection rate, number of trees, tree height, and gating noise intensity. 
Results from eight representative datasets are shown in Figure~\ref{fig:hyperparameter-sensitivity}.
\textbf{feature selection} controls the proportion of features retained for each tree. 
Model performance steadily improves as the selection rate increases, reaching saturation around 0.8. 
This indicates that selecting few features may cause information loss.
Regarding \textbf{the number of trees}, which determines the ensemble size and model diversity, performance increases up to approximately 10 trees, after which it plateaus.
This indicates that a moderate ensemble size already provides sufficient diversity, so the number of trees can be kept small to avoid excessive computational overhead.
Concerning \textbf{tree height}, which controls the expressive capacity of individual trees, most datasets peak between heights 3 and 6, while performance stays close to the best value over a wide range. 
This indicates that DNOF does not rely on deep trees, and medium heights balance expressiveness and overfitting risk. 
Regarding \textbf{noise intensity}, which regulates stochasticity in the gating mechanism, moderate noise (0.05--0.2) helps enhance model robustness, while excessive noise introduces too much interference. 
Overall, DNOF demonstrates strong robustness to hyperparameter variations, maintaining stable performance across a wide range of parameter settings.

\subsection{Interpretability}
\label{subsec:interpretability}

DNOF can explain how the model utilizes features by analyzing the feature masks of its trees at the global, class, and instance levels.
To demonstrate DNOF's capability for multi-level feature utilization, we use the OvarianTumour dataset as an example (see Figure~\ref{fig:feature-analysis}).
\textbf{Global Utilization} is the fraction of samples and trees whose masks retain each feature across the entire dataset, reflecting how often each feature is used.
The utilization of 12 features is shown in Figure~\ref{fig:feature-analysis} (a).
\textbf{Class-level Utilization} computes the same fraction within each class.
As shown in Figure~\ref{fig:feature-analysis} (b), feature 29879 has higher utilization for class 1 (0.725) than for classes 0 and 2 (0.625 and 0.637), indicating that feature usage varies across classes.
\textbf{Instance-level Utilization} weights the masks of all trees for a given instance with adaptive weights, showing which features the ensemble uses for that instance.
As shown in Figure~\ref{fig:feature-analysis} (c), feature 31720 has a utilization of 0.834 on instance 0, above its global value of 0.625, while feature 8482 drops to 0.454 (global 0.565), showing that feature usage varies across instances.

We visualize the diversity of features across different trees through heatmaps (Figure~\ref{fig:feature-analysis}(d)).
For example, trees 1, 5, and 6 tend to select feature 1659 for decisions, while trees 0, 2, and 4 tend to ignore it, indicating that different trees in DNOF use different feature spaces.
These selections allow the ensemble to cover features beyond those used by any single tree.
Overall, DNOF provides interpretable insights at global, class, and instance levels while preserving diversity across trees, offering a fine-grained view of its feature usage.

\begin{figure}[!t]
  \centering
  \includegraphics[width=\columnwidth]{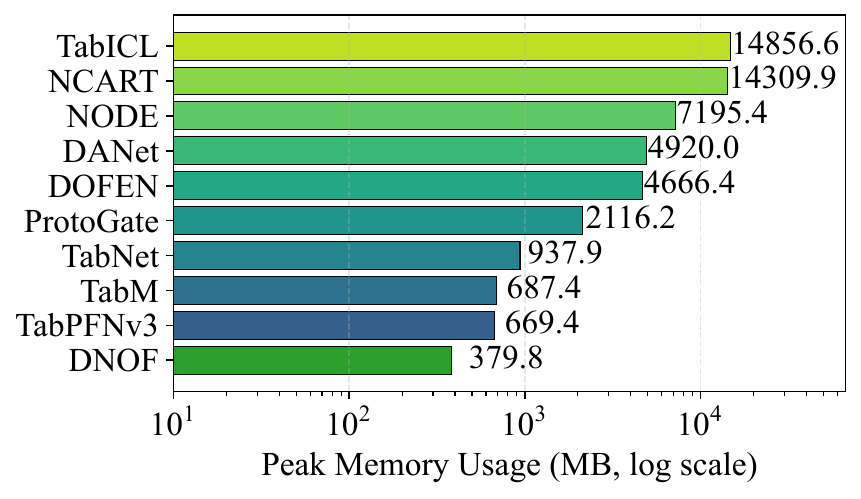}
  \caption{Average peak memory usage (MB) comparison of deep learning models.}
  \label{fig:memory-comparison}
\end{figure}

\subsection{Memory Efficiency}
\label{subsec:efficiency}

We compare the average peak GPU memory usage across all datasets (Figure~\ref{fig:memory-comparison}).
DNOF exhibits excellent memory efficiency, with its average peak memory consumption lower than all compared deep learning methods. 
This primarily benefits from its parameter-sharing design, which keeps the model size independent of feature dimensionality, and its feature selection, which avoids explicitly modeling high-order feature interactions. 
In contrast, neural decision forest methods (NODE, DOFEN, NCART) show high memory consumption due to per-tree independent parameters or complex attention matrices. 
Among them, TabICL has the highest memory overhead since its column embedding stage treats each feature as a token, leading to rapidly growing attention costs as feature dimension increases. 
Overall, DNOF demonstrates a better trade-off between performance and resource consumption for HDLSS data learning tasks.

\begin{figure}[!t]
  \centering
  \includegraphics[width=\columnwidth]{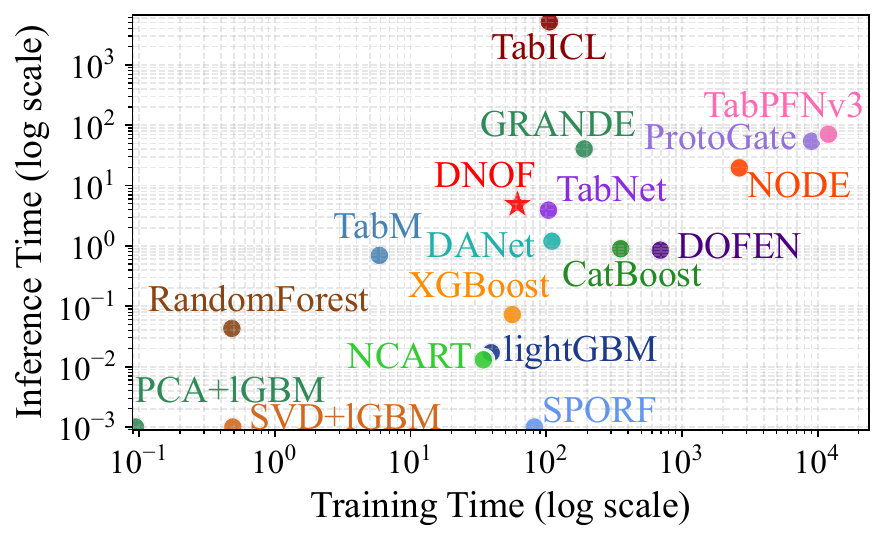}
  \caption{Training time and inference time (seconds) scatter plots (ovarianTumour dataset).}
  \label{fig:runtime-comparison}
\end{figure}

\subsection{Runtime}
Using the ovarianTumour dataset as an example, we visualize the training and inference times of all algorithms (Figure~\ref{fig:runtime-comparison}).
Classical tree ensemble models (e.g., RandomForest) exhibit the fastest runtime due to their efficient implementation. 
DNOF requires higher training time, as it incorporates feature selection and neural decision components, yet its runtime is significantly lower than neural decision forests (NODE, DOFEN, ProtoGate) and in-context learning methods (TabICL). 
Overall, DNOF achieves a practical trade-off between computational cost and predictive performance for high-dimensional tabular learning scenarios.

\section{Conclusion}
\label{sec:conclusion}
This paper presents DNOF, a neural oblique forest designed for HDLSS tabular learning.
Each tree is equipped with an independent feature gating network that produces tree-specific sparse feature subspaces, while a shared UODN constructs expressive oblique decision boundaries with controlled complexity.
By producing input-dependent, tree-specific feature subspaces, DNOF demonstrates that structurally induced diversity can serve as an effective inductive bias for ensemble learning under HDLSS conditions. 
Extensive experiments demonstrate that DNOF consistently achieves superior predictive performance compared to state-of-the-art methods, while also maintaining strong efficiency and providing insight into feature utilization. 
Theoretical analysis provides generalization guarantees for the proposed model, and ablation studies further validate the contribution of each component. 
In future work, we plan to introduce adaptive structure learning mechanisms and explore more expressive feature modeling strategies. 

\bibliography{bib/IEEEabrv,bib/example_paper}

\appendix
\onecolumn
\setcounter{secnumdepth}{2}
\renewcommand{\topfraction}{1.0}
\renewcommand{\bottomfraction}{0.9}
\renewcommand{\textfraction}{0.02}
\renewcommand{\floatpagefraction}{0.9}
\renewcommand{\dbltopfraction}{1.0}
\renewcommand{\dblfloatpagefraction}{0.9}
\setcounter{topnumber}{3}
\setcounter{bottomnumber}{2}
\setcounter{totalnumber}{5}
\renewcommand{\arraystretch}{0.9}
\begin{center}
{\LARGE\bfseries Supplementary Material}
\end{center}
\input{supp_body.tex}

\end{document}

%% file: supp_body.tex
\section{Problem Setup and Notation}
\label{sec:problem-setup}

Consider a supervised classification problem with training set $\mathcal{S} = \{(\mathbf{x}_i, y_i)\}_{i=1}^n$ sampled i.i.d. from distribution $\mathcal{D}$, where $\mathbf{x}_i \in \mathbb{R}^d$ are feature vectors and $y_i \in \{1, \dots, C\}$ are class labels. 
We employ a bounded loss function $\ell: \mathbb{R}^C \times [C] \to [0, 1]$ that is 1-Lipschitz continuous with respect to its first argument. 
The standard cross-entropy loss in classification tasks can satisfy this condition through appropriate scaling.

For the DNOF, denoted as $f(\mathbf{x}; \Theta, \boldsymbol{\alpha}, \{\mathbf{W}_{s_i}, \mathbf{b}_{s_i}\}_{i=1}^N)$, the parameters include: 
the shared decision network weight matrix $\mathbf{W} \in \mathbb{R}^{M\times d}$ and bias vector $\mathbf{b} \in \mathbb{R}^M$, where $H$ is the tree height, $M = 2^H - 1$ is the number of internal nodes, and $K = 2^H$ is the number of leaf nodes; 
the adaptive weight parameters $\boldsymbol{\alpha}' = [\alpha'_1, \dots, \alpha'_N]^\top \in \mathbb{R}^N$, which are normalized via softmax to obtain coefficients $\alpha_i = \exp(\alpha'_i)/\sum_j\exp(\alpha'_j)$ for each tree; 
and the parameters of $N$ tree-specific feature selectors $\mathbf{W}_{s_i} \in \mathbb{R}^{d\times 2d}$ and $\mathbf{b}_{s_i} \in \mathbb{R}^d$ for $i=1,\dots,N$. 
The path matrix $\mathbf{L} \in \{0,1\}^{K\times 2M}$ is uniquely determined by the tree structure and does not participate in training, with $\mathbf{L}_{k,j} = 1$ if and only if the path from the root to leaf $k$ passes through the $j$-th branch. 

For the theoretical analysis section, the empirical risk of the model is defined as $\hat{R}_n(f) = \frac{1}{n}\sum_{i=1}^n \ell(f(\mathbf{x}_i), y_i)$, and the expected risk is defined as $R(f) = \mathbb{E}_{(\mathbf{x},y)\sim\mathcal{D}}[\ell(f(\mathbf{x}), y)]$. 
Our goal is to establish an upper bound on the generalization error from empirical risk to expected risk.

\Cref{tab:symbol-table} provides a summary of the mathematical notation used throughout the paper.
\begin{table}[htp]
  \centering
  \caption{Mathematical notation used in the DNOF framework.
  The symbols are organized by their functional domains.}
  \label{tab:symbol-table}
  \small
  \begin{tabular}{lp{0.7\linewidth}}
    \toprule
    \textbf{Symbol} & \textbf{Description} \\
    \midrule
    
    \multicolumn{2}{l}{\textbf{Basic Parameters}} \\
    $d$ & Original feature dimension \\
    $N$ & Number of trees in the forest \\
    $\mathbf{1}_N$ & All-ones vector of length $N$ ($\mathbf{1}_N = [1, 1, \dots, 1]^\top \in \mathbb{R}^N$) \\
    $H$ & Height of each oblique decision tree \\
    $M$ & Number of internal nodes in a tree ($M = 2^H - 1$) \\
    $K$ & Number of leaf nodes in a tree ($K = 2^H$) \\
    $C$ & Number of classes in the classification task \\
    $r$ & Feature selection rate ($r \in (0,1]$) \\
    $k$ & Number of features selected per tree ($k = \lfloor r \cdot d \rfloor$) \\
    $B$ & Batch size during training \\
    $n$ & Number of training samples \\
    \midrule
    
    \multicolumn{2}{l}{\textbf{Input and Output}} \\
    $\mathbf{x}$ & Input feature vector ($\mathbf{x} \in \mathbb{R}^d$) \\
    $y$ & True class label ($y \in \{1, \dots, C\}$) \\
    $\hat{y}$ & Predicted class label \\
    $f(\mathbf{x})$ & DNOF model output \\
    \midrule
    
    \multicolumn{2}{l}{\textbf{Feature Selection Components}} \\
    $\mathbf{g}(\mathbf{x})$ & Global context vector from the context network \\
    $\mathbf{W}_g, \mathbf{b}_g$ & Weight matrix and bias of global context network \\
    $\mathbf{z}_i(\mathbf{x})$ & Feature scores for $i$-th tree \\
    $\mathbf{W}_{s_i}, \mathbf{b}_{s_i}$ & Weight matrix and bias of $i$-th tree's feature selector \\
    $\mathbf{m}_i(\mathbf{x})$ & Binary feature mask for $i$-th tree ($\mathbf{m}_i \in \{0,1\}^d$) \\
    $\mathcal{I}_i$ & Set of indices of top-$k$ selected features for $i$-th tree \\
    $\mathbf{x}_i$ & Tree-specific feature vector for $i$-th tree ($\mathbf{x}_i = \mathbf{x} \odot \mathbf{m}_i$) \\
    $\epsilon$ & Gaussian noise added to masks during training ($\epsilon \sim \mathcal{N}(0,\sigma^2)$) \\
    \midrule
    
    \multicolumn{2}{l}{\textbf{Unified Oblique Decision Network Components}} \\
    $\Theta$ & Parameters of UODN ($\Theta = \{\mathbf{W}, \mathbf{b}\}$) \\
    $\mathbf{W}$ & Weight matrix of UODN ($\mathbf{W} \in \mathbb{R}^{M \times d}$) \\
    $\mathbf{b}$ & Bias vector of UODN ($\mathbf{b} \in \mathbb{R}^M$) \\
    $\mathbf{a}_i$ & Activation values for internal nodes of $i$-th tree ($\mathbf{a}_i \in \mathbb{R}^M$) \\
    $\mathbf{A}$ & Internal node activation matrix for all trees ($\mathbf{A} = [\mathbf{a}_1, \dots, \mathbf{a}_N] \in \mathbb{R}^{M \times N}$) \\
    $\mathbf{h}_i$ & Branch activation vector for $i$-th tree ($\mathbf{h}_i \in \mathbb{R}^{2M}$) \\
    $\mathbf{H}$ & Branch activation matrix for all trees ($\mathbf{H} = [\mathbf{h}_1, \dots, \mathbf{h}_N] \in \mathbb{R}^{2M \times N}$) \\
    $\mathbf{L}$ & Path matrix encoding tree structure ($\mathbf{L} \in \{0,1\}^{K \times 2M}$) \\
    $\mathbf{p}_i$ & Leaf node activation scores for $i$-th tree ($\mathbf{p}_i \in \mathbb{R}^K$) \\
    $\mathbf{P}$ & Batch leaf activation tensor ($\mathbf{P} \in \mathbb{R}^{B \times N \times K}$) \\
    \midrule
    
    \multicolumn{2}{l}{\textbf{Ensemble Components, Loss Function and Optimization}} \\
    $\mathbf{o}_i$ & Prediction vector of $i$-th tree ($\mathbf{o}_i \in \mathbb{R}^C$) \\
    $a^{(i)}_k$ & Class assignment for $k$-th leaf of $i$-th tree \\
    $\boldsymbol{\alpha}'$ & Unnormalized ensemble weight logits ($\boldsymbol{\alpha}' \in \mathbb{R}^N$) \\
    $\alpha_i$ & Normalized ensemble weight for $i$-th tree \\
    $\mathbf{y}$ & Final prediction vector after ensemble ($\mathbf{y} \in \mathbb{R}^C$) \\
    $\mathcal{L}$ & Cross-entropy loss function \\
    $\bar{y}_c$ & One-hot encoding of true label for class $c$ \\
    \midrule
    
    \multicolumn{2}{l}{\textbf{Theoretical Analysis}} \\
    $R(f)$ & Expected risk of model $f$ \\
    $\hat{R}_n(f)$ & Empirical risk on training set \\
    $\widehat{\mathcal{R}}_n(\mathcal{H})$ & Empirical Rademacher complexity of hypothesis space $\mathcal{H}$ \\
    $\delta$ & Confidence parameter in generalization bounds \\
    $B_W, B_b, B_s, B_\alpha, B_x$ & Parameter norm bounds for theoretical analysis \\
    $\gamma$ & Constant factor in complexity bounds \\
    \bottomrule
  \end{tabular}
\end{table}

\section{Pseudocode}
\label{app:pseudocode}

This section provides the detailed pseudocode for the two core components of DNOF: the tree-specific feature mask generation process and the complete forward propagation procedure.

\begin{algorithm}[ht]
  \caption{Tree-specific Feature Mask Generation}
  \label{alg:feature-mask}
  \begin{algorithmic}
    \STATE {\bfseries Input:} input sample $\mathbf{x} \in \mathbb{R}^d$,
    global context vector $\mathbf{g} \in \mathbb{R}^d$,
    feature selection rate $r \in (0,1]$, 
    noise standard deviation $\sigma$ ($>0$ for training, $=0$ for inference)
    \STATE {\bfseries Parameters:} tree feature selector parameters $\{\mathbf{W}_{s_i} \in \mathbb{R}^{d \times 2d}, \mathbf{b}_{s_i} \in \mathbb{R}^d\}_{i=1}^N$
    \STATE {\bfseries Output:} tree feature masks $\{\mathbf{m}_i \in \{0,1\}^d\}_{i=1}^N$ or noisy versions $\{\tilde{\mathbf{m}}_i \in [0,1]^d\}_{i=1}^N$

    \STATE $k \leftarrow \lfloor r \cdot d \rfloor$  
    
    \STATE Step 1: Generate feature scores for all trees
    \FOR{$i = 1$ to $N$}
    \STATE $\mathbf{z}_i \leftarrow \tanh(\mathbf{W}_{s_i} [\mathbf{x}; \mathbf{g}] + \mathbf{b}_{s_i}) \in \mathbb{R}^d$ 
    \ENDFOR
    
    \IF{inference mode}
    \STATE Step 2: Generate hard masks (inference mode)
    \FOR{$i = 1$ to $N$}
    \STATE $\mathcal{I}_i \leftarrow \text{top}_k(|\mathbf{z}_i|)$ 
    \STATE $\mathbf{m}_i \leftarrow \mathbf{0}^d$
    \STATE $\mathbf{m}_i[\mathcal{I}_i] \leftarrow 1$
    \ENDFOR
    \STATE \textbf{return} $\{\mathbf{m}_i\}_{i=1}^N$
    \ELSE
    \STATE Step 3: Generate noisy masks (training mode)
    \FOR{$i = 1$ to $N$}
    \STATE $\mathcal{I}_i \leftarrow \text{top}_k(|\mathbf{z}_i|)$
    \STATE $\mathbf{m}_i \leftarrow \mathbf{0}^d$
    \STATE $\mathbf{m}_i[\mathcal{I}_i] \leftarrow 1$
    \STATE $\boldsymbol{\epsilon}_i \sim \mathcal{N}(\mathbf{0}, \sigma^2 \mathbf{I}_d)$ 
    \STATE $\tilde{\mathbf{m}}_i \leftarrow \text{clip}(\mathbf{m}_i + \boldsymbol{\epsilon}_i, 0, 1)$
    \ENDFOR
    \STATE \textbf{return} $\{\tilde{\mathbf{m}}_i\}_{i=1}^N$
    \ENDIF
  \end{algorithmic}
\end{algorithm}

\begin{algorithm}[!t]
  \caption{DNOF Forward Propagation}
  \label{alg:dnof-forward}
  \begin{algorithmic}
    \STATE {\bfseries Input:} sample $\mathbf{x} \in \mathbb{R}^d$, 
    forest size $N$, tree height $H$, feature selection rate $r \in (0,1]$
    \STATE {\bfseries Parameters:} global context network $\mathbf{W}_g,\mathbf{b}_g$;
    tree feature selectors $\{\mathbf{W}_{s_i},\mathbf{b}_{s_i}\}_{i=1}^N$; 
    shared decision weights $\mathbf{W} \in \mathbb{R}^{M \times d}, \mathbf{b} \in \mathbb{R}^{M}$ where $M = 2^H-1$; 
    path matrix $\mathbf{L} \in \{0,1\}^{K \times 2M}$ where $K = 2^H$;
    adaptive ensemble weights $\boldsymbol{\alpha}' \in \mathbb{R}^N$; 
    leaf-class assignments $\{\mathbf{a}^{(i)}\in\{1,\dots,C\}^K\}_{i=1}^N$
    \STATE {\bfseries Output:} prediction vector $\mathbf{y} \in \mathbb{R}^C$
    
    \STATE Step 1: Compute global context
    \STATE $\mathbf{g} \leftarrow \text{ReLU}(\mathbf{W}_g \mathbf{x} + \mathbf{b}_g) \in \mathbb{R}^d$
    
    \STATE Step 2: Generate tree-specific feature masks
    \STATE $k \leftarrow \lfloor r \cdot d \rfloor$
    \FOR{$i = 1$ to $N$}
        \STATE $\mathbf{z}_i \leftarrow \tanh(\mathbf{W}_{s_i} [\mathbf{x}; \mathbf{g}] + \mathbf{b}_{s_i}) \in \mathbb{R}^d$ 
        \STATE $\mathcal{I}_i \leftarrow \text{top}_k(|\mathbf{z}_i|)$
        \STATE $\mathbf{m}_i \leftarrow \mathbf{0}^d$, $\mathbf{m}_i[\mathcal{I}_i] \leftarrow 1$ 
    \ENDFOR
    
    \STATE Step 3: Construct batched feature tensor
    \FOR{$i = 1$ to $N$}
        \STATE $\mathbf{x}_i \leftarrow \mathbf{x} \odot \mathbf{m}_i$
    \ENDFOR
    \STATE $\mathbf{X} \leftarrow [\mathbf{x}_1; \dots; \mathbf{x}_N]^\top \in \mathbb{R}^{d \times N}$
    
    \STATE Step 4: UODN
    \STATE $\mathbf{A} \leftarrow \mathbf{W} \mathbf{X} + \mathbf{b} \mathbf{1}_N^\top \in \mathbb{R}^{M \times N}$ 
    \STATE $\mathbf{H} \leftarrow [\text{ReLU}(\mathbf{A}); \text{ReLU}(-\mathbf{A})] \in \mathbb{R}^{2M \times N}$ 
    \STATE $\mathbf{P} \leftarrow \mathbf{L} \mathbf{H} \in \mathbb{R}^{K \times N}$ 

    \STATE Step 5: Multi-tree max-pooling
    \FOR{$i = 1$ to $N$}
        \FOR{$c = 1$ to $C$}
            \STATE $o_{i,c} \leftarrow \max\{\mathbf{P}[t,i] \mid t \in \{1,\dots,K\}, \mathbf{a}^{(i)}[t] = c\}$
        \ENDFOR
        \STATE $\mathbf{o}_i \leftarrow [o_{i,1},\dots,o_{i,C}]^\top$
    \ENDFOR
    
    \STATE Step 6: Adaptive ensemble
    \STATE $\boldsymbol{\alpha} \leftarrow \text{softmax}(\boldsymbol{\alpha}') \in \mathbb{R}^N$
    \STATE $\mathbf{y} \leftarrow \sum_{i=1}^N \alpha_i \mathbf{o}_i \in \mathbb{R}^C$

    \STATE \textbf{return} $\mathbf{y}$
  \end{algorithmic}
\end{algorithm}

\section{Discussion on the Mechanism}
\label{app:gating-discussion}

Each selector acts as an input-conditioned projection that maps a sample to a feature score vector, and the hard top-$k$ operation in Algorithm~\ref{alg:feature-mask} turns this vector into a binary view. 
The forest thus obtains one distinct view per tree by construction, and each view adapts to the sample through the global context signal. 
The shared decision network and the ensemble weights are optimized over these views, which keeps the trainable capacity concentrated in the components that all trees share.

Under the shared UODN parameters, the per-tree masks are the sole source of difference among trees. 
If all trees used the same mask, the forest would collapse to a single tree. 
The ablation results in Section~\ref{app:ablation-variants} confirm this, with DNOF-SharedMask (6.02) and DNOF-NoPersonal (4.98) ranking worst among the eight variants while DNOF-Full achieves the best average rank of 3.27. 
Training one set of oblique splits across many input-dependent views also acts as a regularizer under limited samples, in the spirit of viewing dropout as an ensemble of weight-sharing subnetworks.
This explains why DNOF-Independent (5.20), which assigns separate parameters to each tree, underperforms the shared model when samples are scarce.

Fixed random subspaces permanently exclude a subset of features from each tree, so informative features that fall outside the assigned subset are never visible to that tree. 
The input-dependent masks avoid this limitation, since every feature can be selected for suitable inputs, and the global context signal steers the selection toward informative regions of the feature space. 
DNOF-RandomMask (4.47), which freezes random masks of the same density, falls behind DNOF-Full (3.27), confirming that the benefit comes from input-dependent views rather than from arbitrary subspace diversity alone. 
The training-time mask noise further diversifies these views, and the parameter sensitivity analysis shows that a nonzero noise level improves robustness over the noiseless setting.

\section{Complexity Analysis}
\label{app:complexity}

This section provides a complexity analysis of the DNOF, including computational complexity and space complexity.

\subsection{Computational Complexity}
\label{subsec:computational-complexity}

Let $d$ be the feature dimension, $N$ the number of trees, $H$ the tree height, $K = 2^H$ the number of leaf nodes, $M = 2^H - 1$ the number of internal nodes, $C$ the number of classes, $r \in (0,1]$ the feature selection rate, and $B$ the batch size.

The forward propagation complexity of DNOF consists of four main components.
The \textbf{global feature context network} is a low-rank bottleneck whose forward pass costs $\mathcal{O}(d)$.
The \textbf{tree-level feature mask generation} requires computing feature weights for each of the $N$ trees. 
Each tree's selector is a low-rank bottleneck with forward cost $\mathcal{O}(d)$, giving $\mathcal{O}(N d)$ for this stage. The subsequent top-$k$ selection operation has a complexity of $\mathcal{O}(N d \log d)$, which dominates the selector computation.
The \textbf{UODN} computation is implemented through batch processing, where features from all trees are stacked and processed via a single matrix multiplication with complexity $\mathcal{O}(N d 2^H)$.
The \textbf{max-pooling and adaptive ensemble} complexity is $\mathcal{O}(N 2^H C)$.
The total forward propagation complexity is therefore a sum of the contributions from all components:
\begin{equation}
\mathcal{O}_{\text{forward}} = \mathcal{O}(N d \log d + N d 2^H + N 2^H C)
\label{eq:forward-complexity}
\end{equation}
where the decision-network term $\mathcal{O}(N d 2^H)$ dominates for typical tree heights.

With feature selection enabled, each tree processes only $k = r d$ features, reducing the decision network computation complexity from $\mathcal{O}(N d 2^H)$ to $\mathcal{O}(r N d 2^H)$.
The total forward complexity with feature selection becomes:
\begin{equation}
\mathcal{O}_{\text{forward}}^{\text{gated}} = \mathcal{O}(N d \log d + r N d 2^H + N 2^H C)
\label{eq:gated-complexity}
\end{equation}

\subsection{Space Complexity}
\label{subsec:memory-complexity}

The parameter memory consumption of DNOF primarily comes from several learnable components. 
The global feature context network parameters require $\mathcal{O}(d)$, the $N$ tree-level feature selectors require $\mathcal{O}(N d)$, the shared decision network parameters require $\mathcal{O}(d 2^H)$, and the adaptive parameters require $\mathcal{O}(N)$.
The total parameter count is therefore $\mathcal{O}(N d + d 2^H)$, which grows linearly in the feature dimension and accounts for the low peak memory reported in the experiments.

Notably, the decision network parameters $\Theta = \{\mathbf{W}, \mathbf{b}\}$ are shared among all $N$ trees, achieving parameter compression compared to traditional forests where each tree stores independent parameters with complexity $\mathcal{O}(N d 2^H)$. 
The compression ratio is approximately $N$.

The activation memory during forward propagation includes: feature masks $\mathcal{O}(N d)$, decision intermediate variables $\mathcal{O}(N 2^H)$, and leaf activations $\mathcal{O}(N 2^H)$, totaling $\mathcal{O}(N(d + 2^H))$. 
In batch training, the memory consumption becomes $\mathcal{O}(B N(d + 2^H))$.

\section{Generalization Error Analysis}
\label{app:generalization}

\subsection{Hypothesis Space Definition}
\label{subsec:hypothesis-space}

For theoretical analysis, we need to specify the range of model parameters. 
Define the hypothesis space $\mathcal{H}$ of DNOF as the set of all models $f$ satisfying the following constraints:
\begin{enumerate}
    \item The Frobenius norm of the decision network weight matrix is bounded: $\|\mathbf{W}\|_F \leq B_W$, and the $\ell_2$ norm of the bias vector is bounded: $\|\mathbf{b}\|_2 \leq B_b$.
    
    \item For each feature selector, the weight matrix and bias satisfy: $\|\mathbf{W}_{s_i}\|_F \leq B_s$, $\|\mathbf{b}_{s_i}\|_2 \leq B_b^s$, for all $i=1,\dots,N$.
    
    \item The $\ell_2$ norm of the adaptive weight parameter vector is bounded: $\|\boldsymbol{\alpha}'\|_2 \leq B_\alpha$.
    
    \item The feature selection rate $r = k/d$ lies in the interval $[r_{\min}, r_{\max}] \subset (0,1]$, where $k = \lfloor r d \rfloor$ is the number of features selected per tree.
    
    \item The $\ell_2$ norm of input feature vectors is uniformly bounded: for any sample $\mathbf{x}$ drawn from the distribution, $\|\mathbf{x}\|_2 \leq B_x$.
    
    \item The activation functions satisfy Lipschitz continuity: the ReLU function used in global feature context network is 1-Lipschitz, and the tanh function used internally in feature selectors is $L_{\tanh}$-Lipschitz on the interval $[-B,B]$, where $B$ is the upper bound of the input.
\end{enumerate}
The bounds $B_W, B_b, B_s, B_b^s, B_\alpha, B_x, r_{\min}, r_{\max}$ are all finite positive constants.

\subsection{Rademacher Complexity}
\label{subsec:rademacher-complexity}

To analyze the generalization performance of DNOF, we first employ Rademacher complexity to characterize the richness of its hypothesis space. 
Given a sample set $\mathcal{S} = \{\mathbf{x}_1,\dots,\mathbf{x}_n\}$, the empirical Rademacher complexity of a function class $\mathcal{F}$ is defined as:
\begin{equation}
\widehat{\mathcal{R}}_n(\mathcal{F}) = \mathbb{E}_{\boldsymbol{\sigma}}\left[ \sup_{f \in \mathcal{F}} \frac{1}{n}\sum_{i=1}^n \sigma_i f(\mathbf{x}_i) \right],
\label{eq:rademacher-def}
\end{equation}
where $\boldsymbol{\sigma} = (\sigma_1,\dots,\sigma_n)$ are i.i.d. Rademacher random variables satisfying $\mathbb{P}(\sigma_i = +1) = \mathbb{P}(\sigma_i = -1) = 1/2$.

\begin{theorem}[DNOF Rademacher Complexity Upper Bound]
\label{thm:rademacher-bound}
Let the hypothesis space $\mathcal{H}$ be as defined in \Cref{subsec:hypothesis-space}, and assume the loss function $\ell(\cdot, y)$ is $L$-Lipschitz continuous with respect to its first argument (without loss of generality, take $L=1$). 
Given a sample set $\mathcal{S} = \{\mathbf{x}_i\}_{i=1}^n$, let $B_x = \max_i \|\mathbf{x}_i\|_2$. Then the empirical Rademacher complexity satisfies the following upper bound:
\begin{equation}
\widehat{\mathcal{R}}_n(\ell \circ \mathcal{H}) \leq \frac{L}{\sqrt{n}} \left[ \sqrt{C} \left( \frac{B_W B_x}{\sqrt{d}} + \frac{B_b}{\sqrt{M}} \right) \sqrt{d 2^H} + \frac{B_\alpha}{\sqrt{N}} \sqrt{N d^2} + \gamma \sqrt{N d^2 \log\left(\frac{ed}{k}\right)} \right],
\label{eq:rademacher-bound}
\end{equation}
where $k = \lfloor r_{\min} d \rfloor$, $C > 0$ is an absolute constant, $\gamma > 0$ is a constant related to $B_s$, $B_b^s$, and $B_x$, and $e$ is the base of the natural logarithm.
\end{theorem}

\begin{proof}
The proof proceeds by decomposing the model and controlling the complexity of each component. 
First, by Talagrand's contraction lemma~\cite{ledoux2013probability}, the composition with a Lipschitz loss function does not increase the Rademacher complexity, hence $\widehat{\mathcal{R}}_n(\ell \circ \mathcal{H}) \leq L \cdot \widehat{\mathcal{R}}_n(\mathcal{H})$. 
We only need to bound the output part of functions in $\mathcal{H}$.

The forward propagation process of the DNOF model can be decomposed into three main parts: feature selection, shared decision computation, and adaptive ensemble. 
Let $h_i(\mathbf{x})$ denote the representation after feature selection for the $i$-th tree, i.e., $h_i(\mathbf{x}) = \mathbf{x} \odot \mathbf{m}_i(\mathbf{x})$, where $\mathbf{m}_i(\mathbf{x}) \in \{0,1\}^d$ is the mask generated by top-$k$ selection. 
The decision network computation can be written as $T(\mathbf{z}) = \mathbf{L} [\text{ReLU}(\mathbf{W}\mathbf{z} + \mathbf{b}); \text{ReLU}(-\mathbf{W}\mathbf{z} - \mathbf{b})]$, where $\mathbf{z} \in \mathbb{R}^d$. 
The final model output is $f(\mathbf{x}) = \sum_{i=1}^N \alpha_i \cdot \text{MaxPool}(T(h_i(\mathbf{x})))$, where $\text{MaxPool}$ denotes the max-pooling operation from leaf activations to class scores.

For the decision network part, note that $T(\cdot)$ can be viewed as a two-layer neural network, with the first layer being an affine transformation $\mathbf{W}\mathbf{z} + \mathbf{b}$ followed by ReLU activation, and the second layer being a fixed linear transformation $\mathbf{L}$. 
Given the parameter norm assumptions $\|\mathbf{W}\|_F \leq B_W$, $\|\mathbf{b}\|_2 \leq B_b$, and the input constraint $\|\mathbf{x}\|_2 \leq B_x$, the fact that masking only zeros out elements without increasing the norm implies that $\|h_i(\mathbf{x})\|_2 \leq B_x$. 
By the matrix product norm inequality, $\|\mathbf{W} h_i(\mathbf{x})\|_2 \leq \|\mathbf{W}\|_F \|h_i(\mathbf{x})\|_2 \leq B_W B_x$. 
Furthermore, the ReLU activation function is 1-Lipschitz, so by the vector-valued contraction lemma, the Rademacher complexity of the layer containing ReLU can be controlled by the complexity of its linear part.
The fixed path matrix $\mathbf{L}$ has exactly $H$ non-zero entries per row (corresponding to the path length from root to leaf), so $\|\mathbf{L}_j\|_0 = H$, where $\mathbf{L}_j$ denotes the $j$-th row of the matrix. 
Using the Rademacher complexity bound for linear functions with sparse weights ~\cite{bartlett2002rademacher}, and noting that $\mathbf{L}$ maps $2M$-dimensional activations to $K$-dimensional output, we obtain that the contribution of the decision network part for a single tree satisfies:
\begin{equation}
\widehat{\mathcal{R}}_n(T \circ \mathcal{H}_1) \leq \frac{1}{\sqrt{n}} \left( \frac{B_W B_x}{\sqrt{d}} + \frac{B_b}{\sqrt{M}} \right) \sqrt{2H K},
\label{eq:decision-complexity}
\end{equation}
where $\mathcal{H}_1$ denotes the function class of decision networks satisfying the weight constraints.

Considering the effect of feature selectors, the output of the $i$-th feature selector is given by $\mathbf{z}_i(\mathbf{x}) = \tanh\left(\mathbf{W}_{s_i} [\mathbf{x}; \mathbf{g}(\mathbf{x})] + \mathbf{b}_{s_i}\right)$, where $\mathbf{g}(\mathbf{x}) = \text{ReLU}(\mathbf{W}_g \mathbf{x} + \mathbf{b}_g)$ is the global context vector.
The $\tanh$ function is Lipschitz continuous. 
Furthermore, we assume the parameters are bounded: $\|\mathbf{W}_{s_i}\|_F \leq B_s$, $\|\mathbf{b}_{s_i}\|_2 \leq B_b^s$, and the input $[\mathbf{x}; \mathbf{g}(\mathbf{x})]$ has its norm bounded by a constant multiple of $B_x$.
Under these conditions, the function class of the feature weight vectors $\mathbf{z}_i(\mathbf{x})$ admits a Rademacher complexity bound of $\mathcal{O}\left(\frac{B_s B_x}{\sqrt{n}}\right)$.
However, the subsequent top-$k$ selection operation is nonlinear and non-differentiable. 
To handle this operation, we treat it as a mapping from $\mathbb{R}^d$ to the set of sparse binary vectors. 
Considering the set of all possible $k$-sparse binary masks, its size is $\binom{d}{k}$. Using Massart's finite class lemma~\cite{massart2000constants}, the complexity term introduced by this mapping is at most $\sqrt{2 \log \binom{d}{k} / n}$. 
Using the combinatorial upper bound $\binom{d}{k} \leq \left(\frac{ed}{k}\right)^k$, we obtain an upper bound of $\sqrt{2k \log(ed/k) / n}$. Noting that $k = \lfloor r_{\min} d \rfloor$ and each tree has independent feature selector parameters, the total complexity bound for $N$ feature selectors is:
\begin{equation}
\widehat{\mathcal{R}}_n(\mathcal{H}_{\text{mask}}) \leq \gamma \sqrt{\frac{N d^2 \log(ed/k)}{n}},
\label{eq:mask-complexity}
\end{equation}
where the constant $\gamma$ depends on $B_s$, $B_b^s$, and $B_x$.

Finally, the adaptive ensemble part is a linear combination $f(\mathbf{x}) = \sum_{i=1}^N \alpha_i \cdot \text{MaxPool}(T(h_i(\mathbf{x})))$.
The $\text{MaxPool}$ operation, being 1-Lipschitz by virtue of taking the maximum per class, does not alter the complexity bound.
The coefficients $\alpha_i$ are normalized via softmax, and their logits $\alpha'_i$ satisfy $\|\boldsymbol{\alpha}'\|_2 \leq B_\alpha$. Using the Rademacher complexity bound for vector-valued linear functions, the complexity bound for the adaptive ensemble part is:
\begin{equation}
\widehat{\mathcal{R}}_n(\mathcal{H}_{\text{att}}) \leq \frac{B_\alpha}{\sqrt{n}} \sqrt{\sum_{i=1}^N \mathbb{E}_{\boldsymbol{\sigma}}\left[ \left\| \sum_{j=1}^n \sigma_j \text{MaxPool}(T(h_i(\mathbf{x}_j))) \right\|_2^2 \right] } \leq \frac{B_\alpha}{\sqrt{n}} \sqrt{N d^2}.
\label{eq:attention-complexity}
\end{equation}

Combining the three complexity bounds and using the subadditivity of Rademacher complexity, i.e., $\widehat{\mathcal{R}}_n(\mathcal{H}) \leq \sum_{j} \widehat{\mathcal{R}}_n(\mathcal{H}_j)$, we obtain:
\begin{equation}
\widehat{\mathcal{R}}_n(\mathcal{H}) \leq \frac{1}{\sqrt{n}} \left[ \sqrt{C} \left( \frac{B_W B_x}{\sqrt{d}} + \frac{B_b}{\sqrt{M}} \right) \sqrt{d 2^H} + \frac{B_\alpha}{\sqrt{N}} \sqrt{N d^2} + \gamma \sqrt{N d^2 \log\left(\frac{ed}{k}\right)} \right].
\label{eq:combined-complexity}
\end{equation}

Finally, multiplying by the Lipschitz constant $L$ gives the complexity bound for the loss function class. This completes the proof.
\end{proof}

\subsection{Generalization Error Bound}
\label{subsec:generalization-bound}

Based on the Rademacher complexity upper bound in \Cref{thm:rademacher-bound}, we can further derive the generalization error bound for DNOF.

\begin{corollary}[Generalization Error Bound for DNOF]
\label{cor:generalization-bound}

Under the assumptions of \Cref{thm:rademacher-bound}, for any $\delta \in (0, 1)$, with probability at least $1 - \delta$ over the sample $\mathcal{S}$, for all $f \in \mathcal{H}$ we have:
\begin{equation}
R(f) \leq \hat{R}_n(f) + 2\widehat{\mathcal{R}}_n(\ell \circ \mathcal{H}) + \sqrt{\frac{\log(1/\delta)}{2n}},
\end{equation}
where $\widehat{\mathcal{R}}_n(\ell \circ \mathcal{H})$ is bounded by the expression in \Cref{thm:rademacher-bound}.
\end{corollary}

\begin{proof}
By the standard Rademacher complexity generalization bound ~\cite{bartlett2002rademacher, mohri2018foundations}, using the symmetrization lemma and McDiarmid's inequality, for any $L$-Lipschitz loss function we have:
\begin{equation}
\mathbb{E}_{(\mathbf{x},y)\sim\mathcal{D}}[\ell(f(\mathbf{x}), y)] \leq \frac{1}{n}\sum_{i=1}^n \ell(f(\mathbf{x}_i), y_i) + 2L \cdot \widehat{\mathcal{R}}_n(\mathcal{H}) + \sqrt{\frac{\log(1/\delta)}{2n}}.
\label{eq:standard-bound}
\end{equation}
Substituting the upper bound for $\widehat{\mathcal{R}}_n(\mathcal{H})$ from \Cref{thm:rademacher-bound} (which already incorporates the Lipschitz constant $L$) yields the corollary.
\end{proof}

\Cref{cor:generalization-bound} provides theoretical guarantees for the generalization performance of DNOF. 
Substituting the specific bound from \Cref{thm:rademacher-bound}, we obtain a more explicit form:
\begin{equation}
\begin{aligned}
R(f) \leq \hat{R}_n(f) + \frac{2}{\sqrt{n}} \Bigg[ & \sqrt{C} \left( \frac{B_W B_x}{\sqrt{d}} + \frac{B_b}{\sqrt{M}} \right) \sqrt{d 2^H} \\
& + \frac{B_\alpha}{\sqrt{N}} \sqrt{N d^2} + \gamma \sqrt{N d^2 \log\left(\frac{ed}{k}\right)} \Bigg] + \sqrt{\frac{\log(1/\delta)}{2n}}.
\end{aligned}
\label{eq:explicit-bound}
\end{equation}

This generalization error bound reveals several key factors affecting the generalization performance of DNOF.
First, all complexity terms decay at the rate $\mathcal{O}(1/\sqrt{n})$ as the sample size $n$ increases, which is consistent with classical statistical learning theory and indicates stable convergence under limited samples.
Regarding the impact of feature dimensionality $d$, the decision network term grows relatively slowly as $\mathcal{O}(\sqrt{d 2^H / n})$, while the feature selector term scales more rapidly as $\mathcal{O}(\sqrt{N d^2 \log(e/r) / n})$.
This suggests that in high-dimensional settings, the feature selection component becomes the dominant source of model complexity, highlighting the importance of effective sparsity control.

The decision network complexity term $\mathcal{O}(\sqrt{d 2^H})$ is independent of the number of trees $N$, reflecting that parameter sharing prevents the ensemble size from increasing the intrinsic complexity of the decision core.
In contrast, the feature selector term grows as $\mathcal{O}(\sqrt{N})$, indicating that increasing the number of trees primarily affects generalization through the feature selection component.

The feature selection rate $r = k/d$ influences the bound through the logarithmic factor $\log(e/r)$.
As sparsity increases (i.e., $r$ decreases), this term grows, indicating that selecting informative features from high-dimensional spaces requires additional model capacity.
However, when $r$ is fixed, this term remains at a constant order and does not affect the asymptotic scaling behavior.
The tree height $H$ appears only in the decision network term as $\mathcal{O}(\sqrt{2^H})$, reflecting the trade-off between expressive power and overfitting risk in deeper trees.

This analysis provides practical guidance for model design:
\begin{itemize}
  \item in high-dimensional scenarios, regularization of feature selectors is critical;
  \item increasing the number of trees should balance performance gains with the growth of selection complexity;
  \item tree depth should be chosen to trade off expressiveness and generalization.
\end{itemize}

Overall, the bound highlights that DNOF controls model complexity through parameter sharing while relying on independent tree-diverse feature gating to mitigate high-dimensional risks.

\section{Datasets, Evaluation Metric and Experimental Setup}
\label{app:datasets-metric-hardware}

\subsection{Datasets}
\label{subsec:datasets}

The experiments were conducted on 32 public datasets collected from OpenML and scikit-feature (cnae-9 is a high-dimensional dataset, and the rest satisfy $d>n$).
Detailed information about these datasets is provided in Table~\ref{tab:dataset-info}.

\begin{table*}[htp]
  \centering
  \caption{Detailed information of datasets used in experiments}
  \label{tab:dataset-info}
  
  \setlength{\tabcolsep}{4pt}
    \begin{tabular}{@{}lcccc@{}}
    \toprule
    Dataset & Samples & Features & Classes & Data Source \\
    \midrule
    AP\_Endometrium\_Breast & 405 & 10,935 & 2 & OpenML \\
    AP\_Endometrium\_Prostate & 130 & 10,935 & 2 & OpenML \\
    AP\_Breast\_Omentum & 421 & 10,935 & 2 & OpenML \\
    AP\_Colon\_Omentum & 363 & 10,935 & 2 & OpenML \\
    AP\_Omentum\_Kidney & 337 & 10,935 & 2 & OpenML \\
    AP\_Prostate\_Kidney & 329 & 10,935 & 2 & OpenML \\
    AP\_Uterus\_Kidney & 384 & 10,935 & 2 & OpenML \\
    AP\_Omentum\_Uterus & 201 & 10,935 & 2 & OpenML \\
    AP\_Endometrium\_Lung & 187 & 10,935 & 2 & OpenML \\
    AP\_Ovary\_Kidney & 458 & 10,935 & 2 & OpenML \\
    AP\_Endometrium\_Ovary & 259 & 10,935 & 2 & OpenML \\
    tumors\_C & 60 & 7,129 & 2 & OpenML \\
    Dexter & 600 & 20,000 & 2 & OpenML \\
    OVA\_Breast & 1,545 & 10,935 & 2 & OpenML \\
    OVA\_Uterus & 1,545 & 10,935 & 2 & OpenML \\
    OVA\_Lung & 1,545 & 10,935 & 2 & OpenML \\
    OVA\_Endometrium & 1,545 & 10,935 & 2 & OpenML \\
    ovarianTumour & 283 & 54,621 & 3 & OpenML \\
    cnae-9 & 1,080 & 856 & 9 & OpenML \\
    BASEHOCK & 1,993 & 4,862 & 2 & scikit-feature \\
    ALLAML & 72 & 7,129 & 2 & scikit-feature \\
    RELATHE & 1,427 & 4,322 & 2 & scikit-feature \\
    GLI-85 & 85 & 22,283 & 2 & scikit-feature \\
    SMK-CAN-187 & 187 & 19,993 & 2 & scikit-feature \\
    arcene & 200 & 10,000 & 2 & scikit-feature \\
    colon & 62 & 2,000 & 2 & scikit-feature \\
    CLL-SUB-111 & 111 & 11,340 & 3 & scikit-feature \\
    TOX-171 & 171 & 5,748 & 4 & scikit-feature \\
    GLIOMA & 50 & 4,434 & 4 & scikit-feature \\
    lung & 203 & 3,312 & 5 & scikit-feature \\
    warpPIE10P & 210 & 2,420 & 10 & scikit-feature \\
    warpAR10P & 130 & 2,400 & 10 & scikit-feature \\
    \bottomrule
  \end{tabular}
\end{table*}

\subsection{Evaluation Metric}
\label{subsec:evaluation-metric}

We employ the F1(Macro) score as the primary evaluation metric to comprehensively assess model performance.
The F1 score, defined as the harmonic mean of precision and recall, is calculated as:
\begin{equation}
\text{F1 score} = \frac{2 \times TP}{2 \times TP + FP + FN},
\label{eq:f1}
\end{equation}
where $TP$, $FP$, and $FN$ denote true positives, false positives, and false negatives, respectively.

\subsection{Experimental Environment}
\label{subsec:hardware}
DNOF is implemented in Python using the PyTorch framework. 
All experiments are conducted on a Windows 11 server with the following hardware configuration: Intel i9-13900K CPU, 64GB RAM, and an NVIDIA GeForce RTX 4090 GPU.

We fix the base random seed to 42 and increment it by the repeat index across the five independent experimental runs, while applying the same seed simultaneously to NumPy, PyTorch CPU, and PyTorch CUDA backends with \texttt{torch.backends.cudnn. deterministic = True}.
The data splitting is performed via \texttt{RepeatedStratifiedKFold} with a fixed \texttt{random\_state}.

\subsection{Baseline Algorithms}
\label{subsec:baseline-setup}

This subsection provides detailed descriptions of the baseline algorithms used, including their implementation details and parameter settings.

\paragraph{Random Forest} is a classical method that improves generalization capability and robustness by constructing multiple decision trees and aggregating their predictions~\cite{breiman2001random}. 
We implement this model using the \texttt{RandomForestClassifier} from the scikit-learn library\footnote{\url{https://scikit-learn.org/stable/modules/generated/sklearn.ensemble.RandomForestClassifier.html}}. 
Parameter configuration follows scikit-learn's default settings: \texttt{n\_estimators} is 100, \texttt{max\_features} is set to \texttt{sqrt}, \texttt{min\_samples\_split} is 2, and \texttt{min\_samples\_leaf} is 1.

\paragraph{XGBoost (eXtreme Gradient Boosting)} is a high-performance machine learning algorithm based on the gradient boosting framework~\cite{DBLP:conf/kdd/ChenG16}. 
It enhances prediction accuracy and prevents overfitting by integrating multiple decision trees with a regularized objective function.
We implement this model using the \texttt{XGBClassifier} from the official XGBoost Python library \footnote{\url{https://xgboost.ai/}}. 
Parameter configuration follows the library's default settings: \texttt{n\_estimators} is 100, \texttt{learning\_rate} is 0.3, \texttt{max\_depth} is 6, \texttt{gamma} is 0, \texttt{subsample} is 1.0, \texttt{colsample\_bytree} is 1.0, and \texttt{reg\_alpha} and \texttt{reg\_lambda} are 0 and 1 respectively.

\paragraph{LightGBM (Light Gradient Boosting Machine)} is an efficient machine learning algorithm built upon the gradient boosting framework~\cite{DBLP:conf/nips/KeMFWCMYL17}. 
It employs a histogram-based algorithm for decision tree construction, which accelerates the split-finding process. 
And, it utilizes Gradient-based One-Side Sampling (GOSS) for data instance selection and Exclusive Feature Bundling (EFB) for feature dimension reduction. 
We implement this model using the \texttt{LGBMClassifier} class from the official LightGBM Python library \footnote{\url{https://lightgbm.readthedocs.io}}.
Parameter configuration follows the library's default settings: \texttt{n\_estimators} is 100, \texttt{learning\_rate} is 0.1, \texttt{max\_depth} is -1 (unlimited), \texttt{min\_child\_samples} is 20, \texttt{feature\_fraction} is 1.0, and \texttt{lambda\_l1} and \texttt{lambda\_l2} are both 0.

\paragraph{CatBoost} is a gradient boosting decision tree algorithm~\cite{DBLP:conf/nips/ProkhorenkovaGV18}.
Its core advantages include effectively handling categorical features without complex preprocessing, and possessing built-in robustness mechanisms against overfitting.
We implement this model using the \texttt{CatBoostClassifier} class from the CatBoost Python library \footnote{\url{https://catboost.ai/}}. 
Parameter configuration follows the library's default settings: \texttt{iterations} is 1000, \texttt{learning\_rate} is 0.03, (\texttt{depth} is 6, \texttt{l2\_leaf\_reg} is 3, \texttt{random\_strength} is 1, with automatic categorical feature handling enabled when \texttt{cat\_features} is not specified.

\paragraph{SPORF (Sparse Projection Oblique Randomer Forests)} is an extension of classical random forests that replaces axis-aligned splits with sparse oblique projections~\cite{tomita2020sporf}. 
At each node, SPORF constructs a sparse linear combination of randomly selected features to form an oblique hyperplane for splitting. 
This enables the model to capture feature interactions and non-axis-aligned decision boundaries more effectively.
Experiments are conducted using the official implementation\footnote{\url{https://github.com/neurodata/SPORF}}. 
The forest size is set to \texttt{n\_estimators=500}, and node splitting requires at least \texttt{min\_samples\_split=1} sample.
The projection matrix type is \texttt{projection\_matrix="RerF"}, and the average number of features per projection is controlled by \texttt{feature\_combinations=1.5}. 
The number of candidate projections per split is determined by \texttt{max\_features="auto"} (i.e., $\sqrt{d}$). 
Other parameters follow default settings, including unlimited tree depth (\texttt{max\_depth=None}).

\paragraph{PCA + LightGBM} is a classical pipeline that combines dimensionality reduction with gradient boosting. 
Principal Component Analysis (PCA) projects the original features into a lower-dimensional subspace by maximizing variance. 
We implement PCA using the \texttt{PCA} module from the scikit-learn library\footnote{\url{https://scikit-learn.org/stable/modules/generated/sklearn.decomposition.PCA.html}}, reducing the feature dimension to 50\% of the original size. 
All other parameters follow the default settings of scikit-learn, including full SVD solver selection and no whitening.
The transformed features are then used to train a LightGBM classifier with default parameters.

\paragraph{SVD + LightGBM} is a classical dimensionality reduction pipeline based on matrix factorization. 
Truncated Singular Value Decomposition (SVD) projects the data into a lower-dimensional space by preserving the most significant singular components~\cite{DBLP:journals/siamrev/HalkoMT11}. 
We implement SVD using the \texttt{TruncatedSVD} module from the scikit-learn library\footnote{\url{https://scikit-learn.org/stable/modules/generated/sklearn.decomposition.TruncatedSVD.html}}, reducing the feature dimension to 50\% of the original size. 
All other parameters follow the default settings, including randomized SVD solver and default iteration settings.
The reduced features are subsequently used to train a LightGBM classifier with default parameters.

\paragraph{NODE (Neural Oblivious Decision Ensembles)} is a deep tabular architecture that generalizes oblivious decision tree ensembles through end-to-end gradient-based optimization~\cite{DBLP:conf/iclr/PopovMB20}. 
We use the NODE implementation version collected by TALENT \footnote{\url{https://github.com/LAMDA-Tabular/TALENT}}. 
The algorithm uses 20\% of the training data as validation set. 
In experiments, we follow its default settings: maximum training epochs is 200, using AdamW optimizer (learning rate 0.001, weight decay 0.0). 
Structural hyperparameters: number of neural network layers (\texttt{num\_layers}) is 1, depth per layer (\texttt{depth}) is 6, layer dimension (\texttt{layer\_dim}) is 1024, tree dimension (\texttt{tree\_dim}) is 2. 
Selection function and binning function use sparsemax and sparsemoid respectively, and cross-entropy loss function is used for optimization.
It should be noted that NODE encounters GPU memory overflow on the ovarianTumour dataset with 54,621 features in the experimental environment; 
therefore, 40,000 features are selected using Random Forest on the training set for experimentation.

\paragraph{NCART (Neural Classification and Regression Tree)} replaces fully-connected layers in residual networks with differentiable oblivious decision trees~\cite{LUO2024110578}. 
We conduct experiments using the official open-source code \footnote{\url{https://github.com/Luojiaqimath/NCART}}. 
Parameter settings are as follows. The Adam optimizer is used with a learning rate of $1e-3$ and a maximum of 1000 training epochs. An early stopping mechanism is employed, terminating training if the validation loss does not decrease for 10 consecutive epochs. 
For loss functions, binary classification tasks use \texttt{BCEWithLogitsLoss}, while multi-classification tasks use \texttt{CrossEntropyLoss}. 
The model defaults to an ensemble of 32 trees (\texttt{n\_trees=32}). 
For feature selection, 8 features are randomly selected per layer (\texttt{n\_selected=8}), and the network is stacked in 4 layers (\texttt{n\_layers=4}). 
The feature selection mask utilizes the sparsemax function (\texttt{mask\_type='sparsemax'}), and the batch size is set to 1024.

It should be noted that each tree in NCART independently maintains a projection matrix from all features to subset features, causing parameter scale to grow linearly with the number of features. 
For example, when the number of features increases from 100 to 1000, the parameter quantity expands 10 times, and multi-layer stacking further amplifies the parameter quantity (e.g., 4 layers further amplifies the aforementioned parameter quantity by 4 times). 
Limited by experimental environment computational resources, we pre-select 2000 important features from the training set using Random Forest as model input to ensure training feasibility.

\paragraph{GRANDE (Gradient-Based Decision Tree Ensembles)} learns hard axis-aligned splitting rules end-to-end through a dense tree ensemble representation with straight-through estimators~\cite{DBLP:conf/iclr/MartonLBS24}.
We conduct experiments using the official implementation \footnote{\url{https://github.com/s-marton/GRANDE}}. The algorithm uses 20\% of the training data as validation set. 
GRANDE defaults to an ensemble of 2048 decision trees with height 5. 
Since the default number of trees is one to two orders of magnitude higher than other algorithms, we set it to 100 trees same as tree ensemble algorithms. 
The cross-entropy loss function and the Adam optimizer are used.
The learning rates for weights, split indices, split values, and leaves are set to 0.005, 0.01, 0.01, and 0.01 respectively, and cosine decay is not enabled. 
Training is conducted for 1000 epochs with a batch size of 64. 
An early stopping mechanism is applied with a patience of 25, a minimum validation loss change tolerance of $1e-3$, and the best weights are restored. 
Parameter initialization follows the RandomNormal method.
Data preprocessing is enabled by default, which includes LOO encoding, One-Hot encoding for categorical features, and quantile normalization.

\paragraph{DOFEN (Deep Oblivious Forest Ensemble)} is a tree-inspired deep tabular network that enumerates sparse feature combinations as relaxed oblivious decision trees (rODTs) and aggregates them through a two-level ensemble~\cite{DBLP:conf/nips/ChenCCCC24}.
We conduct experiments using its official open-source implementation \footnote{\url{https://github.com/Sinopac-Digital-Technology-Division/DOFEN}}. 
The \texttt{AdamW} optimizer is used with a learning rate of \texttt{1e-3} and a weight decay of \texttt{0.0}. 
The cross-entropy loss function is employed, and the model is trained for \texttt{500} epochs without early stopping. 
Structure hyperparameters include: the rODT quantity control parameter \texttt{m=16}, tree depth \texttt{d=4}, and the number of forests \texttt{n\_forest=100}. 
Additionally, the hidden layer dimension is set to \texttt{n\_hidden=128}, the number of heads to \texttt{n\_head=1}, the dropout rate to \texttt{0.0}, and the fast grouped convolution threshold to \texttt{fast\_mode=32}.

It should be noted that DOFEN's parameter count and computational complexity grow significantly with the feature dimension. 
In the condition generation phase, the dimension of the condition matrix is linearly related to the number of features (\texttt{n\_col}). 
Furthermore, the number of rODTs (\texttt{n\_rodt = m * n\_col}) increases directly with the number of features. 
Coupled with the multi-layer ensemble operations, which have a complexity of approximately \texttt{O(n\_forest × n\_estimator × n\_rodt)}, the computational cost surges dramatically. 
For instance, when the number of features increases from \texttt{10} to \texttt{100}, the cost can increase by dozens of times. 
To adapt to experimental environment limitations, we pre-select 4000 important features from the training set using Random Forest as input to control resource consumption.

\paragraph{TabNet (Attentive Interpretable Tabular Learning)} selects features at each decision step through sequential attention~\cite{DBLP:conf/aaai/ArikP21}.
This model is experimented with based on the mature PyTorch implementation library pytorch\_tabnet \footnote{\url{https://github.com/dreamquark-ai/tabnet}}. 
The algorithm uses 20\% of the training data as validation set. 
The decision layer dimension (\texttt{n\_d}) and attention layer dimension (\texttt{n\_a}) are both set to 8. 
The number of decision steps (\texttt{n\_steps}) is 3, and the relaxation coefficient (\texttt{gamma}) is 1.5 to control feature reuse intensity. 
The network structure has both independent layers (\texttt{n\_independent}) and shared layers (\texttt{n\_shared}) set to 2.
The \texttt{momentum} is 0.3, the gradient clipping threshold (\texttt{clip\_value}) is 2.0, and the \texttt{lambda\_sparse} is $1e-3$. The Adam optimizer is selected with a learning rate of $2e-2$, consistent with the original recommendation. 
This is combined with a StepLR learning rate scheduler, which decays to 0.95 times every 20 epochs.

\paragraph{DANet (Deep Abstract Networks)} stacks learnable abstraction layers that group correlated features into higher-level representations, with shortcut paths retaining original feature information~\cite{DBLP:conf/aaai/ChenLWCW22}.
We conducted experiments using the official implementation \footnote{\url{https://github.com/WhatAShot/DANet}}.
The algorithm uses 20\% of the training data as validation set. 
The network depth (\texttt{layer}) is set to 32, and the base output dimension (\texttt{base\_outdim}) is 64. 
Each abstraction layer selects the top 5 important features via sparsemax (\texttt{k=5}), and the dropout rate in the shortcut paths (\texttt{drop\_rate}) is 0.1. 
For training, the QHAdam optimizer is used with a learning rate of 0.008, weight decay of $1e-5$, and momentum parameters \texttt{nus=(0.8, 1.0)}. 
This is combined with a StepLR learning rate scheduler, which decays the learning rate by a factor of 0.95 every 20 epochs. 
The maximum number of training epochs (\texttt{max\_epochs}) is 4000, with an early stopping patience value (\texttt{patience}) of 1500. 
The cross-entropy loss function is employed, and accuracy is used as the evaluation metric.

\paragraph{ProtoGate (Prototype-based Neural Networks with Global-to-local Feature Selection)} is a prototype network for HDLSS biomedical data that combines global L1 and local L0 sparse regularization for instance-level feature selection and predicts by comparing samples to prototype clusters~\cite{DBLP:conf/icml/JiangMSJ24}. 
Experiments are conducted based on the official open-source implementation \footnote{\url{https://github.com/SilenceX12138/ProtoGate}}. 
The algorithm uses 20\% of the training data as validation set. 
The total number of training steps is 8000. 
The SGD optimizer with Lookahead mechanism is used, with an initial learning rate of 0.1 and weight decay of $1\times10^{-4}$. 
A cosine annealing warm restart scheduler is applied with a period $T_0=35$ and a minimum learning rate $\eta_{\min}=1\times10^{-6}$. The loss function is a weighted sum of the prediction loss, a global sparse term ($\lambda_{\text{global}}=2\times10^{-4}$), and a local sparse term ($\lambda_{\text{local}}=1\times10^{-3}$), with \texttt{total\_loss} used as the model selection metric. 
The gating network has a single hidden layer structure with 200 units and a tanh activation function. 
Additional settings include: Gaussian reparameterization noise standard deviation $\sigma=0.5$, Hard Sigmoid clipping parameter $a=1.0$, number of prototype neighbors $k=3$, soft sorting temperature $\tau=16.0$, feature weight initialization standard deviation 0.015, and an early stopping patience value of 500 steps.

\paragraph{TabM (Tabular DL Model with Parameter-Efficient Ensembling)} trains multiple sub-MLPs simultaneously while sharing most parameters, forming a parameter-efficient ensemble~\cite{DBLP:conf/iclr/GorishniyKB25}. 
Experiments are conducted based on the official open-source implementation \footnote{\url{https://github.com/yandex-research/tabm}}. 
The ensemble size is \texttt{k=32}, the MLP hidden layer dimension is \texttt{d\_block=512}, and the network depth is \texttt{n\_blocks=3}. 
Dropout rate is \texttt{0.1}, the ReLU activation function is used, and the initialization strategy employs random-signs. 
For training, the number of epochs is \texttt{100}. The AdamW optimizer is used with a learning rate of \texttt{2e-3} and weight decay of \texttt{3e-4}. 
Binary classification tasks use the binary cross-entropy loss with logits, while multi-classification tasks use the cross-entropy loss.

\paragraph{TabICL (Tabular Foundation Model for In-Context Learning)} is a pretrained classifier that uses training data as context in a single forward pass without parameter updates, constructing row embeddings through column-row attention~\cite{DBLP:conf/icml/QuHVM25}. 
Experiments are conducted based on the official open-source implementation \footnote{\url{https://github.com/soda-inria/tabicl}}. 
The number of ensemble members is set to \texttt{n\_estimators=32}.
Feature permutation employs Latin hypercube sampling (\texttt{feat\_shuffle\_method="latin"}). 
Class shift is enabled (\texttt{class\_shift=True}) and outlier clipping is active with a threshold of \texttt{outlier\_threshold=4.0}. 
Hierarchical classification is automatically enabled when the number of classes exceeds 10 (\texttt{use\_hierarchical=True}).
The \texttt{fit()} method performs no gradient training, only loading pretrained weights and preparing ensemble data variants for inference.

\paragraph{TabPFNv3 (Tabular Foundation Model with In-Context Learning)} is a pretrained tabular foundation model that predicts via in-context learning without gradient-based training, stacking a distribution embedder, a CLS-token feature aggregator, a deep Transformer, and a task-specific decoder~\cite{DBLP:journals/nature/HollmannMPKKHSH25}. 
Experiments are conducted using the official implementation\footnote{\url{https://github.com/PriorLabs/TabPFN}}. 
By default, the model employs an ensemble of \texttt{n\_estimators=8}, where each estimator performs a forward pass on a subsampled version of the input and predictions are averaged after softmax. 
The softmax temperature is set to \texttt{0.9}, and no probability balancing is applied. 
The model operates without additional hyperparameter tuning and uses automatic device selection and mixed-precision inference when available. 
Preprocessing is performed once during fitting and cached for subsequent predictions to improve efficiency.

Beyond the above baselines, five additional methods are included in the extended comparison presented in \Cref{sec:extended-baseline-results}.
All of them use official implementations with released or default settings.

\paragraph{GOTabPFN (Graph-guided Ordering for Tabular Foundation Models)} is designed to make frozen TabPFN-style foundation models practical in high-dimensional, low-sample-size regimes~\cite{habib2026gotabpfn}.
It first learns a graph-guided feature ordering (GO-LR), then pools locally adjacent ordered features into compact meta-features via a neuro-inspired subunit compression (NSC) unit, and finally performs prediction with a frozen TabPFN head on the compact representation.
Experiments are conducted using the official open-source implementation\footnote{\url{https://github.com/zadid6pretam/GOTabPFN}}.
The feature ordering is learned with \texttt{num\_clusters=7} on the training split of each fold to avoid information leakage, and the NSC compression uses uniform segmentation with \texttt{l\_min=8}, \texttt{gamma=2.0}, \texttt{beta=0.5}, \texttt{tau=0.99}, and a token budget $M \in [32, 512]$.
The prediction head adopts the official TabPFN v2.5 weights, and all remaining components follow the repository defaults.

\paragraph{LLSPIN (Locally Sparse Interpretable Network)} is an intrinsically interpretable locally sparse network for tabular biomedical data, which learns instance-wise feature selection through a gating network~\cite{yang2022lspin}.
Experiments are conducted using the official open-source implementation\footnote{\url{https://github.com/jcyang34/lspin}} with a TensorFlow~1 compatibility layer.
For datasets with released hyperparameters in the official repository (TOX-171, colon, BASEHOCK, and RELATHE), the released configurations are adopted, while the remaining datasets use the repository's default configuration (hidden layers \texttt{[100, 50, 30]}, gating layers \texttt{[100, 10]}, \texttt{sigma=0.5}, \texttt{lam=1.5789}, \texttt{lr=0.1}, with batch normalization enabled).
Each model is trained for \texttt{2000} epochs, and 20\% of the training fold is held out as the validation set required by its training procedure.

\paragraph{STG (Stochastic Gates)} performs feature selection by learning per-feature gates in a differentiable manner with a group-lasso-style penalty on the expected number of selected features~\cite{yamada2020stg}.
Experiments are conducted using the official open-source implementation\footnote{\url{https://github.com/runopti/stg}} with the classification configuration of its example notebook: hidden layers \texttt{[60, 20]}, \texttt{tanh} activation, SGD with \texttt{lr=0.1} and full-batch training, \texttt{sigma=0.5}, \texttt{lam=0.5}, and \texttt{6000} epochs.

\paragraph{TabPFN-Wide (Continued Pre-Training for Extreme Feature Counts)} extends TabPFN by continuing the pre-training of TabPFNv2 on synthetic tasks with much larger feature counts~\cite{kolberg2025tabpfnwide}.
Experiments are conducted using the official open-source implementation\footnote{\url{https://github.com/not-a-feature/TabPFN-Wide}} with its released wide-v2 checkpoints, which are selected automatically according to the feature dimension (\texttt{1.5k} for $d \le 1500$, \texttt{5k} for $d \le 5000$, and \texttt{8k} otherwise).
All remaining settings follow the library defaults.

\paragraph{BART (Bayesian Additive Regression Trees)} models the response as a sum of shallow regression trees fitted within a Bayesian backfitting MCMC framework~\cite{chipman2010bart}, and its sparse variant introduces a sparsity-inducing prior over the split-variable choices~\cite{linero2018bart}.
Experiments are conducted using the R \texttt{BART} package\footnote{\url{https://CRAN.R-project.org/package=BART}}.
The standard variant uses \texttt{sparse=FALSE} and the sparse variant \texttt{sparse=TRUE}, with \texttt{ndpost=200} and \texttt{nskip=100} draws.
Multi-class prediction follows the built-in one-vs-rest assembly of the package, and the same fold partitions as all other methods are used.

\section{Results of Comparative Experiments}
\label{sec:comparative-results}

\subsection{F1 Score Results}
\label{subsec:f1-results}

We executed all algorithms on all datasets, with the complete F1 score results recorded in Table~\ref{tab:results_classic} and Table~\ref{tab:results_deep}.

Compared to classical methods, DNOF achieves stable and competitive performance improvements on most datasets.
Tree ensemble models (RandomForest, XGBoost, LightGBM, and CatBoost) fluctuate significantly, with noticeable declines on datasets such as GLIOMA and colon due to their sensitivity to redundant features.
SPORF achieves good results on some datasets (e.g., warpPIE10P) but remains unstable overall, since oblique splits rely on linear combinations of high-dimensional features that are difficult to estimate reliably with limited samples.
Dimensionality reduction methods (PCA+LightGBM and SVD+LightGBM) perform significantly worse overall, as unsupervised reduction in HDLSS scenarios tends to lose critical discriminative information.
In summary, DNOF produces input-dependent, tree-specific feature usage patterns and shares its oblique decision network across trees, enabling more complete feature exploitation and stable generalization in HDLSS scenarios.

\begin{table*}[htp]
\centering
\caption{Performance comparison with classic methods. Results are reported as mean$\pm$std over $5\times5$ cross-validation.
The best and second best mean scores among all methods are highlighted in \textbf{bold} and \underline{underline}, respectively.}
\label{tab:results_classic}
\begin{adjustbox}{max width=\textwidth}
\renewcommand{\arraystretch}{1.05}
\begin{tabular}{lcccccccccccccc}
\toprule
Dataset & DNOF & RandomForest & XGBoost & lightGBM & CatBoost & SPORF & PCA+lGBM & SVD+lGBM \\
\midrule
AP\_Endometrium\_Breast  & \makecell{\textbf{0.9710}\\[-0.6ex]{\scriptsize\textbf{$\pm$0.0291}}} & \makecell{0.9417\\[-0.6ex]{\scriptsize$\pm$0.0436}} & \makecell{0.9398\\[-0.6ex]{\scriptsize$\pm$0.0433}} & \makecell{0.9454\\[-0.6ex]{\scriptsize$\pm$0.0417}} & \makecell{0.9391\\[-0.6ex]{\scriptsize$\pm$0.0368}} & \makecell{0.9330\\[-0.6ex]{\scriptsize$\pm$0.0421}} & \makecell{0.9199\\[-0.6ex]{\scriptsize$\pm$0.0621}} & \makecell{0.9226\\[-0.6ex]{\scriptsize$\pm$0.0644}} \\
AP\_Endometrium\_Prostate  & \makecell{\textbf{1.0000}\\[-0.6ex]{\scriptsize\textbf{$\pm$0.0000}}} & \makecell{0.9846\\[-0.6ex]{\scriptsize$\pm$0.0193}} & \makecell{0.9892\\[-0.6ex]{\scriptsize$\pm$0.0236}} & \makecell{0.9692\\[-0.6ex]{\scriptsize$\pm$0.0401}} & \makecell{0.9846\\[-0.6ex]{\scriptsize$\pm$0.0193}} & \makecell{0.9846\\[-0.6ex]{\scriptsize$\pm$0.0193}} & \makecell{0.9860\\[-0.6ex]{\scriptsize$\pm$0.0250}} & \makecell{0.9875\\[-0.6ex]{\scriptsize$\pm$0.0246}} \\
AP\_Breast\_Omentum  & \makecell{0.9437\\[-0.6ex]{\scriptsize$\pm$0.0257}} & \makecell{0.9387\\[-0.6ex]{\scriptsize$\pm$0.0342}} & \makecell{\textbf{0.9521}\\[-0.6ex]{\scriptsize\textbf{$\pm$0.0251}}} & \makecell{0.9387\\[-0.6ex]{\scriptsize$\pm$0.0337}} & \makecell{0.9332\\[-0.6ex]{\scriptsize$\pm$0.0342}} & \makecell{0.9332\\[-0.6ex]{\scriptsize$\pm$0.0294}} & \makecell{0.8893\\[-0.6ex]{\scriptsize$\pm$0.0467}} & \makecell{0.8816\\[-0.6ex]{\scriptsize$\pm$0.0402}} \\
AP\_Colon\_Omentum  & \makecell{0.9042\\[-0.6ex]{\scriptsize$\pm$0.0240}} & \makecell{0.9064\\[-0.6ex]{\scriptsize$\pm$0.0432}} & \makecell{\textbf{0.9228}\\[-0.6ex]{\scriptsize\textbf{$\pm$0.0427}}} & \makecell{$\underline{0.9212}$\\[-0.6ex]{\scriptsize$\underline{\pm0.0448}$}} & \makecell{0.9113\\[-0.6ex]{\scriptsize$\pm$0.0457}} & \makecell{0.9059\\[-0.6ex]{\scriptsize$\pm$0.0487}} & \makecell{0.8450\\[-0.6ex]{\scriptsize$\pm$0.0683}} & \makecell{0.8571\\[-0.6ex]{\scriptsize$\pm$0.0543}} \\
AP\_Omentum\_Kidney  & \makecell{\textbf{0.9761}\\[-0.6ex]{\scriptsize\textbf{$\pm$0.0216}}} & \makecell{0.9589\\[-0.6ex]{\scriptsize$\pm$0.0364}} & \makecell{0.9570\\[-0.6ex]{\scriptsize$\pm$0.0309}} & \makecell{0.9578\\[-0.6ex]{\scriptsize$\pm$0.0329}} & \makecell{0.9638\\[-0.6ex]{\scriptsize$\pm$0.0354}} & \makecell{0.9614\\[-0.6ex]{\scriptsize$\pm$0.0358}} & \makecell{0.9513\\[-0.6ex]{\scriptsize$\pm$0.0309}} & \makecell{0.9519\\[-0.6ex]{\scriptsize$\pm$0.0319}} \\
AP\_Prostate\_Kidney  & \makecell{$\underline{0.9914}$\\[-0.6ex]{\scriptsize$\underline{\pm0.0117}$}} & \makecell{0.9876\\[-0.6ex]{\scriptsize$\pm$0.0186}} & \makecell{0.9886\\[-0.6ex]{\scriptsize$\pm$0.0185}} & \makecell{0.9860\\[-0.6ex]{\scriptsize$\pm$0.0149}} & \makecell{0.9877\\[-0.6ex]{\scriptsize$\pm$0.0156}} & \makecell{0.9856\\[-0.6ex]{\scriptsize$\pm$0.0198}} & \makecell{0.9714\\[-0.6ex]{\scriptsize$\pm$0.0272}} & \makecell{0.9761\\[-0.6ex]{\scriptsize$\pm$0.0275}} \\
AP\_Uterus\_Kidney  & \makecell{$\underline{0.9765}$\\[-0.6ex]{\scriptsize$\underline{\pm0.0201}$}} & \makecell{0.9677\\[-0.6ex]{\scriptsize$\pm$0.0229}} & \makecell{0.9679\\[-0.6ex]{\scriptsize$\pm$0.0245}} & \makecell{\textbf{0.9767}\\[-0.6ex]{\scriptsize\textbf{$\pm$0.0223}}} & \makecell{0.9713\\[-0.6ex]{\scriptsize$\pm$0.0230}} & \makecell{0.9617\\[-0.6ex]{\scriptsize$\pm$0.0255}} & \makecell{0.9538\\[-0.6ex]{\scriptsize$\pm$0.0282}} & \makecell{0.9618\\[-0.6ex]{\scriptsize$\pm$0.0240}} \\
AP\_Omentum\_Uterus  & \makecell{0.9193\\[-0.6ex]{\scriptsize$\pm$0.0195}} & \makecell{0.9064\\[-0.6ex]{\scriptsize$\pm$0.0455}} & \makecell{0.8801\\[-0.6ex]{\scriptsize$\pm$0.0364}} & \makecell{0.9035\\[-0.6ex]{\scriptsize$\pm$0.0504}} & \makecell{0.8977\\[-0.6ex]{\scriptsize$\pm$0.0448}} & \makecell{0.9028\\[-0.6ex]{\scriptsize$\pm$0.0493}} & \makecell{0.8589\\[-0.6ex]{\scriptsize$\pm$0.0531}} & \makecell{0.8443\\[-0.6ex]{\scriptsize$\pm$0.0697}} \\
AP\_Endometrium\_Lung  & \makecell{0.9572\\[-0.6ex]{\scriptsize$\pm$0.0501}} & \makecell{0.9518\\[-0.6ex]{\scriptsize$\pm$0.0456}} & \makecell{0.9257\\[-0.6ex]{\scriptsize$\pm$0.0516}} & \makecell{0.9433\\[-0.6ex]{\scriptsize$\pm$0.0486}} & \makecell{0.9371\\[-0.6ex]{\scriptsize$\pm$0.0526}} & \makecell{0.9477\\[-0.6ex]{\scriptsize$\pm$0.0475}} & \makecell{0.9305\\[-0.6ex]{\scriptsize$\pm$0.0540}} & \makecell{0.9291\\[-0.6ex]{\scriptsize$\pm$0.0530}} \\
AP\_Ovary\_Kidney  & \makecell{0.9764\\[-0.6ex]{\scriptsize$\pm$0.0189}} & \makecell{0.9752\\[-0.6ex]{\scriptsize$\pm$0.0170}} & \makecell{$\underline{0.9814}$\\[-0.6ex]{\scriptsize$\underline{\pm0.0142}$}} & \makecell{\textbf{0.9840}\\[-0.6ex]{\scriptsize\textbf{$\pm$0.0132}}} & \makecell{0.9770\\[-0.6ex]{\scriptsize$\pm$0.0142}} & \makecell{0.9761\\[-0.6ex]{\scriptsize$\pm$0.0152}} & \makecell{0.9680\\[-0.6ex]{\scriptsize$\pm$0.0201}} & \makecell{0.9706\\[-0.6ex]{\scriptsize$\pm$0.0197}} \\
AP\_Endometrium\_Ovary  & \makecell{\textbf{0.9049}\\[-0.6ex]{\scriptsize\textbf{$\pm$0.0435}}} & \makecell{0.8404\\[-0.6ex]{\scriptsize$\pm$0.0585}} & \makecell{0.8817\\[-0.6ex]{\scriptsize$\pm$0.0649}} & \makecell{0.8921\\[-0.6ex]{\scriptsize$\pm$0.0502}} & \makecell{0.8716\\[-0.6ex]{\scriptsize$\pm$0.0601}} & \makecell{0.8009\\[-0.6ex]{\scriptsize$\pm$0.0672}} & \makecell{0.8122\\[-0.6ex]{\scriptsize$\pm$0.0706}} & \makecell{0.8276\\[-0.6ex]{\scriptsize$\pm$0.0621}} \\
BASEHOCK  & \makecell{0.9659\\[-0.6ex]{\scriptsize$\pm$0.0077}} & \makecell{0.9759\\[-0.6ex]{\scriptsize$\pm$0.0079}} & \makecell{0.9626\\[-0.6ex]{\scriptsize$\pm$0.0081}} & \makecell{0.9625\\[-0.6ex]{\scriptsize$\pm$0.0082}} & \makecell{0.9575\\[-0.6ex]{\scriptsize$\pm$0.0080}} & \makecell{0.9739\\[-0.6ex]{\scriptsize$\pm$0.0067}} & \makecell{0.9110\\[-0.6ex]{\scriptsize$\pm$0.0148}} & \makecell{0.9127\\[-0.6ex]{\scriptsize$\pm$0.0126}} \\
ALLAML  & \makecell{\textbf{0.9836}\\[-0.6ex]{\scriptsize\textbf{$\pm$0.0334}}} & \makecell{0.9597\\[-0.6ex]{\scriptsize$\pm$0.0613}} & \makecell{0.9576\\[-0.6ex]{\scriptsize$\pm$0.0487}} & \makecell{0.9627\\[-0.6ex]{\scriptsize$\pm$0.0608}} & \makecell{0.9464\\[-0.6ex]{\scriptsize$\pm$0.0679}} & \makecell{0.9283\\[-0.6ex]{\scriptsize$\pm$0.0763}} & \makecell{0.8491\\[-0.6ex]{\scriptsize$\pm$0.1104}} & \makecell{0.8291\\[-0.6ex]{\scriptsize$\pm$0.1270}} \\
GLIOMA  & \makecell{0.7663\\[-0.6ex]{\scriptsize$\pm$0.1168}} & \makecell{0.7291\\[-0.6ex]{\scriptsize$\pm$0.1641}} & \makecell{0.6439\\[-0.6ex]{\scriptsize$\pm$0.1244}} & \makecell{0.6703\\[-0.6ex]{\scriptsize$\pm$0.1536}} & \makecell{0.7031\\[-0.6ex]{\scriptsize$\pm$0.1561}} & \makecell{0.7275\\[-0.6ex]{\scriptsize$\pm$0.1344}} & \makecell{0.4164\\[-0.6ex]{\scriptsize$\pm$0.1945}} & \makecell{0.2958\\[-0.6ex]{\scriptsize$\pm$0.1348}} \\
lung  & \makecell{0.9195\\[-0.6ex]{\scriptsize$\pm$0.0724}} & \makecell{0.8149\\[-0.6ex]{\scriptsize$\pm$0.1106}} & \makecell{0.8340\\[-0.6ex]{\scriptsize$\pm$0.1084}} & \makecell{0.8479\\[-0.6ex]{\scriptsize$\pm$0.1045}} & \makecell{0.8633\\[-0.6ex]{\scriptsize$\pm$0.0902}} & \makecell{0.7512\\[-0.6ex]{\scriptsize$\pm$0.0774}} & \makecell{0.7278\\[-0.6ex]{\scriptsize$\pm$0.1056}} & \makecell{0.7515\\[-0.6ex]{\scriptsize$\pm$0.1073}} \\
TOX-171  & \makecell{$\underline{0.9470}$\\[-0.6ex]{\scriptsize$\underline{\pm0.0310}$}} & \makecell{0.8126\\[-0.6ex]{\scriptsize$\pm$0.0702}} & \makecell{0.7574\\[-0.6ex]{\scriptsize$\pm$0.0632}} & \makecell{0.8473\\[-0.6ex]{\scriptsize$\pm$0.0606}} & \makecell{0.8068\\[-0.6ex]{\scriptsize$\pm$0.0602}} & \makecell{0.8063\\[-0.6ex]{\scriptsize$\pm$0.0602}} & \makecell{0.7956\\[-0.6ex]{\scriptsize$\pm$0.0829}} & \makecell{0.7977\\[-0.6ex]{\scriptsize$\pm$0.0833}} \\
warpPIE10P  & \makecell{0.9990\\[-0.6ex]{\scriptsize$\pm$0.0051}} & \makecell{0.9872\\[-0.6ex]{\scriptsize$\pm$0.0145}} & \makecell{0.9289\\[-0.6ex]{\scriptsize$\pm$0.0470}} & \makecell{0.9647\\[-0.6ex]{\scriptsize$\pm$0.0387}} & \makecell{0.9870\\[-0.6ex]{\scriptsize$\pm$0.0147}} & \makecell{0.9990\\[-0.6ex]{\scriptsize$\pm$0.0051}} & \makecell{0.9693\\[-0.6ex]{\scriptsize$\pm$0.0385}} & \makecell{0.9764\\[-0.6ex]{\scriptsize$\pm$0.0304}} \\
RELATHE  & \makecell{\textbf{0.9079}\\[-0.6ex]{\scriptsize\textbf{$\pm$0.0174}}} & \makecell{0.8999\\[-0.6ex]{\scriptsize$\pm$0.0218}} & \makecell{0.8912\\[-0.6ex]{\scriptsize$\pm$0.0234}} & \makecell{0.8815\\[-0.6ex]{\scriptsize$\pm$0.0217}} & \makecell{0.8915\\[-0.6ex]{\scriptsize$\pm$0.0267}} & \makecell{0.9055\\[-0.6ex]{\scriptsize$\pm$0.0191}} & \makecell{0.8498\\[-0.6ex]{\scriptsize$\pm$0.0231}} & \makecell{0.8578\\[-0.6ex]{\scriptsize$\pm$0.0234}} \\
colon  & \makecell{\textbf{0.8530}\\[-0.6ex]{\scriptsize\textbf{$\pm$0.0621}}} & \makecell{0.7897\\[-0.6ex]{\scriptsize$\pm$0.1086}} & \makecell{0.7313\\[-0.6ex]{\scriptsize$\pm$0.1187}} & \makecell{0.7274\\[-0.6ex]{\scriptsize$\pm$0.1121}} & \makecell{0.7976\\[-0.6ex]{\scriptsize$\pm$0.1077}} & \makecell{0.7686\\[-0.6ex]{\scriptsize$\pm$0.1156}} & \makecell{0.7294\\[-0.6ex]{\scriptsize$\pm$0.1072}} & \makecell{0.7174\\[-0.6ex]{\scriptsize$\pm$0.0688}} \\
warpAR10P  & \makecell{0.9422\\[-0.6ex]{\scriptsize$\pm$0.0771}} & \makecell{0.8904\\[-0.6ex]{\scriptsize$\pm$0.0785}} & \makecell{0.7542\\[-0.6ex]{\scriptsize$\pm$0.1124}} & \makecell{0.8252\\[-0.6ex]{\scriptsize$\pm$0.1114}} & \makecell{0.8970\\[-0.6ex]{\scriptsize$\pm$0.0828}} & \makecell{0.8892\\[-0.6ex]{\scriptsize$\pm$0.0898}} & \makecell{0.8676\\[-0.6ex]{\scriptsize$\pm$0.0806}} & \makecell{0.8459\\[-0.6ex]{\scriptsize$\pm$0.0744}} \\
cnae-9  & \makecell{\textbf{0.9540}\\[-0.6ex]{\scriptsize\textbf{$\pm$0.0153}}} & \makecell{0.9217\\[-0.6ex]{\scriptsize$\pm$0.0152}} & \makecell{0.9084\\[-0.6ex]{\scriptsize$\pm$0.0131}} & \makecell{0.8407\\[-0.6ex]{\scriptsize$\pm$0.0185}} & \makecell{0.9246\\[-0.6ex]{\scriptsize$\pm$0.0126}} & \makecell{0.9188\\[-0.6ex]{\scriptsize$\pm$0.0138}} & \makecell{0.9099\\[-0.6ex]{\scriptsize$\pm$0.0194}} & \makecell{0.8941\\[-0.6ex]{\scriptsize$\pm$0.0176}} \\
CLL-SUB-111  & \makecell{0.7993\\[-0.6ex]{\scriptsize$\pm$0.0863}} & \makecell{0.7937\\[-0.6ex]{\scriptsize$\pm$0.0639}} & \makecell{0.7964\\[-0.6ex]{\scriptsize$\pm$0.0708}} & \makecell{0.8002\\[-0.6ex]{\scriptsize$\pm$0.0727}} & \makecell{0.8176\\[-0.6ex]{\scriptsize$\pm$0.0508}} & \makecell{0.7851\\[-0.6ex]{\scriptsize$\pm$0.0731}} & \makecell{0.6966\\[-0.6ex]{\scriptsize$\pm$0.1011}} & \makecell{0.6489\\[-0.6ex]{\scriptsize$\pm$0.1322}} \\
GLI-85  & \makecell{0.8691\\[-0.6ex]{\scriptsize$\pm$0.0746}} & \makecell{0.8394\\[-0.6ex]{\scriptsize$\pm$0.0888}} & \makecell{0.8227\\[-0.6ex]{\scriptsize$\pm$0.0903}} & \makecell{0.8137\\[-0.6ex]{\scriptsize$\pm$0.0897}} & \makecell{0.8046\\[-0.6ex]{\scriptsize$\pm$0.0784}} & \makecell{0.8093\\[-0.6ex]{\scriptsize$\pm$0.0781}} & \makecell{0.7565\\[-0.6ex]{\scriptsize$\pm$0.1026}} & \makecell{0.7776\\[-0.6ex]{\scriptsize$\pm$0.0975}} \\
SMK-CAN-187  & \makecell{$\underline{0.7025}$\\[-0.6ex]{\scriptsize$\underline{\pm0.0632}$}} & \makecell{0.6723\\[-0.6ex]{\scriptsize$\pm$0.0715}} & \makecell{0.6580\\[-0.6ex]{\scriptsize$\pm$0.0767}} & \makecell{0.6678\\[-0.6ex]{\scriptsize$\pm$0.0751}} & \makecell{0.6780\\[-0.6ex]{\scriptsize$\pm$0.0803}} & \makecell{0.6744\\[-0.6ex]{\scriptsize$\pm$0.0868}} & \makecell{0.6482\\[-0.6ex]{\scriptsize$\pm$0.0730}} & \makecell{0.6475\\[-0.6ex]{\scriptsize$\pm$0.0683}} \\
arcene  & \makecell{$\underline{0.8440}$\\[-0.6ex]{\scriptsize$\underline{\pm0.0523}$}} & \makecell{0.7970\\[-0.6ex]{\scriptsize$\pm$0.0600}} & \makecell{0.7799\\[-0.6ex]{\scriptsize$\pm$0.0506}} & \makecell{0.7842\\[-0.6ex]{\scriptsize$\pm$0.0677}} & \makecell{0.8090\\[-0.6ex]{\scriptsize$\pm$0.0545}} & \makecell{0.8066\\[-0.6ex]{\scriptsize$\pm$0.0647}} & \makecell{0.7974\\[-0.6ex]{\scriptsize$\pm$0.0683}} & \makecell{0.7833\\[-0.6ex]{\scriptsize$\pm$0.0641}} \\
Dexter  & \makecell{0.9350\\[-0.6ex]{\scriptsize$\pm$0.0231}} & \makecell{0.9356\\[-0.6ex]{\scriptsize$\pm$0.0210}} & \makecell{0.9273\\[-0.6ex]{\scriptsize$\pm$0.0261}} & \makecell{0.9343\\[-0.6ex]{\scriptsize$\pm$0.0236}} & \makecell{\textbf{0.9366}\\[-0.6ex]{\scriptsize\textbf{$\pm$0.0224}}} & \makecell{$\underline{0.9365}$\\[-0.6ex]{\scriptsize$\underline{\pm0.0204}$}} & \makecell{0.8952\\[-0.6ex]{\scriptsize$\pm$0.0285}} & \makecell{0.8990\\[-0.6ex]{\scriptsize$\pm$0.0262}} \\
tumors\_C  & \makecell{0.5611\\[-0.6ex]{\scriptsize$\pm$0.1718}} & \makecell{0.4609\\[-0.6ex]{\scriptsize$\pm$0.1205}} & \makecell{0.5205\\[-0.6ex]{\scriptsize$\pm$0.1234}} & \makecell{0.4972\\[-0.6ex]{\scriptsize$\pm$0.1421}} & \makecell{0.4279\\[-0.6ex]{\scriptsize$\pm$0.1198}} & \makecell{0.4570\\[-0.6ex]{\scriptsize$\pm$0.1169}} & \makecell{$\underline{0.5860}$\\[-0.6ex]{\scriptsize$\underline{\pm0.1509}$}} & \makecell{0.5849\\[-0.6ex]{\scriptsize$\pm$0.1454}} \\
OVA\_Breast  & \makecell{$\underline{0.9615}$\\[-0.6ex]{\scriptsize$\underline{\pm0.0048}$}} & \makecell{0.9476\\[-0.6ex]{\scriptsize$\pm$0.0158}} & \makecell{0.9559\\[-0.6ex]{\scriptsize$\pm$0.0116}} & \makecell{0.9576\\[-0.6ex]{\scriptsize$\pm$0.0117}} & \makecell{0.9549\\[-0.6ex]{\scriptsize$\pm$0.0122}} & \makecell{0.9425\\[-0.6ex]{\scriptsize$\pm$0.0166}} & \makecell{0.9246\\[-0.6ex]{\scriptsize$\pm$0.0197}} & \makecell{0.9260\\[-0.6ex]{\scriptsize$\pm$0.0186}} \\
OVA\_Uterus  & \makecell{$\underline{0.7948}$\\[-0.6ex]{\scriptsize$\underline{\pm0.0458}$}} & \makecell{0.6492\\[-0.6ex]{\scriptsize$\pm$0.0482}} & \makecell{0.7664\\[-0.6ex]{\scriptsize$\pm$0.0343}} & \makecell{0.7553\\[-0.6ex]{\scriptsize$\pm$0.0401}} & \makecell{0.7246\\[-0.6ex]{\scriptsize$\pm$0.0458}} & \makecell{0.6303\\[-0.6ex]{\scriptsize$\pm$0.0426}} & \makecell{0.7156\\[-0.6ex]{\scriptsize$\pm$0.0531}} & \makecell{0.6983\\[-0.6ex]{\scriptsize$\pm$0.0440}} \\
OVA\_Lung  & \makecell{\textbf{0.8025}\\[-0.6ex]{\scriptsize\textbf{$\pm$0.0463}}} & \makecell{0.6492\\[-0.6ex]{\scriptsize$\pm$0.0482}} & \makecell{0.7664\\[-0.6ex]{\scriptsize$\pm$0.0343}} & \makecell{0.7553\\[-0.6ex]{\scriptsize$\pm$0.0401}} & \makecell{0.7246\\[-0.6ex]{\scriptsize$\pm$0.0458}} & \makecell{0.6303\\[-0.6ex]{\scriptsize$\pm$0.0426}} & \makecell{0.7156\\[-0.6ex]{\scriptsize$\pm$0.0531}} & \makecell{0.6983\\[-0.6ex]{\scriptsize$\pm$0.0440}} \\
OVA\_Endometrium  & \makecell{$\underline{0.6981}$\\[-0.6ex]{\scriptsize$\underline{\pm0.0927}$}} & \makecell{0.4986\\[-0.6ex]{\scriptsize$\pm$0.0245}} & \makecell{0.6466\\[-0.6ex]{\scriptsize$\pm$0.0788}} & \makecell{0.6388\\[-0.6ex]{\scriptsize$\pm$0.0826}} & \makecell{0.5572\\[-0.6ex]{\scriptsize$\pm$0.0801}} & \makecell{0.4955\\[-0.6ex]{\scriptsize$\pm$0.0199}} & \makecell{0.5674\\[-0.6ex]{\scriptsize$\pm$0.0613}} & \makecell{0.5623\\[-0.6ex]{\scriptsize$\pm$0.0658}} \\
ovarianTumour  & \makecell{\textbf{0.7217}\\[-0.6ex]{\scriptsize\textbf{$\pm$0.1190}}} & \makecell{0.5381\\[-0.6ex]{\scriptsize$\pm$0.0791}} & \makecell{0.5804\\[-0.6ex]{\scriptsize$\pm$0.0999}} & \makecell{0.6346\\[-0.6ex]{\scriptsize$\pm$0.0860}} & \makecell{0.5211\\[-0.6ex]{\scriptsize$\pm$0.0671}} & \makecell{0.5176\\[-0.6ex]{\scriptsize$\pm$0.0822}} & \makecell{0.5639\\[-0.6ex]{\scriptsize$\pm$0.1046}} & \makecell{0.5629\\[-0.6ex]{\scriptsize$\pm$0.1086}} \\
\bottomrule
\end{tabular}
\end{adjustbox}
\end{table*}

Compared to deep learning methods, DNOF also demonstrates more stable and robust advantages.
Neural decision forest methods fluctuate noticeably on datasets such as GLIOMA, colon, and the OVA series, since their parameters scale with feature dimensions and complex nonlinear splits are difficult to learn stably with limited samples.
TabNet performs poorly on almost all datasets, indicating that attention-based feature selection struggles to learn stable weights under small-sample conditions.
DANet fluctuates overall, and ProtoGate, despite good results on some tasks (e.g., TOX-171, warpAR10P), fails to maintain stable advantages on complex datasets due to the limited expressive power of nearest-neighbor prototypes.
TabM performs strongly on some datasets but remains unstable on others, as it lacks mechanisms targeting high-dimensional features.
TabICL and TabPFNv3 achieve high accuracy on some datasets (e.g., lung, warpAR10P) but decline noticeably on others (e.g., tumors\_C, OVA\_Endometrium), since pretrained models rely on large-scale priors that transfer imperfectly under distribution shifts or small samples.
In contrast, the per-tree masks of DNOF drive the trees toward complementary subspaces of the high-dimensional features, while the shared oblique decision network keeps the model capacity independent of the ensemble size and regularizes learning over diverse views under limited samples.

\begin{table*}[htp]
\centering
\caption{Performance comparison with deep tabular learning methods. 
Results are reported as mean$\pm$std over $5\times5$ cross-validation. 
The best and second best mean scores among all methods are highlighted in \textbf{bold} and \underline{underline}, respectively.}
\label{tab:results_deep}
\begin{adjustbox}{max width=\textwidth}
\renewcommand{\arraystretch}{1.05}
\begin{tabular}{lccccccccccc}
\toprule
Dataset & DNOF & NODE & NCART & GRANDE & DOFEN & TabNet & DANet & ProtoGate & TabM & TabICL & TabPFNv3 \\
\midrule
AP\_Endometrium\_Breast  & \makecell{\textbf{0.9710}\\[-0.6ex]{\scriptsize\textbf{$\pm$0.0291}}} & \makecell{0.9563\\[-0.6ex]{\scriptsize$\pm$0.0314}} & \makecell{0.9585\\[-0.6ex]{\scriptsize$\pm$0.0370}} & \makecell{0.9525\\[-0.6ex]{\scriptsize$\pm$0.0412}} & \makecell{0.9478\\[-0.6ex]{\scriptsize$\pm$0.0420}} & \makecell{0.5433\\[-0.6ex]{\scriptsize$\pm$0.0575}} & \makecell{0.9526\\[-0.6ex]{\scriptsize$\pm$0.0410}} & \makecell{0.9425\\[-0.6ex]{\scriptsize$\pm$0.0366}} & \makecell{0.9607\\[-0.6ex]{\scriptsize$\pm$0.0323}} & \makecell{0.9520\\[-0.6ex]{\scriptsize$\pm$0.0314}} & \makecell{$\underline{0.9691}$\\[-0.6ex]{\scriptsize$\underline{\pm0.0291}$}} \\
AP\_Endometrium\_Prostate  & \makecell{\textbf{1.0000}\\[-0.6ex]{\scriptsize\textbf{$\pm$0.0000}}} & \makecell{$\underline{0.9969}$\\[-0.6ex]{\scriptsize$\underline{\pm0.0107}$}} & \makecell{0.9844\\[-0.6ex]{\scriptsize$\pm$0.0298}} & \makecell{0.9799\\[-0.6ex]{\scriptsize$\pm$0.0226}} & \makecell{0.9830\\[-0.6ex]{\scriptsize$\pm$0.0196}} & \makecell{0.5766\\[-0.6ex]{\scriptsize$\pm$0.0857}} & \makecell{0.9749\\[-0.6ex]{\scriptsize$\pm$0.0380}} & \makecell{0.9459\\[-0.6ex]{\scriptsize$\pm$0.0606}} & \makecell{0.9938\\[-0.6ex]{\scriptsize$\pm$0.0145}} & \makecell{0.9861\\[-0.6ex]{\scriptsize$\pm$0.0189}} & \makecell{0.9938\\[-0.6ex]{\scriptsize$\pm$0.0144}} \\
\bottomrule
\end{tabular}
\end{adjustbox}
\end{table*}

\subsection{Extended Baseline Results}
\label{sec:extended-baseline-results}

This subsection reports the extended comparison between DNOF and the five additional baselines described in the Baseline Algorithms subsection, covering all 32 datasets.
\Cref{tab:results-extended} reports the Macro-F1 scores, where each cell gives the mean$\pm$std over the $5\times5$ cross-validation folds.
The bottom rows summarize the average Macro-F1 across datasets and the number of datasets on which each method surpasses DNOF.

\begin{table*}[htp]
\centering
\caption{Extended comparison with additional recent baselines. 
Results are reported as mean$\pm$std over $5\times5$ cross-validation. 
The best and second best mean scores among the compared methods are highlighted in \textbf{bold} and \underline{underline}, respectively.}
\label{tab:results-extended}
\begin{adjustbox}{max width=\textwidth}
\renewcommand{\arraystretch}{1.05}
\begin{tabular}{lccccccc}
\toprule
Dataset & DNOF & GOTabPFN & LLSPIN & STG & TabPFN-Wide & BART & sparse BART \\
\midrule
AP\_Endometrium\_Breast & \makecell{\textbf{0.9710}\\[-0.6ex]{\scriptsize\textbf{$\pm$0.0291}}} & \makecell{0.9660\\[-0.6ex]{\scriptsize$\pm$0.0275}} & \makecell{0.9526\\[-0.6ex]{\scriptsize$\pm$0.0350}} & \makecell{$\underline{0.9667}$\\[-0.6ex]{\scriptsize$\underline{\pm0.0273}$}} & \makecell{0.9629\\[-0.6ex]{\scriptsize$\pm$0.0284}} & \makecell{0.4388\\[-0.6ex]{\scriptsize$\pm$0.0530}} & \makecell{0.4271\\[-0.6ex]{\scriptsize$\pm$0.0433}} \\
AP\_Endometrium\_Prostate & \makecell{\textbf{1.0000}\\[-0.6ex]{\scriptsize\textbf{$\pm$0.0000}}} & \makecell{0.9922\\[-0.6ex]{\scriptsize$\pm$0.0192}} & \makecell{$\underline{0.9969}$\\[-0.6ex]{\scriptsize$\underline{\pm0.0105}$}} & \makecell{0.9954\\[-0.6ex]{\scriptsize$\pm$0.0126}} & \makecell{0.9908\\[-0.6ex]{\scriptsize$\pm$0.0165}} & \makecell{0.5071\\[-0.6ex]{\scriptsize$\pm$0.1195}} & \makecell{0.5010\\[-0.6ex]{\scriptsize$\pm$0.1156}} \\
AP\_Breast\_Omentum & \makecell{0.9437\\[-0.6ex]{\scriptsize$\pm$0.0257}} & \makecell{0.9357\\[-0.6ex]{\scriptsize$\pm$0.0223}} & \makecell{0.9402\\[-0.6ex]{\scriptsize$\pm$0.0238}} & \makecell{\textbf{0.9512}\\[-0.6ex]{\scriptsize\textbf{$\pm$0.0257}}} & \makecell{$\underline{0.9455}$\\[-0.6ex]{\scriptsize$\underline{\pm0.0268}$}} & \makecell{0.4486\\[-0.6ex]{\scriptsize$\pm$0.0437}} & \makecell{0.4537\\[-0.6ex]{\scriptsize$\pm$0.0363}} \\
AP\_Colon\_Omentum & \makecell{0.9042\\[-0.6ex]{\scriptsize$\pm$0.0240}} & \makecell{0.9074\\[-0.6ex]{\scriptsize$\pm$0.0359}} & \makecell{$\underline{0.9160}$\\[-0.6ex]{\scriptsize$\underline{\pm0.0354}$}} & \makecell{0.9052\\[-0.6ex]{\scriptsize$\pm$0.0483}} & \makecell{\textbf{0.9205}\\[-0.6ex]{\scriptsize\textbf{$\pm$0.0440}}} & \makecell{0.4531\\[-0.6ex]{\scriptsize$\pm$0.0519}} & \makecell{0.4547\\[-0.6ex]{\scriptsize$\pm$0.0396}} \\
AP\_Omentum\_Kidney & \makecell{\textbf{0.9761}\\[-0.6ex]{\scriptsize\textbf{$\pm$0.0216}}} & \makecell{0.9686\\[-0.6ex]{\scriptsize$\pm$0.0228}} & \makecell{0.9689\\[-0.6ex]{\scriptsize$\pm$0.0258}} & \makecell{0.9660\\[-0.6ex]{\scriptsize$\pm$0.0276}} & \makecell{$\underline{0.9710}$\\[-0.6ex]{\scriptsize$\underline{\pm0.0227}$}} & \makecell{0.4906\\[-0.6ex]{\scriptsize$\pm$0.0705}} & \makecell{0.4825\\[-0.6ex]{\scriptsize$\pm$0.0540}} \\
AP\_Prostate\_Kidney & \makecell{\textbf{0.9914}\\[-0.6ex]{\scriptsize\textbf{$\pm$0.0117}}} & \makecell{0.9907\\[-0.6ex]{\scriptsize$\pm$0.0132}} & \makecell{0.9820\\[-0.6ex]{\scriptsize$\pm$0.0175}} & \makecell{$\underline{0.9913}$\\[-0.6ex]{\scriptsize$\underline{\pm0.0180}$}} & \makecell{0.9834\\[-0.6ex]{\scriptsize$\pm$0.0167}} & \makecell{0.4704\\[-0.6ex]{\scriptsize$\pm$0.0655}} & \makecell{0.4623\\[-0.6ex]{\scriptsize$\pm$0.0693}} \\
AP\_Uterus\_Kidney & \makecell{\textbf{0.9765}\\[-0.6ex]{\scriptsize\textbf{$\pm$0.0201}}} & \makecell{0.9716\\[-0.6ex]{\scriptsize$\pm$0.0221}} & \makecell{0.9755\\[-0.6ex]{\scriptsize$\pm$0.0248}} & \makecell{$\underline{0.9759}$\\[-0.6ex]{\scriptsize$\underline{\pm0.0240}$}} & \makecell{0.9722\\[-0.6ex]{\scriptsize$\pm$0.0236}} & \makecell{0.4951\\[-0.6ex]{\scriptsize$\pm$0.0501}} & \makecell{0.4795\\[-0.6ex]{\scriptsize$\pm$0.0564}} \\
AP\_Omentum\_Uterus & \makecell{\textbf{0.9193}\\[-0.6ex]{\scriptsize\textbf{$\pm$0.0195}}} & \makecell{0.8978\\[-0.6ex]{\scriptsize$\pm$0.0356}} & \makecell{0.9016\\[-0.6ex]{\scriptsize$\pm$0.0274}} & \makecell{$\underline{0.9144}$\\[-0.6ex]{\scriptsize$\underline{\pm0.0381}$}} & \makecell{0.9117\\[-0.6ex]{\scriptsize$\pm$0.0364}} & \makecell{0.5164\\[-0.6ex]{\scriptsize$\pm$0.0633}} & \makecell{0.4962\\[-0.6ex]{\scriptsize$\pm$0.0553}} \\
AP\_Endometrium\_Lung & \makecell{0.9572\\[-0.6ex]{\scriptsize$\pm$0.0501}} & \makecell{0.9420\\[-0.6ex]{\scriptsize$\pm$0.0364}} & \makecell{0.9507\\[-0.6ex]{\scriptsize$\pm$0.0332}} & \makecell{\textbf{0.9600}\\[-0.6ex]{\scriptsize\textbf{$\pm$0.0381}}} & \makecell{$\underline{0.9593}$\\[-0.6ex]{\scriptsize$\underline{\pm0.0350}$}} & \makecell{0.4736\\[-0.6ex]{\scriptsize$\pm$0.0747}} & \makecell{0.4685\\[-0.6ex]{\scriptsize$\pm$0.0675}} \\
AP\_Ovary\_Kidney & \makecell{0.9764\\[-0.6ex]{\scriptsize$\pm$0.0189}} & \makecell{\textbf{0.9827}\\[-0.6ex]{\scriptsize\textbf{$\pm$0.0126}}} & \makecell{0.9809\\[-0.6ex]{\scriptsize$\pm$0.0119}} & \makecell{0.9800\\[-0.6ex]{\scriptsize$\pm$0.0147}} & \makecell{$\underline{0.9822}$\\[-0.6ex]{\scriptsize$\underline{\pm0.0133}$}} & \makecell{0.5005\\[-0.6ex]{\scriptsize$\pm$0.0559}} & \makecell{0.4962\\[-0.6ex]{\scriptsize$\pm$0.0631}} \\
AP\_Endometrium\_Ovary & \makecell{\textbf{0.9049}\\[-0.6ex]{\scriptsize\textbf{$\pm$0.0435}}} & \makecell{0.8864\\[-0.6ex]{\scriptsize$\pm$0.0555}} & \makecell{0.8664\\[-0.6ex]{\scriptsize$\pm$0.0449}} & \makecell{0.8982\\[-0.6ex]{\scriptsize$\pm$0.0432}} & \makecell{$\underline{0.9022}$\\[-0.6ex]{\scriptsize$\underline{\pm0.0517}$}} & \makecell{0.4498\\[-0.6ex]{\scriptsize$\pm$0.0639}} & \makecell{0.4518\\[-0.6ex]{\scriptsize$\pm$0.0670}} \\
BASEHOCK & \makecell{0.9659\\[-0.6ex]{\scriptsize$\pm$0.0077}} & \makecell{0.9514\\[-0.6ex]{\scriptsize$\pm$0.0100}} & \makecell{0.9696\\[-0.6ex]{\scriptsize$\pm$0.0085}} & \makecell{$\underline{0.9730}$\\[-0.6ex]{\scriptsize$\underline{\pm0.0091}$}} & \makecell{\textbf{0.9800}\\[-0.6ex]{\scriptsize\textbf{$\pm$0.0084}}} & \makecell{0.4994\\[-0.6ex]{\scriptsize$\pm$0.0231}} & \makecell{0.5005\\[-0.6ex]{\scriptsize$\pm$0.0274}} \\
ALLAML & \makecell{\textbf{0.9836}\\[-0.6ex]{\scriptsize\textbf{$\pm$0.0334}}} & \makecell{0.8601\\[-0.6ex]{\scriptsize$\pm$0.0803}} & \makecell{0.9450\\[-0.6ex]{\scriptsize$\pm$0.0561}} & \makecell{0.9734\\[-0.6ex]{\scriptsize$\pm$0.0461}} & \makecell{$\underline{0.9748}$\\[-0.6ex]{\scriptsize$\underline{\pm0.0475}$}} & \makecell{0.5159\\[-0.6ex]{\scriptsize$\pm$0.1198}} & \makecell{0.5385\\[-0.6ex]{\scriptsize$\pm$0.1304}} \\
GLIOMA & \makecell{\textbf{0.7663}\\[-0.6ex]{\scriptsize\textbf{$\pm$0.1168}}} & \makecell{0.6715\\[-0.6ex]{\scriptsize$\pm$0.1818}} & \makecell{0.2875\\[-0.6ex]{\scriptsize$\pm$0.1102}} & \makecell{$\underline{0.7056}$\\[-0.6ex]{\scriptsize$\underline{\pm0.1463}$}} & \makecell{0.6845\\[-0.6ex]{\scriptsize$\pm$0.1472}} & \makecell{0.2925\\[-0.6ex]{\scriptsize$\pm$0.1410}} & \makecell{0.2687\\[-0.6ex]{\scriptsize$\pm$0.1609}} \\
lung & \makecell{0.9195\\[-0.6ex]{\scriptsize$\pm$0.0724}} & \makecell{0.9246\\[-0.6ex]{\scriptsize$\pm$0.0638}} & \makecell{0.3806\\[-0.6ex]{\scriptsize$\pm$0.1337}} & \makecell{$\underline{0.9556}$\\[-0.6ex]{\scriptsize$\underline{\pm0.0306}$}} & \makecell{\textbf{0.9582}\\[-0.6ex]{\scriptsize\textbf{$\pm$0.0254}}} & \makecell{0.1655\\[-0.6ex]{\scriptsize$\pm$0.0587}} & \makecell{0.1555\\[-0.6ex]{\scriptsize$\pm$0.0555}} \\
TOX-171 & \makecell{$\underline{0.9470}$\\[-0.6ex]{\scriptsize$\underline{\pm0.0310}$}} & \makecell{0.8842\\[-0.6ex]{\scriptsize$\pm$0.0617}} & \makecell{0.1524\\[-0.6ex]{\scriptsize$\pm$0.0813}} & \makecell{\textbf{0.9529}\\[-0.6ex]{\scriptsize\textbf{$\pm$0.0369}}} & \makecell{0.8359\\[-0.6ex]{\scriptsize$\pm$0.0760}} & \makecell{0.2540\\[-0.6ex]{\scriptsize$\pm$0.0743}} & \makecell{0.2591\\[-0.6ex]{\scriptsize$\pm$0.0604}} \\
warpPIE10P & \makecell{$\underline{0.9990}$\\[-0.6ex]{\scriptsize$\underline{\pm0.0051}$}} & \makecell{\textbf{1.0000}\\[-0.6ex]{\scriptsize\textbf{$\pm$0.0000}}} & \makecell{0.0745\\[-0.6ex]{\scriptsize$\pm$0.0838}} & \makecell{1.0000\\[-0.6ex]{\scriptsize$\pm$0.0000}} & \makecell{0.9959\\[-0.6ex]{\scriptsize$\pm$0.0093}} & \makecell{0.0762\\[-0.6ex]{\scriptsize$\pm$0.0309}} & \makecell{0.0796\\[-0.6ex]{\scriptsize$\pm$0.0354}} \\
RELATHE & \makecell{\textbf{0.9079}\\[-0.6ex]{\scriptsize\textbf{$\pm$0.0174}}} & \makecell{0.8844\\[-0.6ex]{\scriptsize$\pm$0.0190}} & \makecell{0.8950\\[-0.6ex]{\scriptsize$\pm$0.0162}} & \makecell{$\underline{0.8981}$\\[-0.6ex]{\scriptsize$\underline{\pm0.0175}$}} & \makecell{0.8981\\[-0.6ex]{\scriptsize$\pm$0.0175}} & \makecell{0.5066\\[-0.6ex]{\scriptsize$\pm$0.0245}} & \makecell{0.5059\\[-0.6ex]{\scriptsize$\pm$0.0279}} \\
colon & \makecell{\textbf{0.8530}\\[-0.6ex]{\scriptsize\textbf{$\pm$0.0621}}} & \makecell{0.7726\\[-0.6ex]{\scriptsize$\pm$0.0974}} & \makecell{0.4078\\[-0.6ex]{\scriptsize$\pm$0.1499}} & \makecell{$\underline{0.8266}$\\[-0.6ex]{\scriptsize$\underline{\pm0.0805}$}} & \makecell{0.8058\\[-0.6ex]{\scriptsize$\pm$0.0990}} & \makecell{0.5463\\[-0.6ex]{\scriptsize$\pm$0.1571}} & \makecell{0.5136\\[-0.6ex]{\scriptsize$\pm$0.1506}} \\
warpAR10P & \makecell{0.9422\\[-0.6ex]{\scriptsize$\pm$0.0771}} & \makecell{$\underline{0.9688}$\\[-0.6ex]{\scriptsize$\underline{\pm0.0323}$}} & \makecell{0.0361\\[-0.6ex]{\scriptsize$\pm$0.0307}} & \makecell{\textbf{0.9708}\\[-0.6ex]{\scriptsize\textbf{$\pm$0.0417}}} & \makecell{0.9255\\[-0.6ex]{\scriptsize$\pm$0.0586}} & \makecell{0.0862\\[-0.6ex]{\scriptsize$\pm$0.0406}} & \makecell{0.0699\\[-0.6ex]{\scriptsize$\pm$0.0397}} \\
cnae-9 & \makecell{$\underline{0.9540}$\\[-0.6ex]{\scriptsize$\underline{\pm0.0153}$}} & \makecell{\textbf{0.9578}\\[-0.6ex]{\scriptsize\textbf{$\pm$0.0097}}} & \makecell{0.9143\\[-0.6ex]{\scriptsize$\pm$0.0378}} & \makecell{0.9512\\[-0.6ex]{\scriptsize$\pm$0.0121}} & \makecell{0.8815\\[-0.6ex]{\scriptsize$\pm$0.0276}} & \makecell{0.1122\\[-0.6ex]{\scriptsize$\pm$0.0219}} & \makecell{0.1073\\[-0.6ex]{\scriptsize$\pm$0.0220}} \\
CLL-SUB-111 & \makecell{0.7993\\[-0.6ex]{\scriptsize$\pm$0.0863}} & \makecell{0.7261\\[-0.6ex]{\scriptsize$\pm$0.0718}} & \makecell{0.7933\\[-0.6ex]{\scriptsize$\pm$0.0651}} & \makecell{\textbf{0.8170}\\[-0.6ex]{\scriptsize\textbf{$\pm$0.0562}}} & \makecell{$\underline{0.8113}$\\[-0.6ex]{\scriptsize$\underline{\pm0.0647}$}} & \makecell{0.3046\\[-0.6ex]{\scriptsize$\pm$0.0830}} & \makecell{0.2881\\[-0.6ex]{\scriptsize$\pm$0.0609}} \\
GLI-85 & \makecell{$\underline{0.8691}$\\[-0.6ex]{\scriptsize$\underline{\pm0.0746}$}} & \makecell{0.8056\\[-0.6ex]{\scriptsize$\pm$0.0853}} & \makecell{0.8013\\[-0.6ex]{\scriptsize$\pm$0.0966}} & \makecell{\textbf{0.8722}\\[-0.6ex]{\scriptsize\textbf{$\pm$0.0727}}} & \makecell{0.8652\\[-0.6ex]{\scriptsize$\pm$0.0599}} & \makecell{0.5544\\[-0.6ex]{\scriptsize$\pm$0.1282}} & \makecell{0.5556\\[-0.6ex]{\scriptsize$\pm$0.1164}} \\
SMK-CAN-187 & \makecell{\textbf{0.7025}\\[-0.6ex]{\scriptsize\textbf{$\pm$0.0632}}} & \makecell{$\underline{0.6897}$\\[-0.6ex]{\scriptsize$\underline{\pm0.0739}$}} & \makecell{0.6845\\[-0.6ex]{\scriptsize$\pm$0.0553}} & \makecell{0.6067\\[-0.6ex]{\scriptsize$\pm$0.1360}} & \makecell{0.6838\\[-0.6ex]{\scriptsize$\pm$0.0835}} & \makecell{0.5001\\[-0.6ex]{\scriptsize$\pm$0.0698}} & \makecell{0.5279\\[-0.6ex]{\scriptsize$\pm$0.0886}} \\
arcene & \makecell{0.8440\\[-0.6ex]{\scriptsize$\pm$0.0523}} & \makecell{\textbf{0.8810}\\[-0.6ex]{\scriptsize\textbf{$\pm$0.0519}}} & \makecell{0.8323\\[-0.6ex]{\scriptsize$\pm$0.0577}} & \makecell{$\underline{0.8741}$\\[-0.6ex]{\scriptsize$\underline{\pm0.0619}$}} & \makecell{0.8465\\[-0.6ex]{\scriptsize$\pm$0.0473}} & \makecell{0.5082\\[-0.6ex]{\scriptsize$\pm$0.0848}} & \makecell{0.4961\\[-0.6ex]{\scriptsize$\pm$0.0734}} \\
Dexter & \makecell{\textbf{0.9350}\\[-0.6ex]{\scriptsize\textbf{$\pm$0.0231}}} & \makecell{$\underline{0.9246}$\\[-0.6ex]{\scriptsize$\underline{\pm0.0258}$}} & \makecell{0.7984\\[-0.6ex]{\scriptsize$\pm$0.0223}} & \makecell{0.9105\\[-0.6ex]{\scriptsize$\pm$0.0267}} & \makecell{0.8951\\[-0.6ex]{\scriptsize$\pm$0.0349}} & \makecell{0.5007\\[-0.6ex]{\scriptsize$\pm$0.0392}} & \makecell{0.5053\\[-0.6ex]{\scriptsize$\pm$0.0497}} \\
tumors\_C & \makecell{$\underline{0.5611}$\\[-0.6ex]{\scriptsize$\underline{\pm0.1718}$}} & \makecell{0.5314\\[-0.6ex]{\scriptsize$\pm$0.1450}} & \makecell{\textbf{0.5719}\\[-0.6ex]{\scriptsize\textbf{$\pm$0.1277}}} & \makecell{0.5214\\[-0.6ex]{\scriptsize$\pm$0.1428}} & \makecell{0.4184\\[-0.6ex]{\scriptsize$\pm$0.0825}} & \makecell{0.4845\\[-0.6ex]{\scriptsize$\pm$0.1603}} & \makecell{0.4977\\[-0.6ex]{\scriptsize$\pm$0.1533}} \\
OVA\_Breast & \makecell{\textbf{0.9615}\\[-0.6ex]{\scriptsize\textbf{$\pm$0.0048}}} & \makecell{0.9577\\[-0.6ex]{\scriptsize$\pm$0.0113}} & \makecell{0.9577\\[-0.6ex]{\scriptsize$\pm$0.0114}} & \makecell{0.9551\\[-0.6ex]{\scriptsize$\pm$0.0107}} & \makecell{$\underline{0.9601}$\\[-0.6ex]{\scriptsize$\underline{\pm0.0122}$}} & \makecell{0.4548\\[-0.6ex]{\scriptsize$\pm$0.0230}} & \makecell{0.4647\\[-0.6ex]{\scriptsize$\pm$0.0292}} \\
OVA\_Uterus & \makecell{0.7948\\[-0.6ex]{\scriptsize$\pm$0.0458}} & \makecell{0.7976\\[-0.6ex]{\scriptsize$\pm$0.0372}} & \makecell{$\underline{0.8012}$\\[-0.6ex]{\scriptsize$\underline{\pm0.0449}$}} & \makecell{0.7939\\[-0.6ex]{\scriptsize$\pm$0.0399}} & \makecell{\textbf{0.8061}\\[-0.6ex]{\scriptsize\textbf{$\pm$0.0322}}} & \makecell{0.3915\\[-0.6ex]{\scriptsize$\pm$0.0215}} & \makecell{0.3921\\[-0.6ex]{\scriptsize$\pm$0.0262}} \\
OVA\_Lung & \makecell{$\underline{0.8025}$\\[-0.6ex]{\scriptsize$\underline{\pm0.0463}$}} & \makecell{0.7976\\[-0.6ex]{\scriptsize$\pm$0.0372}} & \makecell{0.8015\\[-0.6ex]{\scriptsize$\pm$0.0445}} & \makecell{0.7939\\[-0.6ex]{\scriptsize$\pm$0.0399}} & \makecell{\textbf{0.8061}\\[-0.6ex]{\scriptsize\textbf{$\pm$0.0322}}} & \makecell{0.3915\\[-0.6ex]{\scriptsize$\pm$0.0215}} & \makecell{0.3921\\[-0.6ex]{\scriptsize$\pm$0.0262}} \\
OVA\_Endometrium & \makecell{$\underline{0.6981}$\\[-0.6ex]{\scriptsize$\underline{\pm0.0927}$}} & \makecell{0.6666\\[-0.6ex]{\scriptsize$\pm$0.0698}} & \makecell{\textbf{0.7199}\\[-0.6ex]{\scriptsize\textbf{$\pm$0.0491}}} & \makecell{0.6564\\[-0.6ex]{\scriptsize$\pm$0.1094}} & \makecell{0.5747\\[-0.6ex]{\scriptsize$\pm$0.0751}} & \makecell{0.3628\\[-0.6ex]{\scriptsize$\pm$0.0242}} & \makecell{0.3687\\[-0.6ex]{\scriptsize$\pm$0.0228}} \\
ovarianTumour & \makecell{\textbf{0.7217}\\[-0.6ex]{\scriptsize\textbf{$\pm$0.1190}}} & \makecell{0.6842\\[-0.6ex]{\scriptsize$\pm$0.1012}} & \makecell{$\underline{0.7151}$\\[-0.6ex]{\scriptsize$\underline{\pm0.1017}$}} & \makecell{0.5122\\[-0.6ex]{\scriptsize$\pm$0.1736}} & \makecell{0.5736\\[-0.6ex]{\scriptsize$\pm$0.1377}} & \makecell{0.2625\\[-0.6ex]{\scriptsize$\pm$0.0474}} & \makecell{0.2457\\[-0.6ex]{\scriptsize$\pm$0.0591}} \\
\midrule
Average F1 & 0.8890 & 0.8681 & 0.7491 & 0.8758 & 0.8651 & 0.4067 & 0.4033 \\
Wins vs.\ DNOF & --- & 8/32 & 6/32 & 12/32 & 10/32 & 0/32 & 0/32 \\
\bottomrule
\end{tabular}
\end{adjustbox}
\end{table*}

DNOF achieves the highest average Macro-F1 of 0.8890 across all 32 datasets.
Among the four recent HDLSS-oriented methods, STG attains the closest average score of 0.8758, followed by GOTabPFN at 0.8681 and TabPFN-Wide at 0.8651, while LLSPIN reaches 0.7491.
In the head-to-head comparison, DNOF outperforms GOTabPFN on 24 of 32 datasets, LLSPIN on 26, STG on 20, and TabPFN-Wide on 22.
The two BART variants score substantially lower, with average Macro-F1 of 0.4067 and 0.4033 respectively, and neither surpasses DNOF on any dataset.
These results confirm that DNOF maintains its advantage over the additional recent baselines under the same evaluation protocol.

\subsection{Results under Additional Evaluation Metrics}
\label{sec:additional-metrics}

Macro-F1 serves as the primary metric in the main paper because HDLSS datasets often exhibit class imbalance. 
To provide a more comprehensive view, this subsection further reports four metrics, namely Accuracy, MCC, Macro-Precision, and Macro-Recall, for all 18 compared methods on the 32 datasets. 
Each cell reports the mean and standard deviation over the $5\times5$ cross-validation folds, and the best and second best mean scores within each row are highlighted in bold and underline, following the same presentation as the main comparison tables.

\textbf{Accuracy.} The accuracy results are reported in Table~\ref{tab:acc-classic} for classic pipelines and Table~\ref{tab:acc-deep} for deep tabular models. DNOF attains the best average rank of 3.39 among all compared methods, consistent with its Macro-F1 behavior.
\textbf{MCC.} Tables~\ref{tab:mcc-classic} and~\ref{tab:mcc-deep} report the Matthews correlation coefficient results. DNOF again ranks first with an average rank of 3.09, indicating that its advantage persists under a metric that is robust to class imbalance.
\textbf{Macro-Precision.} The macro-precision results are reported in Tables~\ref{tab:prec-classic} and~\ref{tab:prec-deep}, where DNOF attains the best average rank of 4.06.
\textbf{Macro-Recall.} The macro-recall results are reported in Tables~\ref{tab:rec-classic} and~\ref{tab:rec-deep}, where DNOF ranks first with an average rank of 3.05.

\begin{table*}[htp]
\centering
\caption{Accuracy comparison with classic methods. 
Results are reported as mean$\pm$std over $5\times5$ cross-validation. 
The best and second best mean scores among all methods are highlighted in \textbf{bold} and \underline{underline}, respectively.}
\label{tab:acc-classic}
\begin{adjustbox}{max width=\textwidth}
\renewcommand{\arraystretch}{1.05}
\begin{tabular}{lcccccccc}
\toprule
Dataset & DNOF & RandomForest & XGBoost & lightGBM & CatBoost & SPORF & PCA+lGBM & SVD+lGBM \\
\midrule
AP\_Endometrium\_Breast  & \makecell{\textbf{0.9862}\\[-0.6ex]{\scriptsize\textbf{$\pm$0.0130}}} & \makecell{0.9728\\[-0.6ex]{\scriptsize$\pm$0.0192}} & \makecell{0.9709\\[-0.6ex]{\scriptsize$\pm$0.0204}} & \makecell{$\underline{0.9738}$\\[-0.6ex]{\scriptsize$\underline{\pm0.0193}$}} & \makecell{0.9714\\[-0.6ex]{\scriptsize$\pm$0.0162}} & \makecell{0.9694\\[-0.6ex]{\scriptsize$\pm$0.0179}} & \makecell{0.9640\\[-0.6ex]{\scriptsize$\pm$0.0239}} & \makecell{0.9654\\[-0.6ex]{\scriptsize$\pm$0.0247}} \\
AP\_Endometrium\_Prostate  & \makecell{\textbf{1.0000}\\[-0.6ex]{\scriptsize\textbf{$\pm$0.0000}}} & \makecell{0.9846\\[-0.6ex]{\scriptsize$\pm$0.0192}} & \makecell{$\underline{0.9892}$\\[-0.6ex]{\scriptsize$\underline{\pm0.0236}$}} & \makecell{0.9692\\[-0.6ex]{\scriptsize$\pm$0.0400}} & \makecell{0.9846\\[-0.6ex]{\scriptsize$\pm$0.0192}} & \makecell{0.9846\\[-0.6ex]{\scriptsize$\pm$0.0192}} & \makecell{0.9862\\[-0.6ex]{\scriptsize$\pm$0.0245}} & \makecell{0.9877\\[-0.6ex]{\scriptsize$\pm$0.0241}} \\
AP\_Breast\_Omentum  & \makecell{$\underline{0.9682}$\\[-0.6ex]{\scriptsize$\underline{\pm0.0132}$}} & \makecell{0.9663\\[-0.6ex]{\scriptsize$\pm$0.0178}} & \makecell{\textbf{0.9725}\\[-0.6ex]{\scriptsize\textbf{$\pm$0.0140}}} & \makecell{0.9649\\[-0.6ex]{\scriptsize$\pm$0.0186}} & \makecell{0.9634\\[-0.6ex]{\scriptsize$\pm$0.0175}} & \makecell{0.9634\\[-0.6ex]{\scriptsize$\pm$0.0150}} & \makecell{0.9416\\[-0.6ex]{\scriptsize$\pm$0.0212}} & \makecell{0.9378\\[-0.6ex]{\scriptsize$\pm$0.0173}} \\
\bottomrule
\end{tabular}
\end{adjustbox}
\end{table*}

\begin{table*}[htp]
\centering
\caption{Accuracy comparison with deep tabular learning methods. 
Results are reported as mean$\pm$std over $5\times5$ cross-validation. 
The best and second best mean scores among all methods are highlighted in \textbf{bold} and \underline{underline}, respectively.}
\label{tab:acc-deep}
\begin{adjustbox}{max width=\textwidth}
\renewcommand{\arraystretch}{1.05}
\begin{tabular}{lccccccccccc}
\toprule
Dataset & DNOF & NODE & NCART & GRANDE & DOFEN & TabNet & DANet & ProtoGate & TabM & TabICL & TabPFNv3 \\
\midrule
AP\_Endometrium\_Breast  & \makecell{\textbf{0.9862}\\[-0.6ex]{\scriptsize\textbf{$\pm$0.0130}}} & \makecell{0.9788\\[-0.6ex]{\scriptsize$\pm$0.0149}} & \makecell{0.9802\\[-0.6ex]{\scriptsize$\pm$0.0163}} & \makecell{0.9778\\[-0.6ex]{\scriptsize$\pm$0.0178}} & \makecell{0.9758\\[-0.6ex]{\scriptsize$\pm$0.0183}} & \makecell{0.7432\\[-0.6ex]{\scriptsize$\pm$0.0389}} & \makecell{0.9768\\[-0.6ex]{\scriptsize$\pm$0.0193}} & \makecell{0.9723\\[-0.6ex]{\scriptsize$\pm$0.0164}} & \makecell{0.9808\\[-0.6ex]{\scriptsize$\pm$0.0151}} & \makecell{0.9773\\[-0.6ex]{\scriptsize$\pm$0.0141}} & \makecell{$\underline{0.9847}$\\[-0.6ex]{\scriptsize$\underline{\pm0.0139}$}} \\
AP\_Endometrium\_Prostate  & \makecell{\textbf{1.0000}\\[-0.6ex]{\scriptsize\textbf{$\pm$0.0000}}} & \makecell{$\underline{0.9969}$\\[-0.6ex]{\scriptsize$\underline{\pm0.0106}$}} & \makecell{0.9846\\[-0.6ex]{\scriptsize$\pm$0.0294}} & \makecell{0.9800\\[-0.6ex]{\scriptsize$\pm$0.0225}} & \makecell{0.9831\\[-0.6ex]{\scriptsize$\pm$0.0195}} & \makecell{0.5846\\[-0.6ex]{\scriptsize$\pm$0.0831}} & \makecell{0.9754\\[-0.6ex]{\scriptsize$\pm$0.0366}} & \makecell{0.9477\\[-0.6ex]{\scriptsize$\pm$0.0565}} & \makecell{0.9938\\[-0.6ex]{\scriptsize$\pm$0.0144}} & \makecell{0.9862\\[-0.6ex]{\scriptsize$\pm$0.0188}} & \makecell{0.9938\\[-0.6ex]{\scriptsize$\pm$0.0144}} \\
\bottomrule
\end{tabular}
\end{adjustbox}
\end{table*}

\begin{table*}[htp]
\centering
\caption{MCC comparison with classic methods. 
Results are reported as mean$\pm$std over $5\times5$ cross-validation. 
The best and second best mean scores among all methods are highlighted in \textbf{bold} and \underline{underline}, respectively.}
\label{tab:mcc-classic}
\begin{adjustbox}{max width=\textwidth}
\renewcommand{\arraystretch}{1.05}
\begin{tabular}{lcccccccc}
\toprule
Dataset & DNOF & RandomForest & XGBoost & lightGBM & CatBoost & SPORF & PCA+lGBM & SVD+lGBM \\
\midrule
AP\_Endometrium\_Breast  & \makecell{\textbf{0.9450}\\[-0.6ex]{\scriptsize\textbf{$\pm$0.0537}}} & \makecell{0.8898\\[-0.6ex]{\scriptsize$\pm$0.0803}} & \makecell{0.8831\\[-0.6ex]{\scriptsize$\pm$0.0844}} & \makecell{$\underline{0.8949}$\\[-0.6ex]{\scriptsize$\underline{\pm0.0798}$}} & \makecell{0.8845\\[-0.6ex]{\scriptsize$\pm$0.0674}} & \makecell{0.8749\\[-0.6ex]{\scriptsize$\pm$0.0760}} & \makecell{0.8512\\[-0.6ex]{\scriptsize$\pm$0.1064}} & \makecell{0.8569\\[-0.6ex]{\scriptsize$\pm$0.1104}} \\
AP\_Endometrium\_Prostate  & \makecell{\textbf{1.0000}\\[-0.6ex]{\scriptsize\textbf{$\pm$0.0000}}} & \makecell{0.9703\\[-0.6ex]{\scriptsize$\pm$0.0371}} & \makecell{$\underline{0.9797}$\\[-0.6ex]{\scriptsize$\underline{\pm0.0442}$}} & \makecell{0.9408\\[-0.6ex]{\scriptsize$\pm$0.0774}} & \makecell{0.9703\\[-0.6ex]{\scriptsize$\pm$0.0371}} & \makecell{0.9703\\[-0.6ex]{\scriptsize$\pm$0.0371}} & \makecell{0.9734\\[-0.6ex]{\scriptsize$\pm$0.0469}} & \makecell{0.9764\\[-0.6ex]{\scriptsize$\pm$0.0461}} \\
AP\_Breast\_Omentum  & \makecell{$\underline{0.8924}$\\[-0.6ex]{\scriptsize$\underline{\pm0.0468}$}} & \makecell{0.8835\\[-0.6ex]{\scriptsize$\pm$0.0637}} & \makecell{\textbf{0.9070}\\[-0.6ex]{\scriptsize\textbf{$\pm$0.0478}}} & \makecell{0.8805\\[-0.6ex]{\scriptsize$\pm$0.0658}} & \makecell{0.8738\\[-0.6ex]{\scriptsize$\pm$0.0626}} & \makecell{0.8737\\[-0.6ex]{\scriptsize$\pm$0.0538}} & \makecell{0.7945\\[-0.6ex]{\scriptsize$\pm$0.0801}} & \makecell{0.7806\\[-0.6ex]{\scriptsize$\pm$0.0671}} \\
\bottomrule
\end{tabular}
\end{adjustbox}
\end{table*}

\begin{table*}[htp]
\centering
\caption{MCC comparison with deep tabular learning methods. 
Results are reported as mean$\pm$std over $5\times5$ cross-validation. 
The best and second best mean scores among all methods are highlighted in \textbf{bold} and \underline{underline}, respectively.}
\label{tab:mcc-deep}
\begin{adjustbox}{max width=\textwidth}
\renewcommand{\arraystretch}{1.05}
\begin{tabular}{lccccccccccc}
\toprule
Dataset & DNOF & NODE & NCART & GRANDE & DOFEN & TabNet & DANet & ProtoGate & TabM & TabICL & TabPFNv3 \\
\midrule
AP\_Endometrium\_Breast  & \makecell{\textbf{0.9450}\\[-0.6ex]{\scriptsize\textbf{$\pm$0.0537}}} & \makecell{0.9152\\[-0.6ex]{\scriptsize$\pm$0.0610}} & \makecell{0.9203\\[-0.6ex]{\scriptsize$\pm$0.0684}} & \makecell{0.9107\\[-0.6ex]{\scriptsize$\pm$0.0747}} & \makecell{0.9023\\[-0.6ex]{\scriptsize$\pm$0.0764}} & \makecell{0.0937\\[-0.6ex]{\scriptsize$\pm$0.1171}} & \makecell{0.9093\\[-0.6ex]{\scriptsize$\pm$0.0765}} & \makecell{0.8891\\[-0.6ex]{\scriptsize$\pm$0.0691}} & \makecell{0.9238\\[-0.6ex]{\scriptsize$\pm$0.0623}} & \makecell{0.9088\\[-0.6ex]{\scriptsize$\pm$0.0584}} & \makecell{$\underline{0.9399}$\\[-0.6ex]{\scriptsize$\underline{\pm0.0564}$}} \\
AP\_Endometrium\_Prostate  & \makecell{\textbf{1.0000}\\[-0.6ex]{\scriptsize\textbf{$\pm$0.0000}}} & \makecell{$\underline{0.9940}$\\[-0.6ex]{\scriptsize$\underline{\pm0.0207}$}} & \makecell{0.9709\\[-0.6ex]{\scriptsize$\pm$0.0547}} & \makecell{0.9616\\[-0.6ex]{\scriptsize$\pm$0.0430}} & \makecell{0.9672\\[-0.6ex]{\scriptsize$\pm$0.0377}} & \makecell{0.1925\\[-0.6ex]{\scriptsize$\pm$0.1662}} & \makecell{0.9530\\[-0.6ex]{\scriptsize$\pm$0.0684}} & \makecell{0.9028\\[-0.6ex]{\scriptsize$\pm$0.1008}} & \makecell{0.9881\\[-0.6ex]{\scriptsize$\pm$0.0278}} & \makecell{0.9732\\[-0.6ex]{\scriptsize$\pm$0.0364}} & \makecell{0.9881\\[-0.6ex]{\scriptsize$\pm$0.0278}} \\
\bottomrule
\end{tabular}
\end{adjustbox}
\end{table*}

\begin{table*}[htp]
\centering
\caption{Macro-Precision comparison with classic methods. 
Results are reported as mean$\pm$std over $5\times5$ cross-validation. 
The best and second best mean scores among all methods are highlighted in \textbf{bold} and \underline{underline}, respectively.}
\label{tab:prec-classic}
\begin{adjustbox}{max width=\textwidth}
\renewcommand{\arraystretch}{1.05}
\begin{tabular}{lcccccccc}
\toprule
Dataset & DNOF & RandomForest & XGBoost & lightGBM & CatBoost & SPORF & PCA+lGBM & SVD+lGBM \\
\midrule
AP\_Endometrium\_Breast  & \makecell{\textbf{0.9864}\\[-0.6ex]{\scriptsize\textbf{$\pm$0.0134}}} & \makecell{0.9731\\[-0.6ex]{\scriptsize$\pm$0.0255}} & \makecell{0.9590\\[-0.6ex]{\scriptsize$\pm$0.0377}} & \makecell{0.9667\\[-0.6ex]{\scriptsize$\pm$0.0321}} & \makecell{0.9711\\[-0.6ex]{\scriptsize$\pm$0.0239}} & \makecell{$\underline{0.9754}$\\[-0.6ex]{\scriptsize$\underline{\pm0.0199}$}} & \makecell{0.9593\\[-0.6ex]{\scriptsize$\pm$0.0295}} & \makecell{0.9645\\[-0.6ex]{\scriptsize$\pm$0.0290}} \\
AP\_Endometrium\_Prostate  & \makecell{\textbf{1.0000}\\[-0.6ex]{\scriptsize\textbf{$\pm$0.0000}}} & \makecell{0.9846\\[-0.6ex]{\scriptsize$\pm$0.0192}} & \makecell{$\underline{0.9897}$\\[-0.6ex]{\scriptsize$\underline{\pm0.0223}$}} & \makecell{0.9701\\[-0.6ex]{\scriptsize$\pm$0.0388}} & \makecell{0.9846\\[-0.6ex]{\scriptsize$\pm$0.0192}} & \makecell{0.9846\\[-0.6ex]{\scriptsize$\pm$0.0192}} & \makecell{0.9876\\[-0.6ex]{\scriptsize$\pm$0.0212}} & \makecell{0.9893\\[-0.6ex]{\scriptsize$\pm$0.0205}} \\
AP\_Breast\_Omentum  & \makecell{0.9616\\[-0.6ex]{\scriptsize$\pm$0.0214}} & \makecell{$\underline{0.9699}$\\[-0.6ex]{\scriptsize$\underline{\pm0.0220}$}} & \makecell{0.9675\\[-0.6ex]{\scriptsize$\pm$0.0234}} & \makecell{0.9551\\[-0.6ex]{\scriptsize$\pm$0.0320}} & \makecell{0.9695\\[-0.6ex]{\scriptsize$\pm$0.0208}} & \makecell{\textbf{0.9714}\\[-0.6ex]{\scriptsize\textbf{$\pm$0.0179}}} & \makecell{0.9466\\[-0.6ex]{\scriptsize$\pm$0.0286}} & \makecell{0.9442\\[-0.6ex]{\scriptsize$\pm$0.0273}} \\
\bottomrule
\end{tabular}
\end{adjustbox}
\end{table*}

\begin{table*}[htp]
\centering
\caption{Macro-Precision comparison with deep tabular learning methods. 
Results are reported as mean$\pm$std over $5\times5$ cross-validation. 
The best and second best mean scores among all methods are highlighted in \textbf{bold} and \underline{underline}, respectively.}
\label{tab:prec-deep}
\begin{adjustbox}{max width=\textwidth}
\renewcommand{\arraystretch}{1.05}
\begin{tabular}{lccccccccccc}
\toprule
Dataset & DNOF & NODE & NCART & GRANDE & DOFEN & TabNet & DANet & ProtoGate & TabM & TabICL & TabPFNv3 \\
\midrule
AP\_Endometrium\_Breast  & \makecell{\textbf{0.9864}\\[-0.6ex]{\scriptsize\textbf{$\pm$0.0134}}} & \makecell{0.9738\\[-0.6ex]{\scriptsize$\pm$0.0255}} & \makecell{0.9774\\[-0.6ex]{\scriptsize$\pm$0.0229}} & \makecell{0.9761\\[-0.6ex]{\scriptsize$\pm$0.0229}} & \makecell{$\underline{0.9785}$\\[-0.6ex]{\scriptsize$\underline{\pm0.0206}$}} & \makecell{0.5430\\[-0.6ex]{\scriptsize$\pm$0.0560}} & \makecell{0.9661\\[-0.6ex]{\scriptsize$\pm$0.0380}} & \makecell{0.9631\\[-0.6ex]{\scriptsize$\pm$0.0257}} & \makecell{0.9743\\[-0.6ex]{\scriptsize$\pm$0.0262}} & \makecell{0.9778\\[-0.6ex]{\scriptsize$\pm$0.0172}} & \makecell{0.9771\\[-0.6ex]{\scriptsize$\pm$0.0255}} \\
AP\_Endometrium\_Prostate  & \makecell{\textbf{1.0000}\\[-0.6ex]{\scriptsize\textbf{$\pm$0.0000}}} & \makecell{$\underline{0.9972}$\\[-0.6ex]{\scriptsize$\underline{\pm0.0096}$}} & \makecell{0.9865\\[-0.6ex]{\scriptsize$\pm$0.0248}} & \makecell{0.9808\\[-0.6ex]{\scriptsize$\pm$0.0212}} & \makecell{0.9840\\[-0.6ex]{\scriptsize$\pm$0.0185}} & \makecell{0.6016\\[-0.6ex]{\scriptsize$\pm$0.0873}} & \makecell{0.9782\\[-0.6ex]{\scriptsize$\pm$0.0299}} & \makecell{0.9581\\[-0.6ex]{\scriptsize$\pm$0.0404}} & \makecell{0.9941\\[-0.6ex]{\scriptsize$\pm$0.0139}} & \makecell{0.9866\\[-0.6ex]{\scriptsize$\pm$0.0183}} & \makecell{0.9938\\[-0.6ex]{\scriptsize$\pm$0.0144}} \\
\bottomrule
\end{tabular}
\end{adjustbox}
\end{table*}

\begin{table*}[htp]
\centering
\caption{Macro-Recall comparison with classic methods. 
Results are reported as mean$\pm$std over $5\times5$ cross-validation. 
The best and second best mean scores among all methods are highlighted in \textbf{bold} and \underline{underline}, respectively.}
\label{tab:rec-classic}
\begin{adjustbox}{max width=\textwidth}
\renewcommand{\arraystretch}{1.05}
\begin{tabular}{lcccccccc}
\toprule
Dataset & DNOF & RandomForest & XGBoost & lightGBM & CatBoost & SPORF & PCA+lGBM & SVD+lGBM \\
\midrule
AP\_Endometrium\_Breast  & \makecell{\textbf{0.9602}\\[-0.6ex]{\scriptsize\textbf{$\pm$0.0468}}} & \makecell{0.9202\\[-0.6ex]{\scriptsize$\pm$0.0616}} & \makecell{0.9260\\[-0.6ex]{\scriptsize$\pm$0.0554}} & \makecell{$\underline{0.9303}$\\[-0.6ex]{\scriptsize$\underline{\pm0.0565}$}} & \makecell{0.9167\\[-0.6ex]{\scriptsize$\pm$0.0535}} & \makecell{0.9044\\[-0.6ex]{\scriptsize$\pm$0.0606}} & \makecell{0.8986\\[-0.6ex]{\scriptsize$\pm$0.0820}} & \makecell{0.8994\\[-0.6ex]{\scriptsize$\pm$0.0835}} \\
AP\_Endometrium\_Prostate  & \makecell{\textbf{1.0000}\\[-0.6ex]{\scriptsize\textbf{$\pm$0.0000}}} & \makecell{0.9857\\[-0.6ex]{\scriptsize$\pm$0.0179}} & \makecell{$\underline{0.9900}$\\[-0.6ex]{\scriptsize$\underline{\pm0.0219}$}} & \makecell{0.9707\\[-0.6ex]{\scriptsize$\pm$0.0385}} & \makecell{0.9857\\[-0.6ex]{\scriptsize$\pm$0.0179}} & \makecell{0.9857\\[-0.6ex]{\scriptsize$\pm$0.0179}} & \makecell{0.9858\\[-0.6ex]{\scriptsize$\pm$0.0258}} & \makecell{0.9872\\[-0.6ex]{\scriptsize$\pm$0.0256}} \\
AP\_Breast\_Omentum  & \makecell{$\underline{0.9331}$\\[-0.6ex]{\scriptsize$\underline{\pm0.0457}$}} & \makecell{0.9163\\[-0.6ex]{\scriptsize$\pm$0.0476}} & \makecell{\textbf{0.9408}\\[-0.6ex]{\scriptsize\textbf{$\pm$0.0358}}} & \makecell{0.9268\\[-0.6ex]{\scriptsize$\pm$0.0437}} & \makecell{0.9077\\[-0.6ex]{\scriptsize$\pm$0.0473}} & \makecell{0.9056\\[-0.6ex]{\scriptsize$\pm$0.0403}} & \makecell{0.8554\\[-0.6ex]{\scriptsize$\pm$0.0578}} & \makecell{0.8447\\[-0.6ex]{\scriptsize$\pm$0.0484}} \\
\bottomrule
\end{tabular}
\end{adjustbox}
\end{table*}

\begin{table*}[htp]
\centering
\caption{Macro-Recall comparison with deep tabular learning methods. 
Results are reported as mean$\pm$std over $5\times5$ cross-validation. 
The best and second best mean scores among all methods are highlighted in \textbf{bold} and \underline{underline}, respectively.}
\label{tab:rec-deep}
\begin{adjustbox}{max width=\textwidth}
\renewcommand{\arraystretch}{1.05}
\begin{tabular}{lccccccccccc}
\toprule
Dataset & DNOF & NODE & NCART & GRANDE & DOFEN & TabNet & DANet & ProtoGate & TabM & TabICL & TabPFNv3 \\
\midrule
AP\_Endometrium\_Breast  & \makecell{$\underline{0.9602}$\\[-0.6ex]{\scriptsize$\underline{\pm0.0468}$}} & \makecell{0.9427\\[-0.6ex]{\scriptsize$\pm$0.0431}} & \makecell{0.9447\\[-0.6ex]{\scriptsize$\pm$0.0508}} & \makecell{0.9376\\[-0.6ex]{\scriptsize$\pm$0.0614}} & \makecell{0.9274\\[-0.6ex]{\scriptsize$\pm$0.0622}} & \makecell{0.5515\\[-0.6ex]{\scriptsize$\pm$0.0628}} & \makecell{0.9453\\[-0.6ex]{\scriptsize$\pm$0.0534}} & \makecell{0.9282\\[-0.6ex]{\scriptsize$\pm$0.0530}} & \makecell{0.9508\\[-0.6ex]{\scriptsize$\pm$0.0450}} & \makecell{0.9336\\[-0.6ex]{\scriptsize$\pm$0.0507}} & \makecell{\textbf{0.9637}\\[-0.6ex]{\scriptsize\textbf{$\pm$0.0399}}} \\
AP\_Endometrium\_Prostate  & \makecell{\textbf{1.0000}\\[-0.6ex]{\scriptsize\textbf{$\pm$0.0000}}} & \makecell{$\underline{0.9968}$\\[-0.6ex]{\scriptsize$\underline{\pm0.0111}$}} & \makecell{0.9844\\[-0.6ex]{\scriptsize$\pm$0.0299}} & \makecell{0.9808\\[-0.6ex]{\scriptsize$\pm$0.0219}} & \makecell{0.9832\\[-0.6ex]{\scriptsize$\pm$0.0194}} & \makecell{0.5916\\[-0.6ex]{\scriptsize$\pm$0.0799}} & \makecell{0.9749\\[-0.6ex]{\scriptsize$\pm$0.0386}} & \makecell{0.9452\\[-0.6ex]{\scriptsize$\pm$0.0597}} & \makecell{0.9940\\[-0.6ex]{\scriptsize$\pm$0.0140}} & \makecell{0.9867\\[-0.6ex]{\scriptsize$\pm$0.0182}} & \makecell{0.9943\\[-0.6ex]{\scriptsize$\pm$0.0134}} \\
\bottomrule
\end{tabular}
\end{adjustbox}
\end{table*}

\section{Ablation Study Variants and Results}
\label{app:ablation-variants}

We design 8 ablation variants to systematically evaluate the contribution of each component in the DNOF architecture:

\begin{itemize}
  \item \textbf{DNOF-Full} serves as the baseline model, incorporating all proposed components. 
  \item \textbf{DNOF-NoGlobal} variant specifically tests the necessity of the global context network by replacing it with an identity mapping, while preserving tree-specific feature selection.
  \item \textbf{DNOF-NoPersonal} variant investigates the value of tree-specific selector by forcing all trees to use identical feature masks.
  \item \textbf{DNOF-SharedMask} variant further explores the importance of independent selectors by having all trees share a single selector. The difference from DNOF-NoPersonal is that this variant has only one selector.
  \item \textbf{DNOF-RandomMask} variant replaces the learned selectors with fixed random binary masks of the same density, sampled independently per tree before training and kept unchanged throughout. This isolates the effect of learned gating from that of arbitrary subspace diversity.
  \item \textbf{DNOF-Independent} variant evaluates the efficiency of parameter sharing in the decision network by assigning independent parameters to each tree.
  \item \textbf{DNOF-Average} variant assesses the contribution of adaptive ensemble weighting by replacing it with simple averaging.
  \item \textbf{DNOF-SingleTree} variant examines the fundamental advantage of forest ensemble over single tree models.
\end{itemize}

\begin{table*}[htp]
  \centering
  \caption{Design of ablation study variants. (\textit{G = Global, P = Personal, S = Shared, W = Weighted, A = Average. Checkmarks (\checkmark) indicate the presence of a component, while crosses (\texttimes) indicate its absence.})}
  \label{tab:ablation-variants}
  \begin{adjustbox}{max width=\textwidth}
  \begin{tabular}{@{}lccccccc@{}}
    \toprule
    Variant & Feature Selection & Global & Personal & Parameters & Ensemble & Trees & Scientific Question \\
    \midrule
    DNOF-Full & G+P & \checkmark & \checkmark & Shared & W & Multiple & Baseline model \\
    DNOF-NoGlobal &  P & \texttimes & \checkmark & Shared & W & Multiple & Global context necessity \\
    DNOF-NoPersonal & G+S & \checkmark & \texttimes & Shared & W & Multiple & Tree-specific selection value \\
    DNOF-SharedMask & G+S & \checkmark & \texttimes & Shared & W & Multiple & Independent gating necessity \\
    DNOF-RandomMask & Fixed random & \texttimes & \texttimes & Shared & W & Multiple & Learned vs. random gating \\
    DNOF-Independent & G+P & \checkmark & \checkmark & Independent & W & Multiple & Parameter sharing efficiency \\
    DNOF-Average & G+P & \checkmark & \checkmark & Shared & A & Multiple & Adaptive weights contribution \\
    DNOF-SingleTree & None & \texttimes & \texttimes & 1 tree & \texttimes & 1 & Forest ensemble advantage \\
    \bottomrule
  \end{tabular}
  \end{adjustbox}
\end{table*}

The differences among all variants are shown in~\cref{tab:ablation-variants}, and all variants are trained under the same experimental configuration as DNOF-Full.
The degraded results of DNOF-NoGlobal and DNOF-NoPersonal indicate that both global feature context and tree-specific selection contribute to model performance.
DNOF-RandomMask replaces the learned selectors with fixed random masks of the same density, and falls clearly behind DNOF-Full while still outperforming the variants without tree-specific personalization.
This shows that the benefit of DNOF comes from learned per-tree gating rather than arbitrary subspace diversity alone.
DNOF-SharedMask forces all trees to share a single gating network and performs the worst among all variants, highlighting the critical importance of equipping each tree with an independent feature selection mechanism.
DNOF-Independent underperforms the full model, verifying the benefit of parameter sharing, while DNOF-Average shows that adaptive ensemble weighting provides modest improvements over simple averaging.
The poor performance of DNOF-SingleTree validates the advantage of constructing an ensemble forest, demonstrating that diversity through ensemble learning enhances model robustness.

\begin{table*}[htp]
\centering
\caption{Performance comparison (F1-Macro, mean$\pm$std over the $5\times5$ cross-validation) of ablation variants across all datasets. 
The best and second best mean scores in each row are highlighted.}
\label{tab:ablation-results}
\begin{adjustbox}{max width=\textwidth}
\renewcommand{\arraystretch}{1.05}
\begin{tabular}{@{}lcccccccc@{}}
\toprule
Dataset & \shortstack{DNOF-\\ Full} & \shortstack{DNOF-\\ NoGlobal} & \shortstack{DNOF-\\ NoPersonal} & \shortstack{DNOF-\\ SharedMask} & \shortstack{DNOF-\\ RandomMask} & \shortstack{DNOF-\\ Independent} & \shortstack{DNOF-\\ Average} & \shortstack{DNOF-\\ SingleTree} \\
\midrule
AP\_Endometrium\_Breast & \makecell{$\underline{0.9710}$\\[-0.6ex]{\scriptsize$\underline{\pm0.0291}$}} & \makecell{\textbf{0.9732}\\[-0.6ex]{\scriptsize\textbf{$\pm$0.0280}}} & \makecell{0.9685\\[-0.6ex]{\scriptsize$\pm$0.0263}} & \makecell{0.9692\\[-0.6ex]{\scriptsize$\pm$0.0285}} & \makecell{0.9690\\[-0.6ex]{\scriptsize$\pm$0.0305}} & \makecell{0.9697\\[-0.6ex]{\scriptsize$\pm$0.0245}} & \makecell{0.9690\\[-0.6ex]{\scriptsize$\pm$0.0278}} & \makecell{0.9702\\[-0.6ex]{\scriptsize$\pm$0.0261}} \\
AP\_Endometrium\_Prostate & \makecell{\textbf{1.0000}\\[-0.6ex]{\scriptsize\textbf{$\pm$0.0000}}} & \makecell{\textbf{1.0000}\\[-0.6ex]{\scriptsize\textbf{$\pm$0.0000}}} & \makecell{\textbf{1.0000}\\[-0.6ex]{\scriptsize\textbf{$\pm$0.0000}}} & \makecell{$\underline{0.9984}$\\[-0.6ex]{\scriptsize$\underline{\pm0.0078}$}} & \makecell{\textbf{1.0000}\\[-0.6ex]{\scriptsize\textbf{$\pm$0.0000}}} & \makecell{0.9907\\[-0.6ex]{\scriptsize$\pm$0.0169}} & \makecell{\textbf{1.0000}\\[-0.6ex]{\scriptsize\textbf{$\pm$0.0000}}} & \makecell{\textbf{1.0000}\\[-0.6ex]{\scriptsize\textbf{$\pm$0.0000}}} \\
AP\_Breast\_Omentum & \makecell{0.9437\\[-0.6ex]{\scriptsize$\pm$0.0257}} & \makecell{0.9430\\[-0.6ex]{\scriptsize$\pm$0.0242}} & \makecell{0.9439\\[-0.6ex]{\scriptsize$\pm$0.0257}} & \makecell{\textbf{0.9473}\\[-0.6ex]{\scriptsize\textbf{$\pm$0.0279}}} & \makecell{0.9416\\[-0.6ex]{\scriptsize$\pm$0.0293}} & \makecell{0.9424\\[-0.6ex]{\scriptsize$\pm$0.0251}} & \makecell{$\underline{0.9460}$\\[-0.6ex]{\scriptsize$\underline{\pm0.0274}$}} & \makecell{0.9424\\[-0.6ex]{\scriptsize$\pm$0.0264}} \\
AP\_Colon\_Omentum & \makecell{0.9042\\[-0.6ex]{\scriptsize$\pm$0.0240}} & \makecell{0.9052\\[-0.6ex]{\scriptsize$\pm$0.0214}} & \makecell{$\underline{0.9053}$\\[-0.6ex]{\scriptsize$\underline{\pm0.0215}$}} & \makecell{0.9030\\[-0.6ex]{\scriptsize$\pm$0.0242}} & \makecell{0.9005\\[-0.6ex]{\scriptsize$\pm$0.0233}} & \makecell{0.9018\\[-0.6ex]{\scriptsize$\pm$0.0172}} & \makecell{\textbf{0.9072}\\[-0.6ex]{\scriptsize\textbf{$\pm$0.0259}}} & \makecell{0.9041\\[-0.6ex]{\scriptsize$\pm$0.0203}} \\
AP\_Omentum\_Kidney & \makecell{0.9761\\[-0.6ex]{\scriptsize$\pm$0.0216}} & \makecell{0.9729\\[-0.6ex]{\scriptsize$\pm$0.0215}} & \makecell{0.9753\\[-0.6ex]{\scriptsize$\pm$0.0211}} & \makecell{0.9760\\[-0.6ex]{\scriptsize$\pm$0.0173}} & \makecell{\textbf{0.9792}\\[-0.6ex]{\scriptsize\textbf{$\pm$0.0205}}} & \makecell{0.9708\\[-0.6ex]{\scriptsize$\pm$0.0160}} & \makecell{$\underline{0.9769}$\\[-0.6ex]{\scriptsize$\underline{\pm0.0221}$}} & \makecell{$\underline{0.9769}$\\[-0.6ex]{\scriptsize$\underline{\pm0.0221}$}} \\
AP\_Prostate\_Kidney & \makecell{0.9914\\[-0.6ex]{\scriptsize$\pm$0.0117}} & \makecell{0.9924\\[-0.6ex]{\scriptsize$\pm$0.0114}} & \makecell{0.9924\\[-0.6ex]{\scriptsize$\pm$0.0114}} & \makecell{0.9895\\[-0.6ex]{\scriptsize$\pm$0.0121}} & \makecell{\textbf{0.9953}\\[-0.6ex]{\scriptsize\textbf{$\pm$0.0104}}} & \makecell{0.9908\\[-0.6ex]{\scriptsize$\pm$0.0132}} & \makecell{$\underline{0.9934}$\\[-0.6ex]{\scriptsize$\underline{\pm0.0109}$}} & \makecell{$\underline{0.9934}$\\[-0.6ex]{\scriptsize$\underline{\pm0.0109}$}} \\
AP\_Uterus\_Kidney & \makecell{$\underline{0.9765}$\\[-0.6ex]{\scriptsize$\underline{\pm0.0201}$}} & \makecell{$\underline{0.9765}$\\[-0.6ex]{\scriptsize$\underline{\pm0.0201}$}} & \makecell{$\underline{0.9765}$\\[-0.6ex]{\scriptsize$\underline{\pm0.0201}$}} & \makecell{$\underline{0.9765}$\\[-0.6ex]{\scriptsize$\underline{\pm0.0201}$}} & \makecell{$\underline{0.9765}$\\[-0.6ex]{\scriptsize$\underline{\pm0.0220}$}} & \makecell{\textbf{0.9800}\\[-0.6ex]{\scriptsize\textbf{$\pm$0.0179}}} & \makecell{$\underline{0.9765}$\\[-0.6ex]{\scriptsize$\underline{\pm0.0201}$}} & \makecell{$\underline{0.9765}$\\[-0.6ex]{\scriptsize$\underline{\pm0.0201}$}} \\
AP\_Omentum\_Uterus & \makecell{0.9193\\[-0.6ex]{\scriptsize$\pm$0.0195}} & \makecell{$\underline{0.9194}$\\[-0.6ex]{\scriptsize$\underline{\pm0.0211}$}} & \makecell{0.9173\\[-0.6ex]{\scriptsize$\pm$0.0218}} & \makecell{0.9107\\[-0.6ex]{\scriptsize$\pm$0.0263}} & \makecell{\textbf{0.9210}\\[-0.6ex]{\scriptsize\textbf{$\pm$0.0256}}} & \makecell{0.9181\\[-0.6ex]{\scriptsize$\pm$0.0247}} & \makecell{0.9183\\[-0.6ex]{\scriptsize$\pm$0.0200}} & \makecell{0.9163\\[-0.6ex]{\scriptsize$\pm$0.0208}} \\
AP\_Endometrium\_Lung & \makecell{\textbf{0.9572}\\[-0.6ex]{\scriptsize\textbf{$\pm$0.0501}}} & \makecell{0.9515\\[-0.6ex]{\scriptsize$\pm$0.0594}} & \makecell{0.9543\\[-0.6ex]{\scriptsize$\pm$0.0561}} & \makecell{0.9546\\[-0.6ex]{\scriptsize$\pm$0.0655}} & \makecell{0.9490\\[-0.6ex]{\scriptsize$\pm$0.0657}} & \makecell{0.9488\\[-0.6ex]{\scriptsize$\pm$0.0672}} & \makecell{$\underline{0.9569}$\\[-0.6ex]{\scriptsize$\underline{\pm0.0539}$}} & \makecell{0.9561\\[-0.6ex]{\scriptsize$\pm$0.0494}} \\
AP\_Ovary\_Kidney & \makecell{0.9764\\[-0.6ex]{\scriptsize$\pm$0.0189}} & \makecell{0.9760\\[-0.6ex]{\scriptsize$\pm$0.0198}} & \makecell{$\underline{0.9773}$\\[-0.6ex]{\scriptsize$\underline{\pm0.0179}$}} & \makecell{0.9742\\[-0.6ex]{\scriptsize$\pm$0.0208}} & \makecell{\textbf{0.9777}\\[-0.6ex]{\scriptsize\textbf{$\pm$0.0194}}} & \makecell{0.9764\\[-0.6ex]{\scriptsize$\pm$0.0197}} & \makecell{0.9769\\[-0.6ex]{\scriptsize$\pm$0.0188}} & \makecell{0.9764\\[-0.6ex]{\scriptsize$\pm$0.0181}} \\
AP\_Endometrium\_Ovary & \makecell{0.9049\\[-0.6ex]{\scriptsize$\pm$0.0435}} & \makecell{0.9066\\[-0.6ex]{\scriptsize$\pm$0.0465}} & \makecell{0.9047\\[-0.6ex]{\scriptsize$\pm$0.0441}} & \makecell{0.8870\\[-0.6ex]{\scriptsize$\pm$0.0450}} & \makecell{0.9028\\[-0.6ex]{\scriptsize$\pm$0.0494}} & \makecell{0.9046\\[-0.6ex]{\scriptsize$\pm$0.0480}} & \makecell{$\underline{0.9073}$\\[-0.6ex]{\scriptsize$\underline{\pm0.0437}$}} & \makecell{\textbf{0.9074}\\[-0.6ex]{\scriptsize\textbf{$\pm$0.0418}}} \\
BASEHOCK & \makecell{0.9659\\[-0.6ex]{\scriptsize$\pm$0.0077}} & \makecell{0.9662\\[-0.6ex]{\scriptsize$\pm$0.0079}} & \makecell{0.9649\\[-0.6ex]{\scriptsize$\pm$0.0105}} & \makecell{0.9643\\[-0.6ex]{\scriptsize$\pm$0.0070}} & \makecell{0.9659\\[-0.6ex]{\scriptsize$\pm$0.0109}} & \makecell{$\underline{0.9689}$\\[-0.6ex]{\scriptsize$\underline{\pm0.0087}$}} & \makecell{0.9676\\[-0.6ex]{\scriptsize$\pm$0.0082}} & \makecell{\textbf{0.9701}\\[-0.6ex]{\scriptsize\textbf{$\pm$0.0083}}} \\
ALLAML & \makecell{\textbf{0.9836}\\[-0.6ex]{\scriptsize\textbf{$\pm$0.0334}}} & \makecell{\textbf{0.9836}\\[-0.6ex]{\scriptsize\textbf{$\pm$0.0334}}} & \makecell{$\underline{0.9768}$\\[-0.6ex]{\scriptsize$\underline{\pm0.0452}$}} & \makecell{0.9512\\[-0.6ex]{\scriptsize$\pm$0.0784}} & \makecell{\textbf{0.9836}\\[-0.6ex]{\scriptsize\textbf{$\pm$0.0334}}} & \makecell{0.9501\\[-0.6ex]{\scriptsize$\pm$0.0887}} & \makecell{$\underline{0.9768}$\\[-0.6ex]{\scriptsize$\underline{\pm0.0452}$}} & \makecell{\textbf{0.9836}\\[-0.6ex]{\scriptsize\textbf{$\pm$0.0334}}} \\
GLIOMA & \makecell{\textbf{0.7663}\\[-0.6ex]{\scriptsize\textbf{$\pm$0.1168}}} & \makecell{0.6840\\[-0.6ex]{\scriptsize$\pm$0.1606}} & \makecell{0.6592\\[-0.6ex]{\scriptsize$\pm$0.1577}} & \makecell{$\underline{0.7229}$\\[-0.6ex]{\scriptsize$\underline{\pm0.1542}$}} & \makecell{0.6672\\[-0.6ex]{\scriptsize$\pm$0.1701}} & \makecell{0.7153\\[-0.6ex]{\scriptsize$\pm$0.1516}} & \makecell{0.6745\\[-0.6ex]{\scriptsize$\pm$0.1676}} & \makecell{0.6767\\[-0.6ex]{\scriptsize$\pm$0.1614}} \\
lung & \makecell{\textbf{0.9195}\\[-0.6ex]{\scriptsize\textbf{$\pm$0.0724}}} & \makecell{$\underline{0.9116}$\\[-0.6ex]{\scriptsize$\underline{\pm0.1092}$}} & \makecell{0.9011\\[-0.6ex]{\scriptsize$\pm$0.0981}} & \makecell{0.9085\\[-0.6ex]{\scriptsize$\pm$0.0988}} & \makecell{0.8490\\[-0.6ex]{\scriptsize$\pm$0.1613}} & \makecell{0.8474\\[-0.6ex]{\scriptsize$\pm$0.1271}} & \makecell{0.9061\\[-0.6ex]{\scriptsize$\pm$0.1058}} & \makecell{0.8944\\[-0.6ex]{\scriptsize$\pm$0.1118}} \\
TOX-171 & \makecell{0.9470\\[-0.6ex]{\scriptsize$\pm$0.0310}} & \makecell{$\underline{0.9499}$\\[-0.6ex]{\scriptsize$\underline{\pm0.0339}$}} & \makecell{0.9475\\[-0.6ex]{\scriptsize$\pm$0.0372}} & \makecell{0.8417\\[-0.6ex]{\scriptsize$\pm$0.0572}} & \makecell{0.9440\\[-0.6ex]{\scriptsize$\pm$0.0548}} & \makecell{0.9070\\[-0.6ex]{\scriptsize$\pm$0.0346}} & \makecell{\textbf{0.9533}\\[-0.6ex]{\scriptsize\textbf{$\pm$0.0257}}} & \makecell{0.9481\\[-0.6ex]{\scriptsize$\pm$0.0384}} \\
warpPIE10P & \makecell{$\underline{0.9990}$\\[-0.6ex]{\scriptsize$\underline{\pm0.0051}$}} & \makecell{\textbf{1.0000}\\[-0.6ex]{\scriptsize\textbf{$\pm$0.0000}}} & \makecell{\textbf{1.0000}\\[-0.6ex]{\scriptsize\textbf{$\pm$0.0000}}} & \makecell{$\underline{0.9990}$\\[-0.6ex]{\scriptsize$\underline{\pm0.0051}$}} & \makecell{\textbf{1.0000}\\[-0.6ex]{\scriptsize\textbf{$\pm$0.0000}}} & \makecell{\textbf{1.0000}\\[-0.6ex]{\scriptsize\textbf{$\pm$0.0000}}} & \makecell{\textbf{1.0000}\\[-0.6ex]{\scriptsize\textbf{$\pm$0.0000}}} & \makecell{\textbf{1.0000}\\[-0.6ex]{\scriptsize\textbf{$\pm$0.0000}}} \\
RELATHE & \makecell{0.9079\\[-0.6ex]{\scriptsize$\pm$0.0174}} & \makecell{0.9049\\[-0.6ex]{\scriptsize$\pm$0.0194}} & \makecell{0.9077\\[-0.6ex]{\scriptsize$\pm$0.0154}} & \makecell{0.9020\\[-0.6ex]{\scriptsize$\pm$0.0193}} & \makecell{0.9085\\[-0.6ex]{\scriptsize$\pm$0.0211}} & \makecell{0.9085\\[-0.6ex]{\scriptsize$\pm$0.0203}} & \makecell{$\underline{0.9094}$\\[-0.6ex]{\scriptsize$\underline{\pm0.0167}$}} & \makecell{\textbf{0.9127}\\[-0.6ex]{\scriptsize\textbf{$\pm$0.0118}}} \\
colon & \makecell{\textbf{0.8530}\\[-0.6ex]{\scriptsize\textbf{$\pm$0.0621}}} & \makecell{$\underline{0.8513}$\\[-0.6ex]{\scriptsize$\underline{\pm0.0594}$}} & \makecell{0.8417\\[-0.6ex]{\scriptsize$\pm$0.0634}} & \makecell{0.8095\\[-0.6ex]{\scriptsize$\pm$0.0781}} & \makecell{0.8451\\[-0.6ex]{\scriptsize$\pm$0.0718}} & \makecell{0.8340\\[-0.6ex]{\scriptsize$\pm$0.0666}} & \makecell{0.8229\\[-0.6ex]{\scriptsize$\pm$0.0692}} & \makecell{0.8383\\[-0.6ex]{\scriptsize$\pm$0.0659}} \\
warpAR10P & \makecell{0.9422\\[-0.6ex]{\scriptsize$\pm$0.0771}} & \makecell{0.9241\\[-0.6ex]{\scriptsize$\pm$0.1245}} & \makecell{0.9416\\[-0.6ex]{\scriptsize$\pm$0.0744}} & \makecell{0.8501\\[-0.6ex]{\scriptsize$\pm$0.0973}} & \makecell{$\underline{0.9462}$\\[-0.6ex]{\scriptsize$\underline{\pm0.0724}$}} & \makecell{0.8096\\[-0.6ex]{\scriptsize$\pm$0.1332}} & \makecell{\textbf{0.9463}\\[-0.6ex]{\scriptsize\textbf{$\pm$0.0664}}} & \makecell{0.8398\\[-0.6ex]{\scriptsize$\pm$0.1564}} \\
cnae-9 & \makecell{\textbf{0.9540}\\[-0.6ex]{\scriptsize\textbf{$\pm$0.0153}}} & \makecell{0.9378\\[-0.6ex]{\scriptsize$\pm$0.0222}} & \makecell{0.9180\\[-0.6ex]{\scriptsize$\pm$0.0237}} & \makecell{0.9182\\[-0.6ex]{\scriptsize$\pm$0.0231}} & \makecell{0.9334\\[-0.6ex]{\scriptsize$\pm$0.0238}} & \makecell{$\underline{0.9433}$\\[-0.6ex]{\scriptsize$\underline{\pm0.0203}$}} & \makecell{0.9426\\[-0.6ex]{\scriptsize$\pm$0.0206}} & \makecell{0.9424\\[-0.6ex]{\scriptsize$\pm$0.0200}} \\
CLL-SUB-111 & \makecell{0.7993\\[-0.6ex]{\scriptsize$\pm$0.0863}} & \makecell{0.7921\\[-0.6ex]{\scriptsize$\pm$0.0899}} & \makecell{$\underline{0.8072}$\\[-0.6ex]{\scriptsize$\underline{\pm0.0708}$}} & \makecell{0.7807\\[-0.6ex]{\scriptsize$\pm$0.1039}} & \makecell{0.7961\\[-0.6ex]{\scriptsize$\pm$0.0838}} & \makecell{0.7737\\[-0.6ex]{\scriptsize$\pm$0.0706}} & \makecell{0.7971\\[-0.6ex]{\scriptsize$\pm$0.0924}} & \makecell{\textbf{0.8074}\\[-0.6ex]{\scriptsize\textbf{$\pm$0.0736}}} \\
GLI-85 & \makecell{\textbf{0.8691}\\[-0.6ex]{\scriptsize\textbf{$\pm$0.0746}}} & \makecell{$\underline{0.8675}$\\[-0.6ex]{\scriptsize$\underline{\pm0.0726}$}} & \makecell{0.8578\\[-0.6ex]{\scriptsize$\pm$0.0754}} & \makecell{0.8033\\[-0.6ex]{\scriptsize$\pm$0.1091}} & \makecell{0.8500\\[-0.6ex]{\scriptsize$\pm$0.0833}} & \makecell{0.8225\\[-0.6ex]{\scriptsize$\pm$0.1077}} & \makecell{0.8525\\[-0.6ex]{\scriptsize$\pm$0.0730}} & \makecell{0.8280\\[-0.6ex]{\scriptsize$\pm$0.0986}} \\
SMK-CAN-187 & \makecell{\textbf{0.7025}\\[-0.6ex]{\scriptsize\textbf{$\pm$0.0632}}} & \makecell{0.6803\\[-0.6ex]{\scriptsize$\pm$0.0883}} & \makecell{0.6887\\[-0.6ex]{\scriptsize$\pm$0.0859}} & \makecell{$\underline{0.6968}$\\[-0.6ex]{\scriptsize$\underline{\pm0.0957}$}} & \makecell{0.6788\\[-0.6ex]{\scriptsize$\pm$0.1021}} & \makecell{0.6952\\[-0.6ex]{\scriptsize$\pm$0.0714}} & \makecell{0.6705\\[-0.6ex]{\scriptsize$\pm$0.0931}} & \makecell{0.6747\\[-0.6ex]{\scriptsize$\pm$0.0635}} \\
arcene & \makecell{0.8440\\[-0.6ex]{\scriptsize$\pm$0.0523}} & \makecell{0.8427\\[-0.6ex]{\scriptsize$\pm$0.0519}} & \makecell{0.8365\\[-0.6ex]{\scriptsize$\pm$0.0527}} & \makecell{0.8309\\[-0.6ex]{\scriptsize$\pm$0.0616}} & \makecell{\textbf{0.8461}\\[-0.6ex]{\scriptsize\textbf{$\pm$0.0530}}} & \makecell{$\underline{0.8449}$\\[-0.6ex]{\scriptsize$\underline{\pm0.0666}$}} & \makecell{0.8397\\[-0.6ex]{\scriptsize$\pm$0.0525}} & \makecell{0.8414\\[-0.6ex]{\scriptsize$\pm$0.0504}} \\
Dexter & \makecell{0.9350\\[-0.6ex]{\scriptsize$\pm$0.0231}} & \makecell{0.9373\\[-0.6ex]{\scriptsize$\pm$0.0209}} & \makecell{0.9219\\[-0.6ex]{\scriptsize$\pm$0.0233}} & \makecell{0.9279\\[-0.6ex]{\scriptsize$\pm$0.0197}} & \makecell{\textbf{0.9399}\\[-0.6ex]{\scriptsize\textbf{$\pm$0.0341}}} & \makecell{0.9322\\[-0.6ex]{\scriptsize$\pm$0.0227}} & \makecell{$\underline{0.9376}$\\[-0.6ex]{\scriptsize$\underline{\pm0.0236}$}} & \makecell{0.9349\\[-0.6ex]{\scriptsize$\pm$0.0280}} \\
tumors\_C & \makecell{0.5611\\[-0.6ex]{\scriptsize$\pm$0.1718}} & \makecell{0.4626\\[-0.6ex]{\scriptsize$\pm$0.1407}} & \makecell{0.4753\\[-0.6ex]{\scriptsize$\pm$0.1598}} & \makecell{0.4736\\[-0.6ex]{\scriptsize$\pm$0.1323}} & \makecell{\textbf{0.5762}\\[-0.6ex]{\scriptsize\textbf{$\pm$0.0997}}} & \makecell{0.4899\\[-0.6ex]{\scriptsize$\pm$0.1660}} & \makecell{0.5119\\[-0.6ex]{\scriptsize$\pm$0.1458}} & \makecell{$\underline{0.5688}$\\[-0.6ex]{\scriptsize$\underline{\pm0.1619}$}} \\
OVA\_Breast & \makecell{$\underline{0.9615}$\\[-0.6ex]{\scriptsize$\underline{\pm0.0048}$}} & \makecell{\textbf{0.9620}\\[-0.6ex]{\scriptsize\textbf{$\pm$0.0052}}} & \makecell{0.9611\\[-0.6ex]{\scriptsize$\pm$0.0054}} & \makecell{0.9612\\[-0.6ex]{\scriptsize$\pm$0.0055}} & \makecell{0.9598\\[-0.6ex]{\scriptsize$\pm$0.0043}} & \makecell{0.9592\\[-0.6ex]{\scriptsize$\pm$0.0057}} & \makecell{$\underline{0.9615}$\\[-0.6ex]{\scriptsize$\underline{\pm0.0054}$}} & \makecell{0.9611\\[-0.6ex]{\scriptsize$\pm$0.0053}} \\
OVA\_Uterus & \makecell{0.7948\\[-0.6ex]{\scriptsize$\pm$0.0458}} & \makecell{0.8024\\[-0.6ex]{\scriptsize$\pm$0.0529}} & \makecell{0.7963\\[-0.6ex]{\scriptsize$\pm$0.0430}} & \makecell{0.7938\\[-0.6ex]{\scriptsize$\pm$0.0423}} & \makecell{0.7904\\[-0.6ex]{\scriptsize$\pm$0.0303}} & \makecell{$\underline{0.8083}$\\[-0.6ex]{\scriptsize$\underline{\pm0.0447}$}} & \makecell{0.7911\\[-0.6ex]{\scriptsize$\pm$0.0437}} & \makecell{\textbf{0.8143}\\[-0.6ex]{\scriptsize\textbf{$\pm$0.0463}}} \\
OVA\_Lung & \makecell{0.8025\\[-0.6ex]{\scriptsize$\pm$0.0463}} & \makecell{0.7986\\[-0.6ex]{\scriptsize$\pm$0.0422}} & \makecell{0.7877\\[-0.6ex]{\scriptsize$\pm$0.0483}} & \makecell{0.8010\\[-0.6ex]{\scriptsize$\pm$0.0494}} & \makecell{$\underline{0.8041}$\\[-0.6ex]{\scriptsize$\underline{\pm0.0470}$}} & \makecell{\textbf{0.8076}\\[-0.6ex]{\scriptsize\textbf{$\pm$0.0451}}} & \makecell{0.7904\\[-0.6ex]{\scriptsize$\pm$0.0493}} & \makecell{0.7918\\[-0.6ex]{\scriptsize$\pm$0.0595}} \\
OVA\_Endometrium & \makecell{0.6981\\[-0.6ex]{\scriptsize$\pm$0.0927}} & \makecell{0.6648\\[-0.6ex]{\scriptsize$\pm$0.0970}} & \makecell{0.6704\\[-0.6ex]{\scriptsize$\pm$0.1031}} & \makecell{$\underline{0.7036}$\\[-0.6ex]{\scriptsize$\underline{\pm0.0869}$}} & \makecell{0.6401\\[-0.6ex]{\scriptsize$\pm$0.0602}} & \makecell{\textbf{0.7110}\\[-0.6ex]{\scriptsize\textbf{$\pm$0.0862}}} & \makecell{0.6892\\[-0.6ex]{\scriptsize$\pm$0.0946}} & \makecell{0.6730\\[-0.6ex]{\scriptsize$\pm$0.1004}} \\
ovarianTumour & \makecell{$\underline{0.7217}$\\[-0.6ex]{\scriptsize$\underline{\pm0.1190}$}} & \makecell{0.7055\\[-0.6ex]{\scriptsize$\pm$0.1052}} & \makecell{\textbf{0.7322}\\[-0.6ex]{\scriptsize\textbf{$\pm$0.0804}}} & \makecell{0.6669\\[-0.6ex]{\scriptsize$\pm$0.0823}} & \makecell{0.7156\\[-0.6ex]{\scriptsize$\pm$0.0781}} & \makecell{0.6783\\[-0.6ex]{\scriptsize$\pm$0.1235}} & \makecell{0.7117\\[-0.6ex]{\scriptsize$\pm$0.1260}} & \makecell{0.7158\\[-0.6ex]{\scriptsize$\pm$0.0952}} \\
\bottomrule
\end{tabular}
\end{adjustbox}
\end{table*}

\section{Tree Diversity Statistics}
\label{app:tree-diversity}

To quantify the inter-tree diversity, we extract the per-tree feature masks under the same $5\times5$ cross-validation protocol as the main experiments.
Within each fold, the gating outputs are averaged over validation samples and binarized at 0.5 to obtain one mask per tree.
We then compute the pairwise Jaccard similarity among tree masks and normalize it by the expected overlap of two independent random subsets at the same selection density, where a ratio of 1 corresponds to independent selection.
We further compare the pooled trees with the average single tree in prediction coverage, counting a sample as covered whenever at least one tree predicts it correctly.
Per-dataset results are reported in~\cref{tab:diversity-stats}.
The median normalized ratio is 0.996, and on 30 of the 32 datasets it stays within $\pm0.05$ of 1, indicating that the learned per-tree subspaces overlap no more than independent random subsets.
Pooling never underperforms the average single tree, with coverage gains of up to 0.092 on the hardest datasets (e.g., tumors\_C and SMK-CAN-187).
These results indicate that the learned gating produces effectively diverse subspaces whose complementarity translates into broader coverage.
\begin{table}[htp]
\centering
\caption{Per-tree mask overlap and pooled coverage gain across the 32 datasets under the $5\times5$ cross-validation protocol.}
\label{tab:diversity-stats}
\setlength{\tabcolsep}{5pt}
\begin{tabular}{@{}lcc@{}}
\toprule
Dataset & Mask Overlap Ratio & Coverage Gain \\
\midrule
AP\_Endometrium\_Breast & 0.997 & 0.002 \\
AP\_Endometrium\_Prostate & 0.988 & 0.000 \\
AP\_Breast\_Omentum & 0.994 & 0.006 \\
AP\_Colon\_Omentum & 0.996 & 0.007 \\
AP\_Omentum\_Kidney & 0.996 & 0.004 \\
AP\_Prostate\_Kidney & 0.994 & 0.002 \\
AP\_Uterus\_Kidney & 0.997 & 0.000 \\
AP\_Omentum\_Uterus & 0.991 & 0.011 \\
AP\_Endometrium\_Lung & 0.994 & 0.005 \\
AP\_Ovary\_Kidney & 0.996 & 0.003 \\
AP\_Endometrium\_Ovary & 0.992 & 0.017 \\
tumors\_C & 0.975 & 0.092 \\
Dexter & 0.999 & 0.052 \\
OVA\_Breast & 0.998 & 0.003 \\
OVA\_Uterus & 0.998 & 0.015 \\
OVA\_Lung & 0.998 & 0.024 \\
OVA\_Endometrium & 0.998 & 0.006 \\
ovarianTumour & 0.994 & 0.009 \\
cnae-9 & 0.997 & 0.076 \\
BASEHOCK & 0.999 & 0.022 \\
ALLAML & 0.987 & 0.000 \\
RELATHE & 0.998 & 0.044 \\
GLI-85 & 1.008 & 0.019 \\
SMK-CAN-187 & 0.999 & 0.083 \\
arcene & 1.011 & 0.044 \\
colon & 1.105 & 0.016 \\
CLL-SUB-111 & 0.989 & 0.073 \\
TOX-171 & 0.990 & 0.059 \\
GLIOMA & 0.982 & 0.053 \\
lung & 0.996 & 0.014 \\
warpPIE10P & 1.030 & 0.001 \\
warpAR10P & 1.029 & 0.050 \\
\midrule
Median & 0.996 & 0.014 \\
\bottomrule
\end{tabular}
\end{table}

\section{Results of Efficiency}
\label{sec:efficiency}

\subsection{Peak Memory}
\label{sec:memory-analysis}

This subsection presents a comparative analysis of peak memory consumption for 15 GPU-based algorithms across 32 high-dimensional datasets, as detailed in \Cref{tab:peak-memory}. 
The memory usage is measured in megabytes (MB).

The peak memory consumption of DNOF ranges from 89.73 MB to 1118.57 MB across all datasets. 
Compared with other methods, DNOF maintains consistently lower memory usage than most neural and neural-forest-based approaches. 
In particular, methods such as NCART and TabICL exhibit significantly higher memory consumption, often exceeding 10 GB. 
This is primarily due to their reliance on large attention matrices or long-context processing.
By contrast, DNOF achieves significantly improved memory efficiency through its parameter-sharing design, which prevents model size from scaling with the number of trees. 
It also equips each tree with a lightweight independent feature selector, enabling diverse feature usage across trees without redundant computation.
These results indicate that DNOF effectively controls memory overhead while maintaining strong predictive performance, making it well-suited for high-dimensional tabular learning scenarios.

\begin{table}[htp]
  \centering
  \caption{Peak memory consumption (MB) comparison across methods and datasets}
  \label{tab:peak-memory}
  \scriptsize
  \begin{adjustbox}{max width=\textwidth}
  \begin{tabular}{@{}l*{14}{r}@{}}
    \toprule
    Dataset & DNOF & NCART & TabICL & DANet & NODE & DOFEN & ProtoGate & TabNet & TabM & TabPFNv3 \\
    \midrule
    ALLAML & 157.23 & 14692.71 & 15165.06 & 4823.09 & 4267.07 & 1378.26 & 280.21 & 225.63 & 190.34 & 314.06 \\
    AP\_Breast\_Omentum & 336.77 & 14694.84 & 14877.58 & 2337.24 & 7927.04 & 7279.10 & 1661.26 & 566.36 & 837.05 & 565.13 \\
    AP\_Colon\_Omentum & 307.71 & 14694.80 & 14858.17 & 2337.24 & 7119.73 & 6606.32 & 1305.18 & 554.75 & 835.13 & 509.63 \\
    AP\_Endometrium\_Breast & 325.51 & 14695.06 & 14872.96 & 3169.39 & 7722.81 & 7282.97 & 1600.33 & 561.64 & 837.37 & 552.65 \\
    AP\_Endometrium\_Lung & 238.38 & 14694.30 & 17615.58 & 2337.10 & 6198.31 & 3447.25 & 764.88 & 513.79 & 534.21 & 356.15 \\
    AP\_Endometrium\_Ovary & 265.84 & 14694.31 & 18538.91 & 4491.65 & 6207.89 & 4733.47 & 765.63 & 531.90 & 696.26 & 415.96 \\
    AP\_Endometrium\_Prostate & 210.41 & 14693.07 & 16614.61 & 2701.88 & 6190.71 & 2441.76 & 764.00 & 501.38 & 409.16 & 323.32 \\
    AP\_Omentum\_Kidney & 297.49 & 14695.16 & 14848.22 & 4574.62 & 6747.98 & 6131.93 & 1132.08 & 546.56 & 834.26 & 486.23 \\
    AP\_Omentum\_Uterus & 240.50 & 14693.99 & 17855.82 & 4490.99 & 6200.13 & 3700.63 & 764.65 & 516.06 & 565.23 & 369.27 \\
    AP\_Ovary\_Kidney & 349.06 & 14695.07 & 14890.51 & 2701.23 & 8022.52 & 7279.10 & 1809.03 & 574.10 & 838.30 & 597.95 \\
    AP\_Prostate\_Kidney & 294.10 & 14695.16 & 14845.63 & 2336.59 & 6654.91 & 5991.65 & 1085.34 & 545.42 & 834.01 & 480.70 \\
    AP\_Uterus\_Kidney & 317.18 & 14694.62 & 14864.65 & 2336.59 & 7415.88 & 6971.28 & 1465.61 & 557.85 & 835.84 & 526.52 \\
    BASEHOCK & 486.70 & 14704.79 & 14890.86 & 3467.36 & 6908.08 & 7279.10 & 5899.58 & 687.28 & 409.96 & 1968.57 \\
    CLL-SUB-111 & 212.62 & 14693.27 & 16379.24 & 3019.80 & 6467.72 & 2079.43 & 795.07 & 540.61 & 376.57 & 316.73 \\
    Dexter & 708.56 & 14696.18 & 14674.23 & 4247.42 & 11406.85 & 7278.81 & 4192.91 & 1797.37 & 1520.67 & 537.89 \\
    GLI-85 & 373.19 & 14692.79 & 17197.77 & 7268.07 & 13113.95 & 1629.35 & 1135.88 & 1964.90 & 598.77 & 314.28 \\
    GLIOMA & 122.80 & 14692.59 & 8356.74 & 5722.80 & 2859.46 & 1014.66 & 110.72 & 98.65 & 109.44 & 313.74 \\
    OVA\_Breast & 1029.78 & 14702.52 & 14868.29 & 2344.85 & 8114.06 & 7279.10 & 7107.03 & 792.44 & 874.29 & 1575.41 \\
    OVA\_Endometrium & 835.32 & 14702.52 & 14493.83 & 2338.66 & 8113.21 & 7279.10 & 7107.03 & 792.44 & 874.29 & 1575.41 \\
    OVA\_Lung & 820.18 & 14702.52 & 14493.33 & 2338.66 & 8113.21 & 7279.10 & 7107.03 & 792.44 & 874.29 & 1575.41 \\
    OVA\_Uterus & 1039.84 & 14702.52 & 14868.16 & 2344.83 & 8114.06 & 7279.10 & 7107.03 & 792.44 & 874.29 & 1575.41 \\
    RELATHE & 345.71 & 14701.76 & 14938.21 & 9014.78 & 6778.52 & 7279.10 & 3424.74 & 206.81 & 360.79 & 1472.49 \\
    SMK-CAN-187 & 374.05 & 14694.30 & 14333.24 & 11332.76 & 12353.35 & 3447.25 & 1384.21 & 1629.28 & 955.29 & 356.15 \\
    TOX-171 & 157.81 & 14694.01 & 16027.04 & 7807.45 & 3465.81 & 3139.15 & 410.55 & 167.14 & 276.40 & 352.39 \\
    arcene & 228.44 & 14693.99 & 17510.96 & 13310.44 & 6604.35 & 3700.63 & 699.49 & 445.96 & 520.32 & 368.16 \\
    cnae-9 & 108.01 & 2730.63 & 15823.81 & 223.76 & 6096.89 & 3155.01 & 1131.19 & 37.58 & 219.74 & 1180.39 \\
    colon & 89.73 & 14692.96 & 4735.10 & 9432.71 & 1430.14 & 811.66 & 75.72 & 35.86 & 80.17 & 313.91 \\
    lung & 117.90 & 14694.02 & 15540.95 & 6520.43 & 3447.69 & 3338.73 & 243.13 & 72.38 & 195.51 & 380.88 \\
    ovarianTumour & 1118.57 & 14695.17 & 14787.36 & 11587.74 & 22671.26 & 5152.41 & 3873.75 & 11758.01 & 3636.17 & 440.11 \\
    tumors\_C & 164.70 & 14692.64 & 15064.83 & 1534.82 & 4036.01 & 1182.83 & 215.60 & 223.82 & 173.16 & 313.89 \\
    warpAR10P & 100.22 & 14693.12 & 11721.63 & 10024.54 & 2286.54 & 1809.09 & 182.41 & 45.42 & 132.82 & 323.10 \\
    warpPIE10P & 105.22 & 14694.05 & 15321.86 & 8189.02 & 3399.30 & 2928.02 & 182.13 & 49.26 & 185.09 & 386.21 \\
    \midrule
    \textbf{Average} & 379.82 & 14309.85 & 14856.56 & 4919.98 & 7195.36 & 4666.37 & 2116.17 & 937.94 & 687.42 & 669.42 \\
    \bottomrule
  \end{tabular}
  \end{adjustbox}
\end{table}

\subsection{Runtime}
\label{sec:runtime-results}
This subsection compares the running time of all methods on the 32 HDLSS datasets, measured in seconds.

\subsubsection{Training Time}
\label{subsec:training-time}

The training time comparisons across all methods are presented in \Cref{tab:training-time}.
Classical tree ensemble methods (e.g., RandomForest, XGBoost, and LightGBM) consistently train within seconds owing to their optimized implementations.
Neural and neural-forest-based methods are substantially more expensive, with NODE, DANet, and ProtoGate often requiring tens to hundreds of seconds, and DOFEN and TabPFNv3 taking even longer on high-dimensional datasets.
Lightweight deep models such as TabNet and TabM remain fast, while attention-based or instance-level designs and pre-trained pipelines like TabICL introduce additional overhead.
DNOF achieves moderate and stable training efficiency, with training time ranging from 2.9 to 201.1 seconds, and remains clearly more efficient than most neural decision forest variants and complex deep tabular models.
Overall, DNOF offers a practical trade-off between computational cost and model expressiveness in HDLSS scenarios.

\begin{table}[htp]
  \centering
  \label{tab:training-time}
  \caption{Comparison of model training time (in seconds) on different datasets}
  \begin{adjustbox}{max width=\textwidth}
  \begin{tabular}{@{}lrrrrrrrrrrrrrrrrrr@{}}
    \toprule
    Dataset & DNOF & RF & XGB & lGBM & CatB & SPORF & NODE & NCART & GRANDE & DOFEN & TabNet & DANet & \makecell{Proto\\Gate} & TabM & TabICL & \makecell{TabPFN\\v3} & \makecell{PCA\\+lGBM} & \makecell{SVD\\+lGBM} \\
    \midrule
    AP\_Endometrium\_Breast & 14.0 & 0.18 & 2.71 & 2.07 & 21.1 & 19.3 & 304.2 & 53.8 & 117.6 & 34.4 & 1.04 & 96.0 & 190.8 & 3.89 & 19.1 & 122.7 & 0.07 & 0.08 \\
    AP\_Endometrium\_Prostate & 8.4 & 0.11 & 0.62 & 0.42 & 12.0 & 2.9 & 236.5 & 42.6 & 67.1 & 10.2 & 0.99 & 44.6 & 60.5 & 2.12 & 13.4 & 122.8 & 0.08 & 0.02 \\
    AP\_Breast\_Omentum & 17.1 & 0.19 & 3.23 & 2.32 & 21.2 & 19.7 & 198.5 & 44.2 & 97.7 & 35.0 & 1.08 & 98.6 & 192.5 & 3.12 & 17.2 & 120.3 & 0.27 & 0.20 \\
    AP\_Colon\_Omentum & 15.4 & 0.16 & 2.88 & 1.84 & 21.1 & 13.3 & 141.2 & 38.7 & 76.5 & 28.3 & 1.04 & 77.6 & 132.6 & 2.98 & 14.1 & 123.6 & 0.25 & 0.18 \\
    AP\_Omentum\_Kidney & 198.9 & 0.18 & 3.46 & 2.79 & 37.0 & 15.1 & 380.5 & 49.9 & 82.7 & 26.6 & 1.03 & 71.6 & 128.8 & 2.84 & 13.1 & 123.1 & 0.12 & 0.16 \\
    AP\_Prostate\_Kidney & 86.2 & 0.19 & 3.15 & 2.65 & 39.7 & 9.9 & 402.4 & 60.6 & 87.7 & 25.9 & 1.04 & 67.9 & 132.9 & 2.97 & 15.2 & 122.8 & 0.21 & 0.05 \\
    AP\_Uterus\_Kidney & 12.8 & 0.21 & 3.85 & 4.05 & 40.4 & 14.9 & 441.2 & 52.0 & 95.3 & 30.0 & 1.05 & 72.5 & 135.8 & 2.87 & 13.6 & 124.8 & 0.27 & 0.15 \\
    AP\_Omentum\_Uterus & 126.7 & 0.13 & 1.51 & 0.87 & 26.5 & 9.0 & 135.9 & 33.3 & 66.3 & 16.2 & 0.99 & 49.4 & 61.5 & 2.14 & 14.4 & 140.4 & 0.10 & 0.06 \\
    AP\_Endometrium\_Lung & 131.7 & 0.21 & 1.82 & 1.40 & 26.0 & 5.4 & 184.2 & 38.9 & 64.8 & 15.2 & 0.98 & 42.2 & 61.4 & 2.25 & 17.9 & 144.6 & 0.10 & 0.06 \\
    AP\_Ovary\_Kidney & 201.1 & 0.23 & 4.15 & 5.48 & 40.2 & 39.9 & 517.9 & 53.2 & 113.3 & 39.0 & 1.10 & 83.9 & 196.4 & 3.02 & 20.5 & 138.0 & 0.36 & 0.22 \\
    AP\_Endometrium\_Ovary & 67.7 & 0.14 & 2.19 & 0.92 & 16.8 & 26.5 & 103.5 & 36.8 & 122.4 & 20.6 & 1.04 & 67.8 & 93.2 & 2.32 & 18.4 & 121.5 & 0.07 & 0.08 \\
    BASEHOCK & 13.6 & 0.18 & 1.34 & 1.49 & 5.3 & 241.8 & 414.0 & 107.3 & 257.6 & 156.1 & 1.46 & 448.2 & 185.9 & 6.81 & 32.4 & 14.7 & 1.49 & 2.48 \\
    ALLAML & 5.5 & 0.14 & 0.29 & 0.42 & 9.1 & 1.7 & 56.8 & 49.2 & 63.4 & 6.8 & 0.53 & 25.8 & 29.7 & 1.94 & 7.6 & 34.9 & 0.02 & 0.04 \\
    GLIOMA & 56.0 & 0.12 & 0.55 & 0.35 & 10.2 & 2.1 & 52.5 & 15.7 & 32.7 & 5.4 & 0.29 & 31.1 & 28.9 & 1.82 & 6.1 & 9.8 & 0.06 & 0.10 \\
    lung & 97.2 & 0.15 & 1.84 & 2.41 & 23.2 & 7.5 & 23.1 & 52.3 & 128.4 & 13.9 & 0.22 & 53.7 & 74.0 & 1.86 & 31.2 & 4.6 & 0.28 & 0.53 \\
    TOX-171 & 142.1 & 0.16 & 3.28 & 1.45 & 36.3 & 8.0 & 74.4 & 36.1 & 99.3 & 13.8 & 0.43 & 55.3 & 53.5 & 1.95 & 26.6 & 19.1 & 0.17 & 0.31 \\
    warpPIE10P & 174.2 & 0.25 & 10.33 & 8.26 & 17.0 & 9.9 & 66.0 & 75.8 & 166.4 & 11.6 & 0.18 & 46.3 & 73.0 & 2.01 & 25.9 & 2.2 & 0.43 & 0.80 \\
    RELATHE & 8.4 & 0.19 & 0.70 & 0.57 & 3.4 & 125.1 & 149.0 & 53.5 & 185.7 & 113.3 & 0.43 & 367.2 & 138.0 & 5.24 & 29.4 & 11.0 & 1.01 & 1.74 \\
    colon & 2.9 & 0.11 & 0.06 & 0.05 & 2.2 & 1.7 & 12.2 & 14.5 & 34.7 & 4.4 & 0.13 & 19.5 & 26.5 & 1.84 & 23.5 & 1.6 & 0.02 & 0.03 \\
    warpAR10P & 67.8 & 0.13 & 5.35 & 3.20 & 11.4 & 4.3 & 20.4 & 46.1 & 97.6 & 7.8 & 0.14 & 63.1 & 49.2 & 1.86 & 25.4 & 2.3 & 0.33 & 0.64 \\
    cnae-9 & 122.7 & 0.29 & 1.30 & 3.19 & 1.3 & 29.2 & 11.7 & 19.9 & 224.3 & 30.9 & 0.14 & 288.2 & 90.6 & 3.67 & 6.3 & 1.2 & 2.70 & 8.78 \\
    CLL-SUB-111 & 5.1 & 0.11 & 2.05 & 0.60 & 23.1 & 5.6 & 31.9 & 17.6 & 56.5 & 8.8 & 1.03 & 66.0 & 53.1 & 1.97 & 32.7 & 136.1 & 0.09 & 0.18 \\
    GLI-85 & 3.6 & 0.17 & 1.27 & 1.48 & 30.1 & 4.0 & 184.3 & 19.3 & 60.7 & 6.8 & 3.27 & 53.8 & 34.0 & 2.49 & 55.1 & 1019.5 & 0.03 & 0.04 \\
    SMK-CAN-187 & 7.4 & 0.20 & 5.38 & 2.13 & 43.7 & 15.4 & 105.5 & 15.8 & 65.4 & 14.8 & 2.77 & 71.0 & 68.0 & 2.84 & 44.1 & 612.4 & 0.05 & 0.09 \\
    arcene & 8.5 & 0.18 & 1.38 & 1.09 & 13.8 & 24.8 & 139.8 & 23.9 & 82.9 & 15.8 & 0.86 & 58.7 & 64.1 & 2.07 & 36.2 & 65.4 & 0.05 & 0.09 \\
    Dexter & 98.6 & 0.14 & 1.67 & 0.14 & 3.8 & 177.1 & 324.9 & 47.5 & 127.4 & 1408.0 & 25.20 & 167.9 & 388.8 & 4.49 & 46.4 & 515.5 & 0.25 & 0.47 \\
    tumors\_C & 27.6 & 0.13 & 0.32 & 0.45 & 9.1 & 1.4 & 30.4 & 10.5 & 22.9 & 514.9 & 14.31 & 18.3 & 30.0 & 1.80 & 11.7 & 29.6 & 0.02 & 0.03 \\
    OVA\_Breast & 85.7 & 1.78 & 17.36 & 20.05 & 48.3 & 314.5 & 933.1 & 70.0 & 261.9 & 2805.0 & 25.86 & 325.5 & 230.1 & 6.30 & 67.2 & 80.4 & 0.71 & 1.74 \\
    OVA\_Uterus & 69.2 & 2.22 & 18.76 & 32.78 & 45.6 & 279.3 & 430.5 & 66.5 & 261.9 & 2787.8 & 25.73 & 250.4 & 232.5 & 6.48 & 48.1 & 80.6 & 1.10 & 1.84 \\
    OVA\_Lung & 45.1 & 2.32 & 21.20 & 42.96 & 47.6 & 275.2 & 430.3 & 66.3 & 265.8 & 2863.6 & 20.34 & 251.9 & 231.1 & 6.52 & 55.5 & 81.0 & 1.10 & 1.82 \\
    OVA\_Endometrium & 51.3 & 1.64 & 12.30 & 24.00 & 64.0 & 250.6 & 194.0 & 71.0 & 262.3 & 2788.9 & 20.06 & 259.8 & 230.6 & 6.42 & 59.1 & 80.5 & 1.07 & 1.82 \\
    ovarianTumour & 61.3 & 0.48 & 56.24 & 39.27 & 353.4 & 81.7 & 2648.0 & 34.4 & 190.3 & 692.7 & 103.73 & 110.1 & 9007.5 & 5.89 & 105.4 & 11995.1 & 0.09 & 0.49 \\
    \bottomrule
  \end{tabular}
  \end{adjustbox}
\end{table}

\subsubsection{Inference Time}
\label{subsec:inference-time}

The inference time comparisons across all methods are presented in \Cref{tab:inference-time}.
Classical tree ensemble methods remain the fastest, typically completing predictions within milliseconds.
Among neural methods, NODE, NCART, and GRANDE require higher inference time due to their neural decision processes, while DOFEN is relatively efficient once its relaxed tree ensemble is constructed.
Lightweight deep models such as TabNet and TabM keep low latency, whereas instance-level designs like ProtoGate incur significantly higher costs.
In-context pre-trained models such as TabICL are the slowest, especially on high-dimensional datasets where long input sequences must be processed.
DNOF achieves moderate and stable inference efficiency, with inference time typically ranging from 0.06 to 10.1 seconds.
It remains clearly more efficient than computationally intensive approaches such as ProtoGate and TabICL.

\begin{table}[htp]
  \centering
  \label{tab:inference-time}
  \caption{Comparison of model inference time (in seconds) on different datasets}
  \begin{adjustbox}{max width=\textwidth}
  \begin{tabular}{@{}lrrrrrrrrrrrrrrrrrr@{}}
    \toprule
    Dataset & DNOF & RF & XGB & lGBM & CatB & SPORF & NODE & NCART & GRANDE & DOFEN & TabNet & DANet & \makecell{Proto\\Gate} & TabM & TabICL & \makecell{TabPFN\\v3} & \makecell{PCA\\+lGBM} & \makecell{SVD\\+lGBM} \\
    \midrule
    AP\_Endometrium\_Breast & 0.225 & 0.032 & 0.01 & 0.003 & 0.148 & 0.001 & 0.55  & 0.014 & 6.6  & 0.006 & 0.011 & 0.17  & 25.8  & 0.32  & 514.1  & 12.4  & 0.001 & 0.001 \\
    AP\_Endometrium\_Prostate & 0.263 & 0.03 & 0.007 & 0.002 & 0.052 & 0.001 & 0.46  & 0.012 & 6.5  & 0.005 & 0.009 & 0.14  & 5.2  & 0.23  & 25.8  & 6.7  & 0.001 & 0.001 \\
    AP\_Breast\_Omentum & 0.143 & 0.031 & 0.01 & 0.004 & 0.148 & 0.001 & 0.55  & 0.013 & 6.6  & 0.007 & 0.012 & 0.15  & 26.1  & 0.17  & 567.5  & 12.0  & 0.001 & 0.001 \\
    AP\_Colon\_Omentum & 1.018 & 0.031 & 0.01 & 0.003 & 0.134 & 0.001 & 0.53  & 0.013 & 7.2  & 0.013 & 0.012 & 0.16  & 20.1  & 0.25  & 509.1  & 12.2  & 0.001 & 0.001 \\
    AP\_Omentum\_Kidney & 0.089 & 0.031 & 0.011 & 0.003 & 0.235 & 0.001 & 0.53  & 0.013 & 7.4  & 0.012 & 0.016 & 0.14  & 16.5  & 0.15  & 459.6  & 12.3  & 0.001 & 0.001 \\
    AP\_Prostate\_Kidney & 0.097 & 0.036 & 0.011 & 0.003 & 0.241 & 0.001 & 0.56  & 0.013 & 7.3  & 0.009 & 0.014 & 0.14  & 16.2  & 0.20  & 452.7  & 12.4  & 0.001 & 0.001 \\
    AP\_Uterus\_Kidney & 0.096 & 0.034 & 0.011 & 0.004 & 0.28 & 0.001 & 0.57  & 0.014 & 7.4  & 0.013 & 0.013 & 0.12  & 24.3  & 0.27  & 527.8  & 12.9  & 0.001 & 0.001 \\
    AP\_Omentum\_Uterus & 0.182 & 0.024 & 0.008 & 0.002 & 0.143 & 0.001 & 0.48  & 0.012 & 7.3  & 0.013 & 0.014 & 0.12  & 8.5  & 0.11  & 25.3  & 14.2  & 0.001 & 0.001 \\
    AP\_Endometrium\_Lung & 0.115 & 0.04 & 0.01 & 0.003 & 0.148 & 0.001 & 0.48  & 0.013 & 7.3  & 0.006 & 0.011 & 0.12  & 9.6  & 0.13  & 24.6  & 15.9  & 0.001 & 0.001 \\
    AP\_Ovary\_Kidney & 0.247 & 0.034 & 0.012 & 0.004 & 0.343 & 0.001 & 0.55  & 0.013 & 5.9  & 0.007 & 0.009 & 0.13  & 28.7  & 0.20  & 543.9  & 13.6  & 0.001 & 0.001 \\
    AP\_Endometrium\_Ovary & 0.184 & 0.032 & 0.009 & 0.002 & 0.091 & 0.001 & 0.48  & 0.012 & 3.9  & 0.006 & 0.007 & 0.12  & 11.0  & 0.14  & 25.1  & 12.4  & 0.001 & 0.001 \\
    BASEHOCK & 0.249 & 0.031 & 0.006 & 0.004 & 0.568 & 0.001 & 3.71  & 0.046 & 2.0  & 0.117 & 0.014 & 0.14  & 378.3  & 0.62  & 2672.1  & 6.8  & 0.003 & 0.003 \\
    ALLAML & 0.173 & 0.034 & 0.005 & 0.005 & 0.039 & 0.001 & 0.32  & 0.009 & 2.4  & 0.005 & 0.011 & 0.11  & 1.9  & 0.13  & 8.8  & 4.0  & 0.001 & 0.001 \\
    GLIOMA & 0.139 & 0.032 & 0.003 & 0.003 & 0.024 & 0.001 & 0.20  & 0.009 & 1.5  & 0.003 & 0.006 & 0.12  & 1.7  & 0.17  & 3.9  & 2.4  & 0.001 & 0.001 \\
    lung & 0.982 & 0.032 & 0.004 & 0.002 & 0.038 & 0.001 & 0.14  & 0.013 & 1.2  & 0.006 & 0.009 & 0.11  & 5.3  & 0.07  & 10.2  & 1.8  & 0.001 & 0.001 \\
    TOX-171 & 0.162 & 0.033 & 0.006 & 0.002 & 0.067 & 0.001 & 0.25  & 0.012 & 2.0  & 0.005 & 0.014 & 0.11  & 5.7  & 0.10  & 14.4  & 3.3  & 0.001 & 0.001 \\
    warpPIE10P & 0.064 & 0.059 & 0.011 & 0.013 & 0.031 & 0.001 & 0.12  & 0.013 & 0.9  & 0.005 & 0.012 & 0.11  & 5.5  & 0.05  & 8.6  & 1.4  & 0.001 & 0.001 \\
    RELATHE & 0.15 & 0.043 & 0.008 & 0.003 & 0.344 & 0.001 & 0.34  & 0.035 & 1.7  & 0.083 & 0.014 & 0.16  & 182.8  & 0.42  & 1615.0  & 6.3  & 0.002 & 0.002 \\
    colon & 0.06 & 0.031 & 0.002 & 0.001 & 0.012 & 0.001 & 0.10  & 0.009 & 0.7  & 0.003 & 0.007 & 0.11  & 0.4  & 0.00  & 5.9  & 1.1  & 0.001 & 0.001 \\
    warpAR10P & 0.065 & 0.032 & 0.012 & 0.009 & 0.02 & 0.001 & 0.11  & 0.012 & 0.9  & 0.004 & 0.009 & 0.14  & 1.0  & 0.11  & 7.5  & 1.5  & 0.001 & 0.001 \\
    cnae-9 & 0.106 & 0.034 & 0.003 & 0.002 & 0.067 & 0.001 & 0.06  & 0.006 & 0.5  & 0.007 & 0.007 & 0.15  & 69.1  & 0.22  & 6.6  & 1.2  & 0.002 & 0.003 \\
    CLL-SUB-111 & 0.115 & 0.032 & 0.007 & 0.002 & 0.048 & 0.001 & 0.50  & 0.012 & 4.1  & 0.003 & 0.01 & 0.14  & 5.6  & 0.06  & 23.2  & 6.7  & 0.001 & 0.001 \\
    GLI-85 & 0.22 & 0.033 & 0.013 & 0.003 & 0.115 & 0.001 & 0.99  & 0.012 & 10.2  & 0.003 & 0.023 & 0.14  & 6.2  & 0.15  & 47.6  & 26.0  & 0.001 & 0.001 \\
    SMK-CAN-187 & 0.272 & 0.031 & 0.016 & 0.004 & 0.208 & 0.001 & 0.92  & 0.012 & 8.8  & 0.006 & 0.016 & 0.16  & 11.4  & 0.16  & 1320.5  & 18.8  & 0.001 & 0.001 \\
    arcene & 0.299 & 0.031 & 0.008 & 0.004 & 0.113 & 0.001 & 0.45  & 0.012 & 3.6  & 0.007 & 0.015 & 0.14  & 8.5  & 0.09  & 30.8  & 6.8  & 0.001 & 0.001 \\
    Dexter & 3.575 & 0.03 & 0.018 & 0.003 & 0.029 & 0.001 & 2.83  & 0.014 & 9.0  & 1.216 & 1.051 & 0.13  & 72.9  & 0.50  & 599.6  & 16.9  & 0.001 & 0.001 \\
    tumors\_C & 0.257 & 0.031 & 0.004 & 0.002 & 0.035 & 0.001 & 0.32  & 0.009 & 2.4  & 1.06 & 0.661 & 0.14  & 0.9  & 0.11  & 7.6  & 2.8  & 0.001 & 0.001 \\
    OVA\_Breast & 9.979 & 0.053 & 0.02 & 0.011 & 1.229 & 0.001 & 0.93  & 0.037 & 4.6  & 1.381 & 1.475 & 0.18  & 359.4  & 0.85  & 5319.5  & 7.2  & 0.003 & 0.002 \\
    OVA\_Uterus & 10.085 & 0.088 & 0.02 & 0.016 & 1.191 & 0.001 & 0.89  & 0.037 & 4.6  & 1.391 & 1.419 & 0.16  & 359.7  & 0.85  & 5650.3  & 7.2  & 0.002 & 0.003 \\
    OVA\_Lung & 4.407 & 0.064 & 0.024 & 0.02 & 1.086 & 0.001 & 0.89  & 0.037 & 4.6  & 1.37 & 1.145 & 0.16  & 361.8  & 0.81  & 5297.0  & 7.1  & 0.003 & 0.003 \\
    OVA\_Endometrium & 4.587 & 0.046 & 0.016 & 0.012 & 2.186 & 0.001 & 0.87  & 0.037 & 4.6  & 1.331 & 1.066 & 0.16  & 363.0  & 0.79  & 5102.5  & 7.2  & 0.002 & 0.003 \\
    ovarianTumour & 4.881 & 0.043 & 0.073 & 0.017 & 0.898 & 0.001 & 19.65  & 0.013 & 40.4  & 0.851 & 3.914 & 1.20  & 54.2  & 0.70  & 5148.2  & 71.1  & 0.001 & 0.001 \\
    \bottomrule
  \end{tabular}
  \end{adjustbox}
\end{table}

\section{Implementation Settings and Parameter Sensitivity Analysis Results}
\label{subsec:implementation-settings}

\subsection{DNOF Module Architecture and Default Parameter Settings}
\label{subsubsec:module-settings}

The implementation details of each module in the DNOF are as follows:

\paragraph{Global Feature Context Network} is an MLP whose input and output both have dimension $d$ and whose hidden layers are fixed to \texttt{[64, 32]}, so the $d$-dimensional input is compressed to 32 dimensions and then expanded back to $d$. 
ReLU is used as the activation function.

\paragraph{Tree-specific Feature Selector} is an independent MLP for each tree. 
Its input is the concatenation of $\mathbf{x}$ and $\mathbf{g}(\mathbf{x})$ with dimension $2d$, followed by a linear layer to 64 dimensions with ReLU and a linear layer back to $d$ dimensions with Tanh, which constrains the scores to $[-1, 1]$. 
Each selector also contains an independently initialized bias parameter \texttt{tree\_bias} of dimension $d$.

\paragraph{UODN} is a single linear layer shared by all trees, mapping the $d$-dimensional input to the $M = 2^H - 1$ internal nodes with weight matrix $\mathbf{W} \in \mathbb{R}^{M \times d}$ and bias $\mathbf{b} \in \mathbb{R}^{M}$. 
Its output passes through the fixed branch activation and path aggregation to produce the leaf scores of each tree. 
Stacking the inputs of all trees into one tensor, a single forward pass computes all trees in parallel.

\paragraph{Adaptive Ensemble Module} maintains a learnable weight vector \texttt{tree\_weights} of dimension $N$. 
Leaves are mapped to classes in sequential order during model initialization. 
For each tree, max-pooling over the leaves assigned to the same class gives its prediction vector, and the tree predictions are combined by the softmax-normalized weights.

\paragraph{Default parameter settings} The number of trees is set to 10. 
The weight matrix of the decision nodes uses orthogonal initialization. 
The feature selection ratio is 0.8, and the mask noise intensity is 0.1. 
The default tree height is set to 6. 
Since each class must be covered by at least one leaf node, the height must satisfy $2^H \ge C$. 
Heights violating this constraint leave some classes uncovered and make the model fail to train, so the feasible range of $H$ is determined by the number of classes of each dataset. 
Within the feasible range, datasets with few classes already achieve satisfactory fitting with lower heights. 
We therefore determine the height for each dataset through preliminary experiments on the training data(\Cref{tab:tree-heights}), while all other hyperparameters remain at their default values. 
\begin{table}[htp]
  \centering
  \caption{Tree heights used for different datasets}
  \label{tab:tree-heights}
  \small
  \begin{tabular}{@{}c@{\hspace{1.5em}}p{0.78\textwidth}@{}}
    \toprule
    Height & Datasets \\
    \midrule
    1 & AP\_Endometrium\_Breast, AP\_Ovary\_Kidney, AP\_Endometrium\_Prostate, AP\_Endometrium\_Ovary, AP\_Breast\_Omentum, AP\_Colon\_Omentum, AP\_Omentum\_Kidney, AP\_Prostate\_Kidney, AP\_Uterus\_Kidney, AP\_Omentum\_Uterus, AP\_Endometrium\_Lung, BASEHOCK, arcene, SMK-CAN-187 \\
    2 & ALLAML, colon, CLL-SUB-111, OVA\_Breast \\
    3 & RELATHE, OVA\_Lung, ovarianTumour \\
    4 & GLIOMA \\
    5 & lung, GLI-85, Dexter \\
    6 & warpPIE10P, cnae-9, tumors\_C, OVA\_Uterus \\
    7 & TOX-171, warpAR10P, OVA\_Endometrium \\
    \bottomrule
  \end{tabular}
\end{table}

\paragraph{Training settings} Training runs for 50 epochs with Adam at an initial learning rate of 0.01 and zero weight decay. 
Early stopping monitors the validation loss with a patience of 10 epochs, and the checkpoint with the lowest validation loss is kept.

\subsection{Parameter Sensitivity Analysis Results}
\label{subsec:parameter-sensitivity}

This subsection presents the experimental results of hyperparameter sensitivity analysis on 32 high-dimensional datasets. 
The analysis examines the impact of variations in four key parameters on model performance (F1-Macro score): Feature Selection Ratio, Number of Trees, Tree Height, and Noise Intensity.
The following four figures display sensitivity curves for these parameters across all datasets. 

\begin{figure}[htp]
  \centering
  \includegraphics[width=\columnwidth]{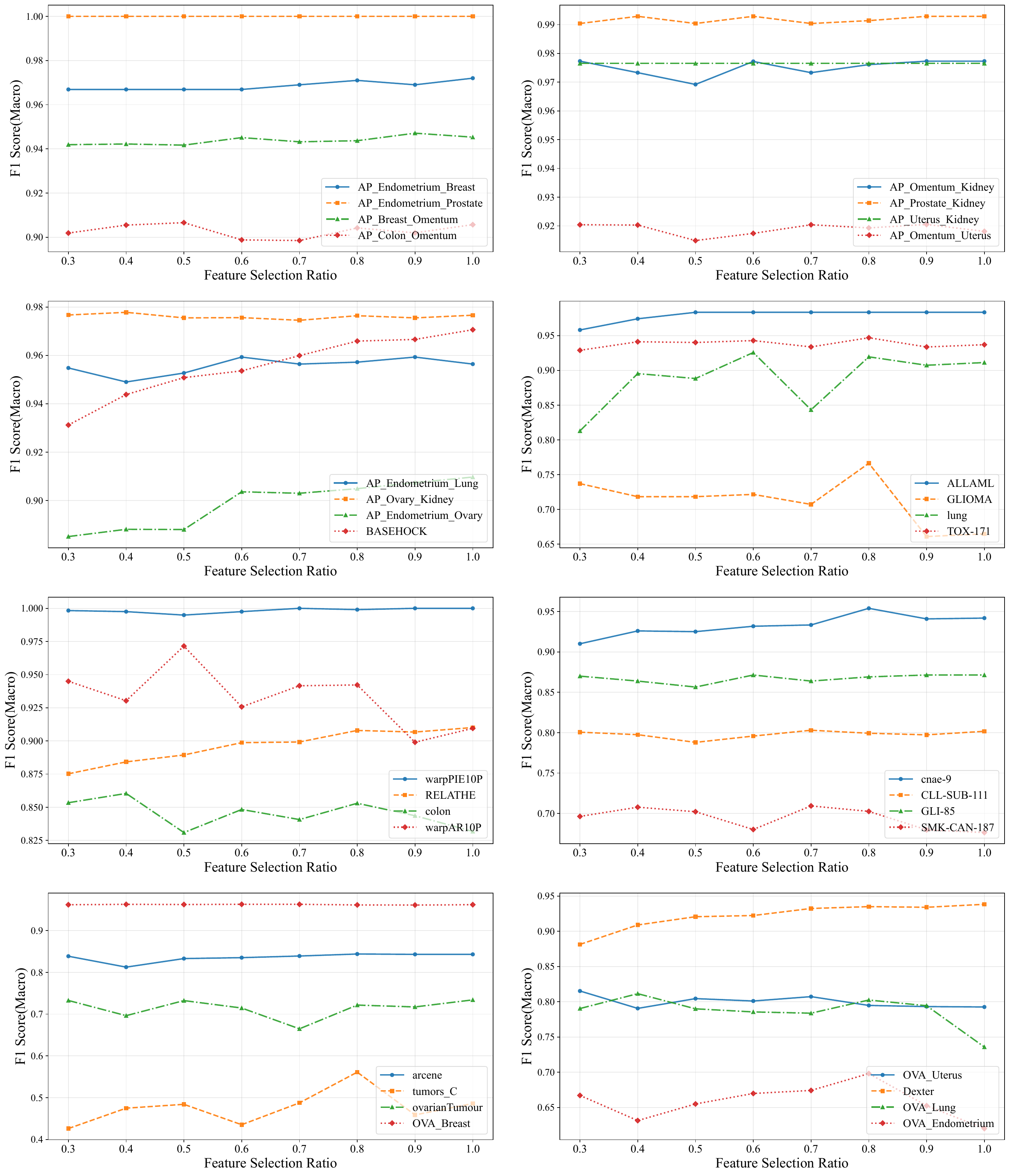}
  \caption{Sensitivity analysis of model performance to the feature selection ratio parameter. 
  The figure contains 8 subplots, with each subplot showing the performance variation trends across 4 datasets.}
  \label{fig:feature-ratio-sensitivity}
\end{figure}

\textbf{Feature Selection Ratio}: On most datasets, model performance shows a steady increasing trend as the feature selection ratio increases from 0.1 to 0.8 (see \Cref{fig:feature-ratio-sensitivity}).
When the selection ratio exceeds 0.8, performance growth plateaus or shows slight decline. 
This indicates that appropriate feature selection can effectively enhance model performance, while excessive sparsity may lose valuable feature information. 
Comprehensive analysis suggests that 0.7--0.9 is the optimal range for feature selection ratio.

\begin{figure}[htp]
  \centering
  \includegraphics[width=\columnwidth]{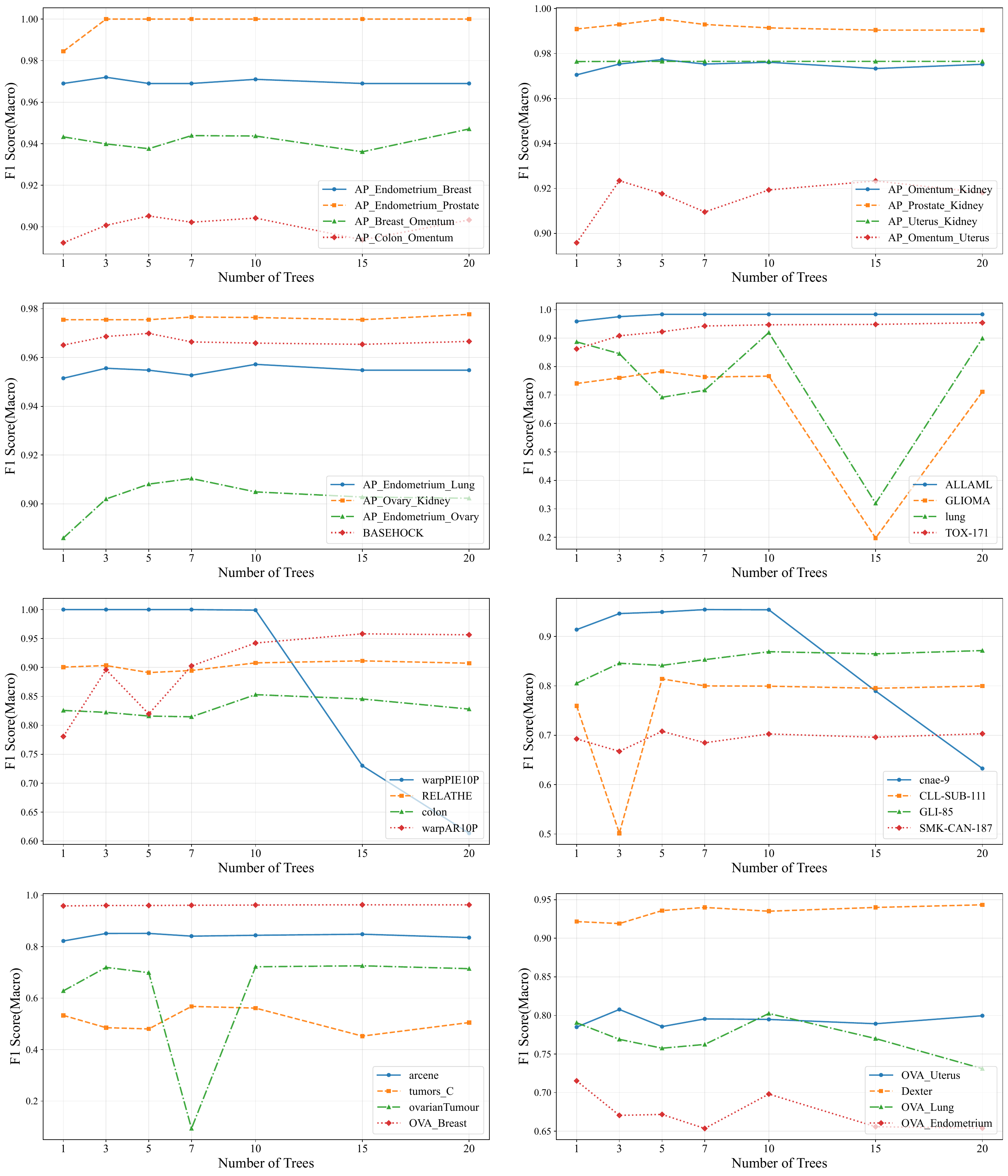}
  \caption{Sensitivity analysis of model performance to the number of trees parameter. 
  The figure contains 8 subplots, with each subplot showing the performance variation trends across 4 datasets.}
  \label{fig:n-tree-sensitivity}
\end{figure}

\textbf{Number of Trees}: As the number of trees increases, model performance improves and stabilizes at around 10 trees (see \Cref{fig:n-tree-sensitivity}).
When the number of trees exceeds 10, performance gains become limited while computational cost increases significantly, verifying the phenomenon of “diminishing marginal returns” in ensemble learning. 
We set the default number of trees to 10, optimizing computational efficiency while ensuring performance.

\begin{figure}[htp]
  \centering
  \includegraphics[width=\columnwidth]{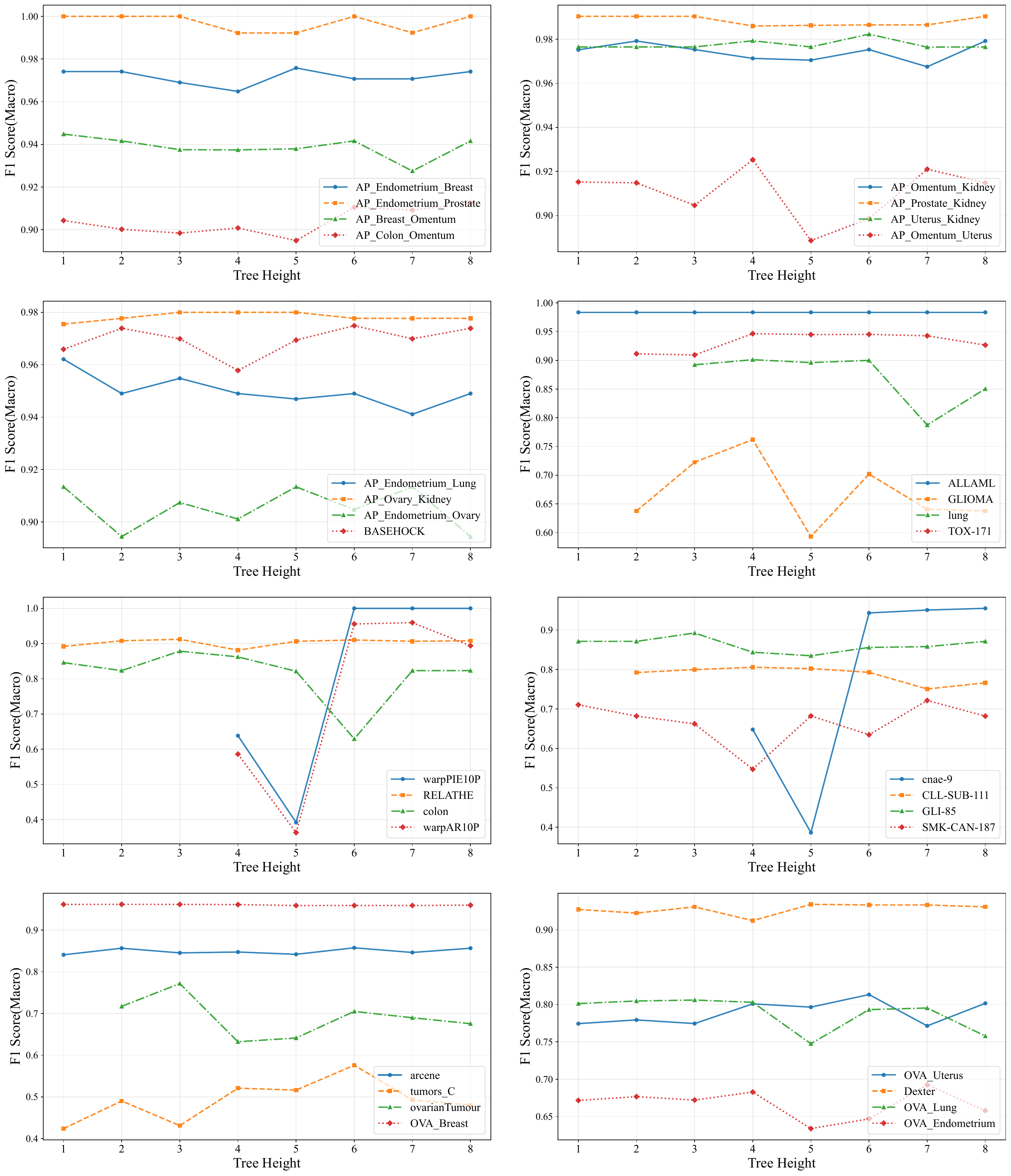}
  \caption{Sensitivity analysis of model performance to the tree height parameter. 
  The figure contains 8 subplots, with each subplot showing the performance variation trends across 4 datasets.}
  \label{fig:height-sensitivity}
\end{figure}

\textbf{Tree Height}: Across the tested range of 1--8, performance stays close to the best value for most datasets, while the height attaining the peak varies by dataset (see \Cref{fig:height-sensitivity}). 
For datasets with few classes, low heights already reach near-best performance, whereas some datasets gain from deeper trees. 
This is consistent with the leaf coverage constraint in \Cref{subsubsec:module-settings}, and motivates selecting the height for each dataset through preliminary experiments.

\begin{figure}[htp]
  \centering
  \includegraphics[width=\columnwidth]{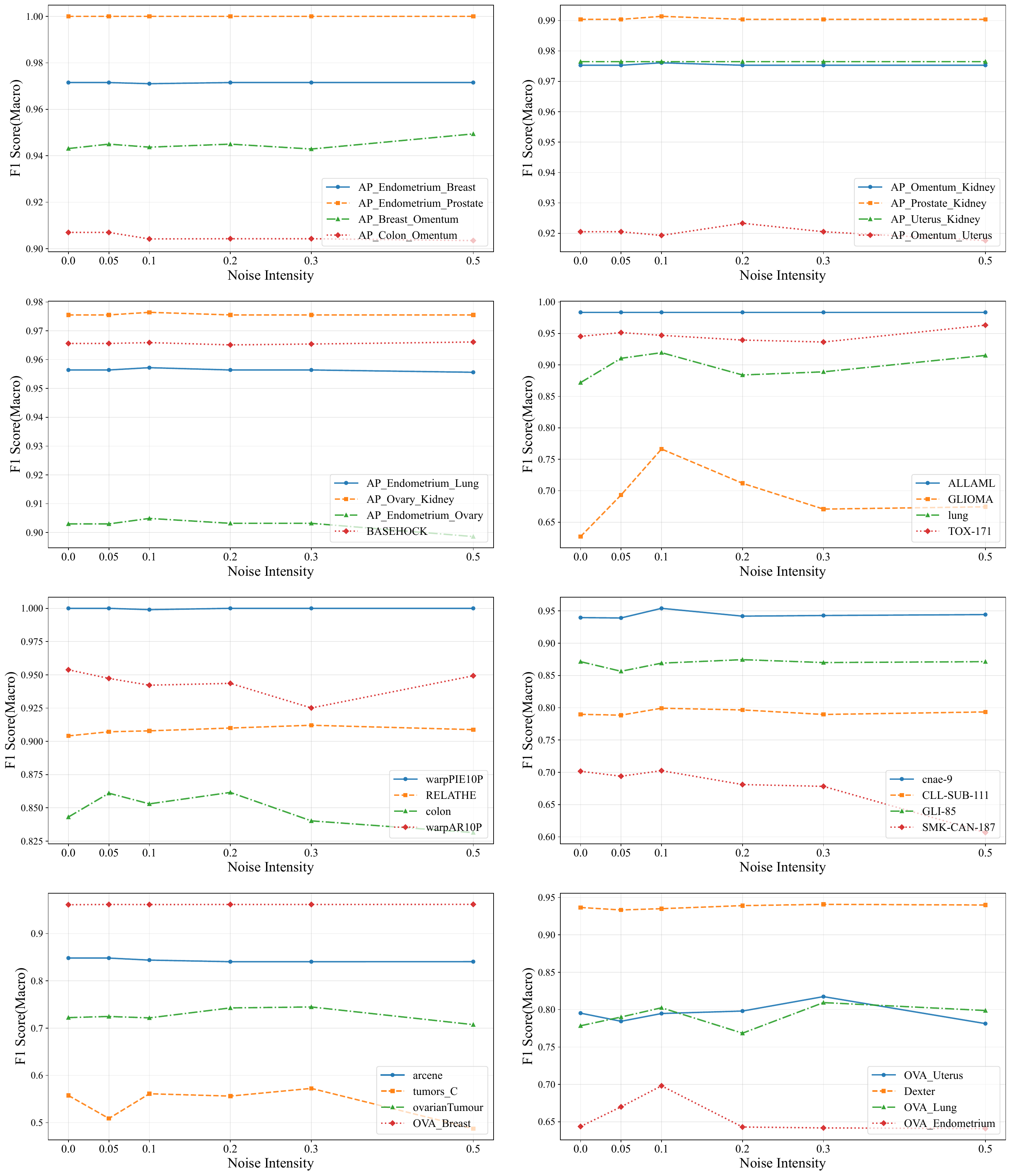}
  \caption{Sensitivity analysis of model performance to the noise intensity parameter. 
  The figure contains 8 subplots, with each subplot showing the performance variation trends across 4 datasets.}
  \label{fig:noise-sensitivity}
\end{figure}

\textbf{Noise Intensity}: Moderate noise injection (0.05--0.2) can enhance model robustness, but excessive noise intensity ($>$0.3) interferes with the training process (see \Cref{fig:noise-sensitivity}). 
On most datasets, a noise intensity of 0.1 promotes model diversity without introducing excessive interference. 
Compared with the noiseless setting, a moderate intensity of 0.1 yields better scores on most datasets, confirming that the mask noise contributes to robustness.

\section{Performance on Low-Dimensional Datasets}
\label{sec:low-dim-analysis}

We conduct additional experiments on several commonly used low-dimensional UCI datasets (features: 9–64).
As shown in \Cref{tab:low-dimensional-results}, DNOF does not consistently outperform classical tree ensemble methods in these settings.
This is expected, as low-dimensional problems can be effectively handled by simpler models with strong inductive biases.
Many prior studies reporting the strong performance of tree-based methods are based primarily on low to moderate dimensional datasets.
Only 4 of 48~\cite{DBLP:conf/nips/GrinsztajnOV22} and 3 of 11~\cite{SHWARTZZIV202284} datasets in these studies exceed 100 dimensions, leaving HDLSS scenarios relatively underexplored.
DNOF instead targets HDLSS settings, where its parameter-sharing structure and feature selection mechanism provide clear advantages.
It should therefore be viewed as complementary to traditional methods rather than a universal replacement.

\begin{table}[htp]
\centering
\caption{Performance Comparison on Low-Dimensional Datasets}
\label{tab:low-dimensional-results}
\begin{tabular}{lccccc}
\hline
Dataset & DNOF & RandomForest & XGBoost & lightGBM & CatBoost \\
\hline
cmc & \textbf{0.5188} & 0.4948 & 0.5089 & \underline{0.5170} & 0.5155 \\
waveforms & \underline{0.8488} & 0.8454 & 0.8457 & 0.8483 & \textbf{0.8490} \\
sat & 0.8335 & 0.8940 & \underline{0.8990} & \textbf{0.9004} & 0.8782 \\
waveforms-+noise & \textbf{0.8537} & 0.8477 & 0.8515 & \underline{0.8527} & 0.8505 \\
optdigits & 0.9779 & \textbf{0.9799} & 0.9773 & \underline{0.9797} & 0.9696 \\
texture & 0.9574 & 0.9758 & \underline{0.9808} & \textbf{0.9833} & 0.9663 \\
\hline
\end{tabular}
\end{table}